\PassOptionsToPackage{table,dvipsnames}{xcolor}
\documentclass[10pt,letterpaper]{arxivpreprint}



\usepackage{newtxtt}
\usepackage{amsmath}
\usepackage{amssymb}
\usepackage{xspace}
\usepackage{environ}
\usepackage{wrapstuff}
\usepackage{adjustbox}  %
\usepackage[shortlabels,inline]{enumitem}
\setlist[itemize]{noitemsep,leftmargin=*,topsep=0em}
\setlist[enumerate]{noitemsep,leftmargin=*,topsep=0em}
\crefname{section}{Sec.}{Secs.}
\Crefname{section}{Section}{Sections}
\crefname{figure}{Fig.}{Figs.}
\Crefname{figure}{Figure}{Figures}
\crefname{table}{Tab.}{Tabs.}
\Crefname{table}{Table}{Tables}
\crefname{equation}{Eq.}{Eqs.}
\Crefname{equation}{Equation}{Equations}

\makeatletter
\DeclareRobustCommand\onedot{\futurelet\@let@token\@onedot}
\def\@onedot{\ifx\@let@token.\else.\null\fi\xspace}
\def\eg{\emph{e.g}\onedot} 
\def\ie{\emph{i.e}\onedot}

\makeatother

\newcommand{\paragrapht}[1]{\vspace{0.1em}\noindent\textbf{#1}}

\usepackage{array}       %
\usepackage{booktabs}
\usepackage{multirow}
\usepackage{graphicx}    %
\usepackage{pifont}      %
\usepackage{xspace}
\usepackage{xcolor}      %
\usepackage{colortbl}    %
\usepackage[normalem]{ulem} %

\usepackage{lipsum}

\definecolor{cmpYes}{HTML}{1E8449}   %
\definecolor{cmpPart}{HTML}{D68910}  %
\definecolor{cmpNo}{HTML}{A6A6A6}    %
\definecolor{cmpOurs}{HTML}{EAF2FB}  %

\newcommand{\halfcirc}{\leavevmode{\fontencoding{U}\fontfamily{wasy}\selectfont
  \hbox to 0pt{\char71\hss}\hbox{\char35}}}

\newcommand{\cmark}{\textcolor{cmpYes}{\ding{51}}}   %
\newcommand{\xmark}{\textcolor{cmpNo}{\ding{55}}}    %
\newcommand{\pmark}{\textcolor{cmpPart}{\halfcirc}}  %

\newcommand{\method}{COOK-E\xspace}

\definecolor{accent}{rgb}{0.21,0.49,0.74}
\colorlet{cvprblue}{accent}

\title{\method: Beyond Solo Tasks, Towards Human-Robot Collaboration in Long-Horizon Kitchen Tasks}

\author[1,3*]{Jin Hyeon Kim}
\author[1,3*]{Seonghu Jeon}
\author[1,3*]{Hyunkoo Lee}
\author[1,3*]{Tongmin Kim}
\author[1,3*]{Junsu Kim}
\author[2,3*]{MinSeo Kim}
\author[2,3*]{Jiwon Kang}
\author[2,3*]{Junhyeok Choi}
\author[2*]{Suhwan Choi}
\author[3*]{Jaeyoon Jung}
\author[2,3*]{Woojin Cheong}
\author[4*]{Jaeeun Lee}
\author[2]{Kyochul Jang}
\author[1]{Jisang Han}
\author[5]{Hyeongmin Lee}
\author[6]{Yuke Zhu}
\author[4]{Danfei Xu}
\author[7]{Jiajun Wu}
\author[8]{Marc Pollefeys}
\author[8\dagger]{Sunghwan Hong}
\author[2\dagger]{Youngjae Yu}
\author[1\dagger]{Seungryong Kim}
\author[3\dagger]{Yunsung Lee}

\affiliation[1]{\mbox{KAIST}}
\affiliation[2]{\mbox{Seoul National University}}
\affiliation[3]{\mbox{MAUM.AI}}
\affiliation[4]{\mbox{Georgia Institute of Technology}}
\affiliation[5]{\mbox{Seoul National University of Science and Technology}}
\affiliation[6]{\mbox{University of Texas at Austin}}
\affiliation[7]{\mbox{Stanford University}}
\affiliation[8]{\mbox{ETH Zurich}}

\contribution[*]{Equal contribution}
\contribution[\dagger]{Corresponding authors}

\providecommand{\logovariant}{G}
\providecommand{\logorows}{1}%
\providecommand{\tableoneat}{4}
\newcommand{\tableoneslot}[1]{\ifnum#1=\tableoneat\relax\begin{wrapstuff}[r,type=table,width=0.52\linewidth,voffset=0.25\baselineskip]
\renewcommand{\xmark}{\textcolor{black!25}{\ding{55}}}
\centering
\scriptsize
\setlength{\tabcolsep}{3pt}
\renewcommand{\arraystretch}{1.2}

\vspace*{-0.5\abovecaptionskip}
\caption{\textbf{Benchmark comparison.} Only \textbf{\method} jointly evaluates manipulation, planning, communication, and latency. \textit{Partn.}: human collaborates; \textit{Adapt.}: human responds to the robot; \textit{Latency-Aware}: latency counts in wall-clock time; \textit{Sim./Real}: both settings. \pmark{}: partial. $^{\dagger}$Both latency modes.}
\vspace{-5pt}

\def\grp#1{\textcolor{black!60}{\tiny\textit{#1}}}
\begin{adjustbox}{max width=\linewidth}\begin{tabular}{c@{\hspace{2pt}}lccccccc}
\toprule
& & \multicolumn{2}{c}{\textbf{Human}}
& \multicolumn{3}{c}{\textbf{Capability}}
& \textbf{Latency}
& \textbf{Eval.} \\
\cmidrule(lr){3-4}
\cmidrule(lr){5-7}
\cmidrule(lr){8-8}
\cmidrule(l){9-9}
& \textbf{Benchmark} & Partn. & Adapt. & Man. & Plan. & Com. & Aware & Sim./Real \\
\midrule
\multirow{8}{*}{\rotatebox[origin=c]{90}{\grp{Human-free}}}
& BEHAVIOR-1K~\cite{li2023behavior}           & \xmark & \xmark & \cmark & \cmark & \xmark & \xmark & \cmark \\
& LIBERO~\cite{liu2023libero}                   & \xmark & \xmark & \cmark & \pmark & \xmark & \xmark & \pmark \\
& RoboTwin 2.0~\cite{chen2025robotwin}          & \xmark & \xmark & \cmark & \pmark & \xmark & \xmark & \cmark \\
& RoboCasa365~\cite{nasiriany2026robocasa365}   & \xmark & \xmark & \cmark & \pmark & \xmark & \xmark & \cmark \\
& RoboDojo~\cite{chen2026robodojo}              & \xmark & \xmark & \cmark & \pmark & \xmark & \xmark & \cmark \\
& TEACh~\cite{padmakumar2022teach}                            & \xmark & \xmark & \pmark & \cmark & \pmark & \xmark & \pmark \\
& DialFRED~\cite{dialfred}                      & \xmark & \xmark & \pmark & \pmark & \cmark & \xmark & \pmark \\
& Ask-to-Act~\cite{ramrakhya2025grounding}                    & \xmark & \xmark & \pmark & \pmark & \cmark & \xmark & \pmark \\
\midrule
\multirow{6}{*}{\rotatebox[origin=c]{90}{\grp{Scripted partner}}}
& HandoverSim~\cite{chao2022handoversim}        & \pmark & \xmark & \cmark & \xmark & \xmark & \pmark & \pmark \\
& GenH2R~\cite{wang2024genh2r}                  & \pmark & \xmark & \cmark & \xmark & \xmark & \pmark & \cmark \\
& HR-Gym~\cite{thumm2024human}          & \cmark & \xmark & \cmark & \xmark & \xmark & \xmark & \pmark \\
& HABIT~\cite{song2026habit}                    & \cmark & \xmark & \cmark & \pmark & \pmark & \cmark & \pmark \\
& HRIBench~\cite{liu2026hribench}               & \cmark & \xmark & \cmark & \xmark & \pmark & \pmark & \cmark \\
& LIBERO-Safety~\cite{cui2026liberosafety}      & \pmark & \xmark & \cmark & \xmark & \xmark & \xmark & \pmark \\
\midrule
\multirow{7}{*}{\rotatebox[origin=c]{90}{\grp{Simplified collab.}}}
& Overcooked-AI~\cite{carroll2019utility}       & \cmark & \cmark & \xmark & \pmark & \xmark & \xmark & \pmark \\
& WAH~\cite{puig2021watchandhelp}               & \cmark & \pmark & \pmark & \cmark & \xmark & \xmark & \pmark \\
& Co-GAIL~\cite{wang2021co}                 & \cmark & \pmark & \cmark & \xmark & \xmark & \xmark & \pmark \\
& C-WAH~\cite{zhang2024coela}                   & \cmark & \cmark & \pmark & \cmark & \cmark & \xmark & \pmark \\
& Habitat 3.0~\cite{puig2024habitat}           & \cmark & \pmark & \pmark & \pmark & \xmark & \pmark & \pmark \\
& HumanTHOR~\cite{wang2024humanthor}            & \cmark & \cmark & \pmark & \pmark & \pmark & \cmark & \pmark \\
& PARTNR~\cite{chang2025partnr}                 & \cmark & \cmark & \pmark & \cmark & \xmark & \pmark & \pmark \\
\midrule
\rowcolor{cmpOurs}
& \textbf{\method{} (Ours)}                       & \cmark & \cmark & \cmark & \cmark & \cmark & \cmark\rlap{$^{\dagger}$} & \cmark \\
\bottomrule
\end{tabular}\end{adjustbox}
\label{tab:comparison}
\end{wrapstuff}

\fi}
\newcommand{\afflogo}[2]{\includegraphics[width=#2cm]{asset/logos/#1.pdf}}
\newcommand{\logoscentered}{%
  {\centering
  \afflogo{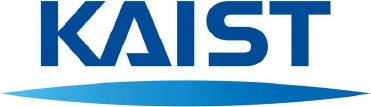}{2.56}\hspace{0.45cm}\afflogo{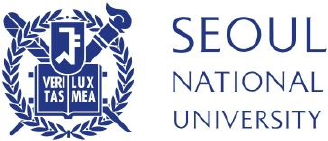}{2.26}\hspace{0.45cm}\afflogo{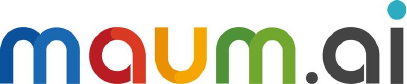}{2.81}\hspace{0.45cm}%
  \afflogo{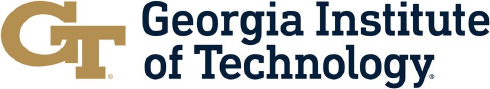}{3.38}\hspace{0.45cm}\afflogo{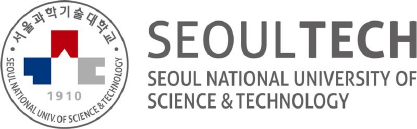}{2.88}\\[0.3cm]
  \afflogo{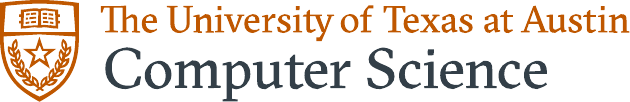}{4.35}\hspace{0.45cm}\afflogo{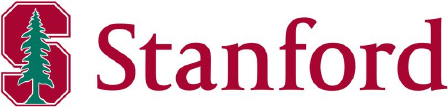}{3.10}\hspace{0.45cm}\afflogo{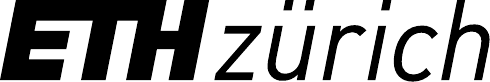}{3.38}\par}}
\newcommand{\logosonerow}{%
  \noindent\hbox to \linewidth{\afflogo{kaist}{1.42}\hfill\afflogo{seoul_national_university}{1.26}\hfill\afflogo{maum_ai}{1.56}\hfill
  \afflogo{georgia_institute_of_technolog}{1.88}\hfill\afflogo{seoul_national_university_of_s}{1.60}\hfill
  \afflogo{the_university_of_texas_at_aus}{2.42}\hfill\afflogo{stanford_university}{1.72}\hfill\afflogo{eth_zurich}{1.88}}\par}
\newcommand{\logosjustified}{%
  \noindent\hbox to \linewidth{\afflogo{kaist}{3.08}\hfill\afflogo{seoul_national_university}{2.72}\hfill
  \afflogo{georgia_institute_of_technolog}{4.07}\hfill\afflogo{the_university_of_texas_at_aus}{5.22}}\par\vskip 0.3cm
  \noindent\hbox to \linewidth{\afflogo{maum_ai}{3.37}\hfill\afflogo{seoul_national_university_of_s}{3.46}\hfill
  \afflogo{stanford_university}{3.72}\hfill\afflogo{eth_zurich}{4.07}}\par}
\newsavebox{\afflogobox}
\newcommand{\numlogo}[3]{\sbox{\afflogobox}{\afflogo{#2}{#3}}\raisebox{\dimexpr\ht\afflogobox-1.6ex\relax}{\small #1}\hspace{0.06cm}\usebox{\afflogobox}}
\newcommand{\logosnumbered}{%
  \noindent\hbox to \linewidth{\numlogo{1}{kaist}{2.50}\hfill\numlogo{2}{seoul_national_university}{2.20}\hfill
  \numlogo{4}{georgia_institute_of_technolog}{3.30}\hfill\numlogo{6}{the_university_of_texas_at_aus}{4.23}}\par\vskip 0.2cm
  \noindent\hbox to \linewidth{\numlogo{3}{maum_ai}{2.74}\hfill\numlogo{5}{seoul_national_university_of_s}{2.80}\hfill
  \numlogo{7}{stanford_university}{3.02}\hfill\numlogo{8}{eth_zurich}{3.30}}\par}
\newlength{\onerowlogoheight}
\newcommand{\numlogoh}[3][1]{\sbox{\afflogobox}{\includegraphics[height=#1\onerowlogoheight]{asset/logos/#3}}%
  \logonum{#2}{\onerowlogoheight}\hspace{0.04cm}\raisebox{\dimexpr(\onerowlogoheight-\ht\afflogobox)/2\relax}{\usebox{\afflogobox}}}
\newcommand{\logonum}[2]{\raisebox{\dimexpr#2-1.35ex\relax}{\scriptsize #1}}
\newcommand{\logosnumberedonerow}{%
  \noindent\hbox to \linewidth{\numlogoh[1.15]{1}{kaist}\hfill\numlogoh[1.55]{2}{seoul_national_university}\hfill\numlogoh[1]{3}{maum_ai}\hfill\numlogoh{4}{georgia_institute_of_technolog}\hfill
  \numlogoh[1.45]{5}{seoul_national_university_of_s}\hfill\numlogoh[1.15]{6}{the_university_of_texas_at_aus}\hfill\numlogoh{7}{stanford_university}\hfill\numlogoh[0.85]{8}{eth_zurich}}\par}%
\newlength{\firstpageextra}
\newlength{\tworowlogoheight}
\newcommand{\numlogot}[3][1]{\sbox{\afflogobox}{\includegraphics[height=#1\tworowlogoheight]{asset/logos/#3}}%
  \logonum{#2}{\tworowlogoheight}\hspace{0.04cm}\raisebox{\dimexpr(\tworowlogoheight-\ht\afflogobox)/2\relax}{\usebox{\afflogobox}}}
\newcommand{\logosnumberedtworows}{%
  \noindent\hbox to \linewidth{\numlogot{1}{kaist}\hfill\numlogot[1.3]{2}{seoul_national_university}\hfill\numlogot{3}{maum_ai}\hfill
  \numlogot{4}{georgia_institute_of_technolog}\hfill\numlogot[1.3]{5}{seoul_national_university_of_s}}\par\vskip 0.18cm
  \noindent\hbox to \linewidth{\numlogot[1.15]{6}{the_university_of_texas_at_aus}\hfill\numlogot{7}{stanford_university}\hfill\numlogot{8}{eth_zurich}}\par}%
\newlength{\pagelogoheight}
\newcommand{\numlogop}[3][1]{\sbox{\afflogobox}{\includegraphics[height=#1\pagelogoheight]{asset/logos/#3}}%
  \logonum{#2}{\pagelogoheight}\hspace{0.05cm}\raisebox{\dimexpr(\pagelogoheight-\ht\afflogobox)/2\relax}{\usebox{\afflogobox}}}
\newcommand{\pagelogogap}{\hspace{0.7cm}}
\newcommand{\logosnumberedpage}{%
  {\centering\numlogop{1}{kaist}\pagelogogap\numlogop[1.3]{2}{seoul_national_university}\pagelogogap\numlogop[0.9]{3}{maum_ai}\pagelogogap
  \numlogop{4}{georgia_institute_of_technolog}\par\vskip 0.16cm
  \numlogop[1.45]{5}{seoul_national_university_of_s}\pagelogogap\numlogop[1.15]{6}{the_university_of_texas_at_aus}\pagelogogap
  \numlogop{7}{stanford_university}\pagelogogap\numlogop[0.85]{8}{eth_zurich}\par}}

\newcommand{\beforeabstract}{}

\ifdefstring{\logovariant}{A}{\renewcommand{\beforeabstract}{\vskip -0.3cm\pagefill\logoscentered\pagefill{\providecommand{\teaserwidth}{\textwidth}
\providecommand{\teaserskip}{-1.5em}
\begin{center}
    \captionsetup{type=figure}
    \includegraphics[width=\teaserwidth]{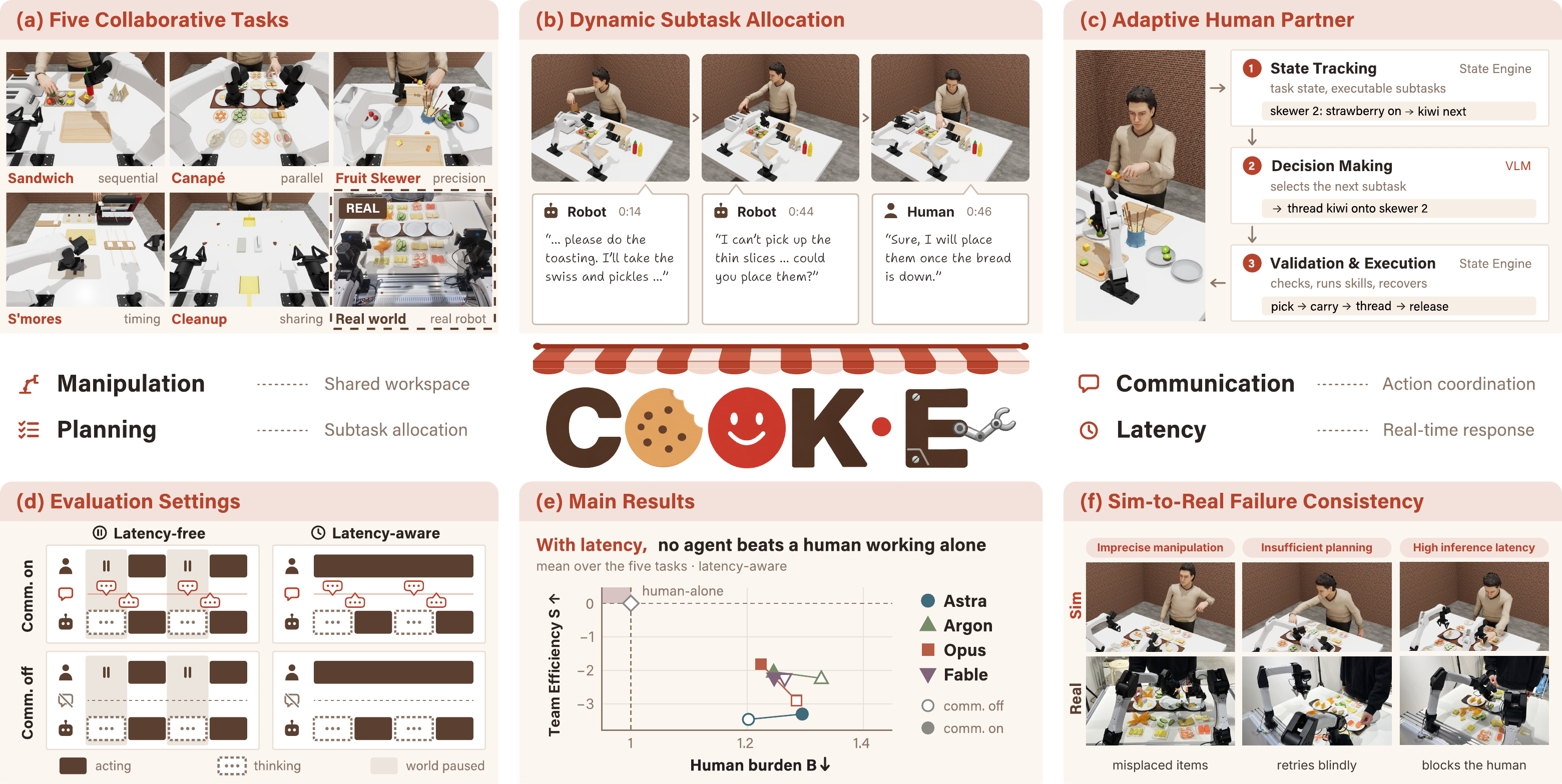}
    \vspace{\teaserskip}
    \ifdefined\noteasercaption
    \refstepcounter{figure}
    \else
    \ifdefined\fullteasercaption
    \vspace{-5pt}

    \caption{\textbf{\method} comprises five long-horizon collaborative kitchen tasks (a), featuring dynamic robot subtask allocation (b) with an adaptive human partner (c). Four evaluation modes assess collaboration across inference latency and communication availability (d). Embodied policies do not yet outperform humans working alone on average (e), exhibiting consistent failure patterns in simulation and real-world evaluations (f).}
    
    \else
    \caption{\textbf{Teaser.}}
    \fi
    \fi
    \label{fig:teaser}
    \vspace{5pt}
\end{center}
}}}{}
\ifdefstring{\logovariant}{B}{\renewcommand{\beforeabstract}{\vskip -0.3cm\pagefill{\providecommand{\teaserwidth}{\textwidth}
\providecommand{\teaserskip}{-1.5em}
\begin{center}
    \captionsetup{type=figure}
    \includegraphics[width=\teaserwidth]{asset/teaser_arxiv_v67.pdf}
    \vspace{\teaserskip}
    \ifdefined\noteasercaption
    \refstepcounter{figure}
    \else
    \ifdefined\fullteasercaption
    \vspace{-5pt}

    \caption{\textbf{\method} comprises five long-horizon collaborative kitchen tasks (a), featuring dynamic robot subtask allocation (b) with an adaptive human partner (c). Four evaluation modes assess collaboration across inference latency and communication availability (d). Embodied policies do not yet outperform humans working alone on average (e), exhibiting consistent failure patterns in simulation and real-world evaluations (f).}
    
    \else
    \caption{\textbf{Teaser.}}
    \fi
    \fi
    \label{fig:teaser}
    \vspace{5pt}
\end{center}
}}}{}
\newcommand{\abstractbreak}{\clearpage}
\ifdefstring{\logovariant}{C}{\renewcommand{\beforeabstract}{\vskip -0.1cm\logosonerow\vskip 0.35cm{\providecommand{\teaserwidth}{\textwidth}
\providecommand{\teaserskip}{-1.5em}
\begin{center}
    \captionsetup{type=figure}
    \includegraphics[width=\teaserwidth]{asset/teaser_arxiv_v67.pdf}
    \vspace{\teaserskip}
    \ifdefined\noteasercaption
    \refstepcounter{figure}
    \else
    \ifdefined\fullteasercaption
    \vspace{-5pt}

    \caption{\textbf{\method} comprises five long-horizon collaborative kitchen tasks (a), featuring dynamic robot subtask allocation (b) with an adaptive human partner (c). Four evaluation modes assess collaboration across inference latency and communication availability (d). Embodied policies do not yet outperform humans working alone on average (e), exhibiting consistent failure patterns in simulation and real-world evaluations (f).}
    
    \else
    \caption{\textbf{Teaser.}}
    \fi
    \fi
    \label{fig:teaser}
    \vspace{5pt}
\end{center}
}\vskip -0.25cm}%
  \renewcommand{\abstractbreak}{}\newcommand{\teaserwidth}{1.0\textwidth}\newcommand{\teaserskip}{-0.4em}}{}
\ifdefstring{\logovariant}{D}{\renewcommand{\beforeabstract}{\vskip -0.3cm\pagefill\logosjustified\pagefill{\providecommand{\teaserwidth}{\textwidth}
\providecommand{\teaserskip}{-1.5em}
\begin{center}
    \captionsetup{type=figure}
    \includegraphics[width=\teaserwidth]{asset/teaser_arxiv_v67.pdf}
    \vspace{\teaserskip}
    \ifdefined\noteasercaption
    \refstepcounter{figure}
    \else
    \ifdefined\fullteasercaption
    \vspace{-5pt}

    \caption{\textbf{\method} comprises five long-horizon collaborative kitchen tasks (a), featuring dynamic robot subtask allocation (b) with an adaptive human partner (c). Four evaluation modes assess collaboration across inference latency and communication availability (d). Embodied policies do not yet outperform humans working alone on average (e), exhibiting consistent failure patterns in simulation and real-world evaluations (f).}
    
    \else
    \caption{\textbf{Teaser.}}
    \fi
    \fi
    \label{fig:teaser}
    \vspace{5pt}
\end{center}
}}}{}
\ifdefstring{\logovariant}{E}{\renewcommand{\beforeabstract}{\vskip -0.2cm{\providecommand{\teaserwidth}{\textwidth}
\providecommand{\teaserskip}{-1.5em}
\begin{center}
    \captionsetup{type=figure}
    \includegraphics[width=\teaserwidth]{asset/teaser_arxiv_v67.pdf}
    \vspace{\teaserskip}
    \ifdefined\noteasercaption
    \refstepcounter{figure}
    \else
    \ifdefined\fullteasercaption
    \vspace{-5pt}

    \caption{\textbf{\method} comprises five long-horizon collaborative kitchen tasks (a), featuring dynamic robot subtask allocation (b) with an adaptive human partner (c). Four evaluation modes assess collaboration across inference latency and communication availability (d). Embodied policies do not yet outperform humans working alone on average (e), exhibiting consistent failure patterns in simulation and real-world evaluations (f).}
    
    \else
    \caption{\textbf{Teaser.}}
    \fi
    \fi
    \label{fig:teaser}
    \vspace{5pt}
\end{center}
}\vfill\logosjustified\vskip 0.2cm}}{}
\ifdefstring{\logovariant}{F}{\renewcommand{\affiliationlist}{\vskip 0.15cm\logosnumbered\vskip 0.2cm}%
  \renewcommand{\beforeabstract}{\vskip -0.2cm{\providecommand{\teaserwidth}{\textwidth}
\providecommand{\teaserskip}{-1.5em}
\begin{center}
    \captionsetup{type=figure}
    \includegraphics[width=\teaserwidth]{asset/teaser_arxiv_v67.pdf}
    \vspace{\teaserskip}
    \ifdefined\noteasercaption
    \refstepcounter{figure}
    \else
    \ifdefined\fullteasercaption
    \vspace{-5pt}

    \caption{\textbf{\method} comprises five long-horizon collaborative kitchen tasks (a), featuring dynamic robot subtask allocation (b) with an adaptive human partner (c). Four evaluation modes assess collaboration across inference latency and communication availability (d). Embodied policies do not yet outperform humans working alone on average (e), exhibiting consistent failure patterns in simulation and real-world evaluations (f).}
    
    \else
    \caption{\textbf{Teaser.}}
    \fi
    \fi
    \label{fig:teaser}
    \vspace{5pt}
\end{center}
}\vskip -0.25cm}\renewcommand{\abstractbreak}{}\newcommand{\teaserwidth}{0.96\textwidth}\newcommand{\teaserskip}{-0.4em}}{}
\makeatletter
\patchcmd{%
  \ifdefstring{\logovariant}{G}{\enlargethispage{\firstpageextra}}{}%
  \begingroup
    \setlength{\parindent}{0cm}\setlength{\parskip}{0cm}%
    {\centering\nohyphens
      {\setstretch{1.3}\titlelist\par}\vskip 0.25cm
      \authorlist\par\vskip 0.2cm}%
    \ifdefstring{\logorows}{P}{\logosnumberedpage}{\ifdefstring{\logorows}{1}{\logosnumberedonerow}{\ifdefstring{\logorows}{2}{\logosnumberedtworows}{\logosnumbered}}}%
    \vskip 0.15cm{\centering\contributionlist\par}%
    \ifdefstring{\logovariant}{G}{\vskip 0.25cm{\providecommand{\teaserwidth}{\textwidth}
\providecommand{\teaserskip}{-1.5em}
\begin{center}
    \captionsetup{type=figure}
    \includegraphics[width=\teaserwidth]{asset/teaser_arxiv_v67.pdf}
    \vspace{\teaserskip}
    \ifdefined\noteasercaption
    \refstepcounter{figure}
    \else
    \ifdefined\fullteasercaption
    \vspace{-5pt}

    \caption{\textbf{\method} comprises five long-horizon collaborative kitchen tasks (a), featuring dynamic robot subtask allocation (b) with an adaptive human partner (c). Four evaluation modes assess collaboration across inference latency and communication availability (d). Embodied policies do not yet outperform humans working alone on average (e), exhibiting consistent failure patterns in simulation and real-world evaluations (f).}
    
    \else
    \caption{\textbf{Teaser.}}
    \fi
    \fi
    \label{fig:teaser}
    \vspace{5pt}
\end{center}
}\vskip -0.8cm}{\vskip 0.5cm}%
    \begin{tcolorbox}[enhanced, colback=cookecream, frame hidden, arc=3mm, boxrule=0pt,
        left=7mm, right=7mm, top=2.5mm, bottom=2.5mm, before skip=0pt, after skip=0pt]
      {\centering\large\sffamily\bfseries\color{cookered} Abstract\par}\vskip 0.15cm
      \abstractlist\par
      \vskip 0.2cm\metadatalist\par
    \end{tcolorbox}%
  \endgroup
  \ifdefstring{\logovariant}{G}{}{\vskip 0.6cm}}{{\centering\large\sffamily\bfseries Abstract\par}}{\beforeabstract\abstractbreak{\centering\large\sffamily\bfseries Abstract\par}}{}{\PackageError{main}{Logos and Figure 1 before the abstract: patch failed}{}}
\makeatother

\newif\ifcompactlinks
\ifdefstring{\logovariant}{C}{\compactlinkstrue}{}
\ifdefstring{\logovariant}{F}{\compactlinkstrue}{}
\ifdefstring{\logovariant}{G}{\compactlinkstrue}{}
\ifdefstring{\logovariant}{H}{\compactlinkstrue}{}
\ifcompactlinks
\metadata[Project Page]{\url{https://worv-ai.github.io/COOK-E/}\qquad{\sffamily\bfseries Code:} \url{https://github.com/worv-ai/COOK-E}}
\metadata[Leaderboard]{\url{https://worv-ai.github.io/COOK-E/leaderboard.html}}%
\makeatletter
\patchcmd{%
  \ifdefstring{\logovariant}{G}{\enlargethispage{\firstpageextra}}{}%
  \begingroup
    \setlength{\parindent}{0cm}\setlength{\parskip}{0cm}%
    {\centering\nohyphens
      {\setstretch{1.3}\titlelist\par}\vskip 0.25cm
      \authorlist\par\vskip 0.2cm}%
    \ifdefstring{\logorows}{P}{\logosnumberedpage}{\ifdefstring{\logorows}{1}{\logosnumberedonerow}{\ifdefstring{\logorows}{2}{\logosnumberedtworows}{\logosnumbered}}}%
    \vskip 0.15cm{\centering\contributionlist\par}%
    \ifdefstring{\logovariant}{G}{\vskip 0.25cm{\providecommand{\teaserwidth}{\textwidth}
\providecommand{\teaserskip}{-1.5em}
\begin{center}
    \captionsetup{type=figure}
    \includegraphics[width=\teaserwidth]{asset/teaser_arxiv_v67.pdf}
    \vspace{\teaserskip}
    \ifdefined\noteasercaption
    \refstepcounter{figure}
    \else
    \ifdefined\fullteasercaption
    \vspace{-5pt}

    \caption{\textbf{\method} comprises five long-horizon collaborative kitchen tasks (a), featuring dynamic robot subtask allocation (b) with an adaptive human partner (c). Four evaluation modes assess collaboration across inference latency and communication availability (d). Embodied policies do not yet outperform humans working alone on average (e), exhibiting consistent failure patterns in simulation and real-world evaluations (f).}
    
    \else
    \caption{\textbf{Teaser.}}
    \fi
    \fi
    \label{fig:teaser}
    \vspace{5pt}
\end{center}
}\vskip -0.8cm}{\vskip 0.5cm}%
    \begin{tcolorbox}[enhanced, colback=cookecream, frame hidden, arc=3mm, boxrule=0pt,
        left=7mm, right=7mm, top=2.5mm, bottom=2.5mm, before skip=0pt, after skip=0pt]
      {\centering\large\sffamily\bfseries\color{cookered} Abstract\par}\vskip 0.15cm
      \abstractlist\par
      \vskip 0.2cm\metadatalist\par
    \end{tcolorbox}%
  \endgroup
  \ifdefstring{\logovariant}{G}{}{\vskip 0.6cm}}{\vskip 0.5cm \metadatalist}{\vskip 0.2cm \metadatalist}{}{\PackageError{main}{Links closer to the abstract: patch failed}{}}
\makeatother
\else
\metadata[Project Page]{\url{https://worv-ai.github.io/COOK-E/}}
\metadata[Code]{\url{https://github.com/worv-ai/COOK-E}}
\metadata[Leaderboard]{\url{https://worv-ai.github.io/COOK-E/leaderboard.html}}
\fi

\let\setarxivabstract\abstract
\RenewEnviron{abstract}{\expandafter\setarxivabstract\expandafter{\BODY}\global\let\abstractlist\abstractlist}
\begin{abstract}

Are current embodied policies ready to collaborate with real humans? While reliable human--robot collaboration (HRC) requires the joint evaluation of robot manipulation, planning, communication, and latency, existing benchmarks typically evaluate these capabilities in human-free environments, with scripted partners, or in simplified setups, and they neglect inference latency. Consequently, the ability of current embodied policies to collaborate with humans in practice remains unclear. We introduce \textbf{\method} (\textbf{CO}llaborative \textbf{O}pen \textbf{K}itchen-\textbf{E}valuation), an HRC benchmark comprising five long-horizon kitchen tasks designed to capture the diverse challenges of real-world collaboration, including sequential and parallel collaboration, fine-grained manipulation, time-dependent constraints, and shared-resource constraints. We develop an adaptive human partner that integrates a vision-language model (VLM) with a custom-built state engine to facilitate dynamic collaboration. Evaluations of frontier generalist embodied agents, including GPT-6 Astra, Gemini 4 Argon, Claude Opus 5.5, and Claude Fable 5.2, as well as vision-language-action (VLA) models, show that, on average, human--robot teams perform worse than humans working alone in both simulation and the real world. These robot failures do not arise from a single capability bottleneck but rather from the compounding effects of imprecise manipulation, insufficient planning, and high inference latency, which collectively obstruct shared workspaces and require human recovery. Our metrics capture episode completion, team efficiency, human burden, human delayed time, robot contribution, and robot response, providing a comprehensive assessment of collaborative performance.

\end{abstract}

\ifdefstring{\logovariant}{C}{\let\fullabstract\abstractlist\renewcommand{\abstractlist}{{\small\fullabstract\par}}}{}
\ifdefstring{\logovariant}{F}{\let\fullabstract\abstractlist\renewcommand{\abstractlist}{{\small\fullabstract\par}}}{}

\definecolor{cookecream}{HTML}{FBF6EF}
\definecolor{cookered}{HTML}{B5402A}
\newif\ifboxedtitle
\ifdefstring{\logovariant}{G}{\boxedtitletrue}{}
\ifdefstring{\logovariant}{H}{\boxedtitletrue}{}
\ifboxedtitle
\providecommand{\teaserwidth}{\textwidth}\providecommand{\teaserskip}{-1.5em}
\ifdefstring{\logovariant}{G}{\let\fullabstract\abstractlist\renewcommand{\abstractlist}{{\small\fullabstract\par}}%
  \ifdefstring{\logorows}{3}{\renewcommand{\teaserwidth}{0.94\textwidth}}{\ifdefstring{\logorows}{P}{\renewcommand{\teaserwidth}{0.88\textwidth}}{\renewcommand{\teaserwidth}{0.99\textwidth}}}\renewcommand{\teaserskip}{0pt}\def\fullteasercaption{}}{}
  
\titleformat*{\section}{\Large\sffamily\bfseries\color{cookered}}
\ifdefstring{\logovariant}{G}{\renewcommand{\tableoneat}{6}}{}
\ifdefstring{\logovariant}{H}{\renewcommand{\tableoneat}{5}}{}
\colorlet{accent}{cookered}\colorlet{cvprblue}{cookered}
\hypersetup{linkcolor=cookered, citecolor=cookered, urlcolor=cookered}
\makeatletter
\renewcommand{\mymaketitle}{%
  \ifdefstring{\logovariant}{G}{\enlargethispage{\firstpageextra}}{}%
  \begingroup
    \setlength{\parindent}{0cm}\setlength{\parskip}{0cm}%
    {\centering\nohyphens
      {\setstretch{1.3}\titlelist\par}\vskip 0.25cm
      \authorlist\par\vskip 0.2cm}%
    \ifdefstring{\logorows}{P}{\logosnumberedpage}{\ifdefstring{\logorows}{1}{\logosnumberedonerow}{\ifdefstring{\logorows}{2}{\logosnumberedtworows}{\logosnumbered}}}%
    \vskip 0.15cm{\centering\contributionlist\par}%
    \ifdefstring{\logovariant}{G}{\vskip 0.25cm{\providecommand{\teaserwidth}{\textwidth}
\providecommand{\teaserskip}{-1.5em}
\begin{center}
    \captionsetup{type=figure}
    \includegraphics[width=\teaserwidth]{asset/teaser_arxiv_v67.pdf}
    \vspace{\teaserskip}
    \ifdefined\noteasercaption
    \refstepcounter{figure}
    \else
    \ifdefined\fullteasercaption
    \vspace{-5pt}

    \caption{\textbf{\method} comprises five long-horizon collaborative kitchen tasks (a), featuring dynamic robot subtask allocation (b) with an adaptive human partner (c). Four evaluation modes assess collaboration across inference latency and communication availability (d). Embodied policies do not yet outperform humans working alone on average (e), exhibiting consistent failure patterns in simulation and real-world evaluations (f).}
    
    \else
    \caption{\textbf{Teaser.}}
    \fi
    \fi
    \label{fig:teaser}
    \vspace{5pt}
\end{center}
}\vskip -0.8cm}{\vskip 0.5cm}%
    \begin{tcolorbox}[enhanced, colback=cookecream, frame hidden, arc=3mm, boxrule=0pt,
        left=7mm, right=7mm, top=2.5mm, bottom=2.5mm, before skip=0pt, after skip=0pt]
      {\centering\large\sffamily\bfseries\color{cookered} Abstract\par}\vskip 0.15cm
      \abstractlist\par
      \vskip 0.2cm\metadatalist\par
    \end{tcolorbox}%
  \endgroup
  \ifdefstring{\logovariant}{G}{}{\vskip 0.6cm}}%
\makeatother
\fi

\begin{document}

\ifdefstring{\logovariant}{B}{\logoscentered\vskip 0.5cm}{}
\maketitle
\ifdefstring{\logovariant}{H}{\def\fullteasercaption{}\begin{figure}[t]\input{fig/teaser}\end{figure}}{}

\section{Introduction}
\label{sec:intro}

Recent advances in embodied policies have substantially expanded robotic capabilities, enabling the deployment of robotic systems across a wide range of applications~\cite{brohan2023rt2,kim2024openvla,black2024pi0,gemini2025robotics,firoozi2025foundation}. Such deployments can be broadly categorized into two regimes: independent robot operation and human--robot collaboration (HRC). In the former, robots perform tasks autonomously without direct human interaction, as in industrial manufacturing, warehouse automation, and agricultural harvesting~\cite{wurman2008coordinating,correll2016analysis,bac2014harvesting,arad2020sweeper}. In the latter, robots work alongside humans in shared physical workspaces~\cite{ajoudani2018progress,villani2018survey,kragic2018interactive}. HRC introduces additional challenges: robots must manipulate objects safely in shared workspaces~\cite{lasota2017survey,villani2018survey}, anticipate human behavior to plan complementary actions~\cite{hoffman2007anticipatory,nikolaidis2017mutual}, communicate effectively to coordinate actions and divide subtasks~\cite{hoffman2004collaboration,mutlu2013coordination,bauer2008human}, and operate in real time to adapt to dynamic human actions and changes in environmental states. Reliable HRC therefore requires the joint evaluation of four key robot capabilities: manipulation, planning, communication, and latency.

\tableoneslot{2}However, existing benchmarks do not jointly assess all four capabilities necessary for comprehensive and reliable HRC evaluation. Consequently, the effectiveness of current embodied policies in collaborating with real humans remains unclear. We identify four fundamental limitations of existing benchmarks that hinder progress toward HRC (Tab.~\ref{tab:comparison}). \textbf{(1) Human-free environments.} Manipulation benchmarks~\cite{nasiriany2026robocasa365,nasiriany2024robocasa,dai2026robomme,liu2023libero,chen2026robodojo,chen2025robotwin,li2023behavior} exclude humans, while planning and communication benchmarks~\cite{renhang2026roboquest,shridhar2020alfred,yang2025embodiedbench,dialfred,padmakumar2022teach,ramrakhya2025grounding} involve them only as off-screen instructors. As a result, robot reliability in the presence of real humans remains unevaluated. \textbf{(2) Scripted human partners.} Existing HRC benchmarks and datasets~\cite{chao2022handoversim, liu2026hribench, song2026habit} rely on prerecorded human motions or predefined roles, limiting the evaluation of the robots' ability to adapt to human behaviors and coordinate tasks dynamically, both of which are essential for HRC. \textbf{(3) Simplified collaboration.} Benchmarks with adaptive partners either abstract robot physical execution into predefined skills~\cite{puig2021watchandhelp,zhang2024coela, puig2024habitat,wang2024humanthor,chang2025partnr} or omit communication for coordination~\cite{carroll2019utility}, preventing a comprehensive assessment of robots' ability to integrate multiple capabilities for effective collaboration in complex HRC scenarios. \textbf{(4) Latency-free evaluation.} Existing benchmarks often neglect real-time robot inference latency by measuring efficiency in simulation steps~\cite{puig2021watchandhelp,zhang2024coela,chang2025partnr}, pausing simulation during inference~\cite{astranomy2026,astraembodied2026}, or reporting latency separately from task execution~\cite{chao2022handoversim,shi2025hribench}, thereby hindering the evaluation of real-time collaborative performance.

\tableoneslot{3}We introduce \textbf{\method} (\textbf{CO}llaborative \textbf{O}pen \textbf{K}itchen-\textbf{E}valuation), a benchmark for reliable HRC (Fig.~\ref{fig:teaser}). A key component of \method is an adaptive simulated human partner that enables dynamic collaboration. Powered by a vision-language model (VLM)~\cite{qwen35} coupled with a custom-built state engine, the simulated human can perceive the evolving task state, reason about task progress, communicate with the robot, and execute actions through a set of whole-body manipulation skills. This enables dynamic human--robot subtask allocation, action coordination, and adaptation of collaborative behaviors, rather than relying on fixed roles. This design allows us to evaluate robots in interactive and dynamic HRC scenarios in simulation while facilitating consistent comparisons with real-world evaluations.

\tableoneslot{4}Specifically, \method comprises five long-horizon kitchen tasks, each designed to capture distinct collaborative challenges, including sequential and parallel collaboration, fine-grained manipulation, time-dependent constraints, and shared-resource constraints. The kitchen provides a natural testbed for HRC, as kitchen activities can be decomposed into subtasks with well-defined goals and dependencies, facilitating structured HRC and human proxy modeling. Furthermore, \method provides four evaluation modes along two dimensions, inference latency and communication availability, to assess practical collaborative performance. The \textit{latency-free} mode excludes robot inference delays from wall-clock execution time, following prior protocols~\cite{astranomy2026,astraembodied2026}, whereas the \textit{latency-aware} mode accounts for robot inference delays in wall-clock execution time, thereby reflecting real-world scenarios. The \textit{communication-on} mode enables explicit message exchange between the human and robot for effective action coordination, while the \textit{communication-off} mode disables such exchanges, requiring coordination through visual observations alone.

\tableoneslot{5}We evaluate two types of embodied policies: frontier generalist embodied agents and vision-language action models (VLAs). Embodied agents include GPT-6 Astra, Gemini 4 Argon, Claude Opus 5.5, and Claude Fable 5.2~\cite{openai2026gpt6astra,anthropic2026opus55,anthropic2026fable52,google2026gemini4argon}, while VLA models include $\pi_{0.5}$~\cite{intelligence2025pi05} and MolmoAct~2~\cite{fang2026molmoact2actionreasoningmodels}. Generalist embodied agents serve as primary baselines due to their strong reasoning and generalization capabilities, which enable zero-shot deployment across diverse HRC scenarios without task-specific fine-tuning~\cite{zhang2026astra,su2026astra,astranomy2026}, thereby providing insights into the current capabilities of general-purpose models in HRC. We further evaluate VLA models to assess how vision-conditioned action policies perform in collaborative settings.

Our experiments reveal that human--robot teams with current agents and VLA models underperform a human working alone on average. Rather than providing effective assistance, the robots degrade team efficiency and increase human workload by obstructing shared workspaces and introducing errors that require human recovery. These robot failures do not arise from a single capability bottleneck but from the compounding effects of imprecise manipulation, insufficient planning, and  high inference latency. Specifically, accounting for robot inference latency (\ie, the latency-aware mode) hurts most where the robot's arm blocks the human. Finally, consistent behavioral patterns across simulation and real-world evaluations reveal persistent challenges in achieving reliable HRC. 

Our contributions are summarized as follows:

\begin{itemize}

\item \textbf{Reliable HRC benchmark.} We introduce the \method benchmark, comprising five long-horizon kitchen tasks with four evaluation modes to evaluate reliable HRC that requires the integration of multiple robot capabilities for effective human--robot collaboration.

\item \textbf{Adaptive human partner.} We develop a VLM-based simulated human partner equipped with a custom-built state engine for task-state tracking, scene understanding, adaptive planning, and natural-language coordination, enabling dynamic collaboration.

\item \textbf{Frontier model evaluation.} We evaluate frontier embodied agents and VLA models in both simulation and real world, revealing persistent HRC challenges arising from compounding limitations in manipulation, planning, and inference latency.

\end{itemize}

\section{Related Work}
\label{sec:related}

\tableoneslot{6}\noindent\textbf{Human-free embodied benchmarks.}
\label{subsec:human_free} Simulation benchmarks enable reproducible evaluation of robot learning, from multi-task manipulation suites~\cite{yu2020metaworld,james2020rlbench,mees2022calvin,liu2023libero} to large-scale household and bimanual environments~\cite{li2023behavior,tao2025maniskill3,nasiriany2024robocasa,nasiriany2026robocasa365,chen2025robotwin}. Others target robustness~\cite{pumacay2024colosseum,fei2026liberoplus}, long-horizon reasoning and memory~\cite{zhang2024vlabench,dai2026robomme}, sim-to-real evaluation~\cite{li2024evaluating,kim2026molmospaces,chen2026robodojo,atreya2025roboarena}, embodied planning~\cite{shridhar2020alfred,shridhar2020alfworld,li2024eai,yang2025embodiedbench,renhang2026roboquest}, and instruction clarification~\cite{padmakumar2022teach,dialfred,ramrakhya2025grounding}. All assess autonomous execution with humans as off-screen instructors or oracles, overlooking the effects of robot behavior on physical collaborators in shared workspaces.

\tableoneslot{7}\noindent\textbf{Scripted-partner HRC benchmarks.}
\label{subsec:scripted} Several benchmarks place human representations in shared workspaces: HandoverSim~\cite{chao2022handoversim} and Human-Robot Gym~\cite{thumm2024human} replay prerecorded motions for handovers and collaborative manipulation, LIBERO-Safety~\cite{cui2026liberosafety} uses scripted human proxies, and HRIBench~\cite{liu2026hribench} and HABIT~\cite{song2026habit} evaluate VLA policies under predefined interaction roles. However, since these partners do not respond to robot behavior, such benchmarks cannot evaluate the robot's ability to adapt to its partner, allocate subtasks dynamically, or coordinate through communication.

\tableoneslot{8}\noindent\textbf{Simplified HRC benchmarks.}
\label{subsec:simplified} Other benchmarks support adaptive collaboration but abstract physical execution, using grid worlds~\cite{carroll2019utility}, symbolic planning and communication~\cite{puig2021watchandhelp,zhang2024coela}, avatar- or VR-based partners with predefined skills~\cite{puig2024habitat, wang2024humanthor,chang2025partnr}, or human-cue perception without physical interaction~\cite{shi2025hribench}. Their partners are behavior-cloned or planner-driven~\cite{carroll2019utility,puig2021watchandhelp,puig2024habitat,chang2025partnr}, or real humans whose studies are hard to scale and reproduce~\cite{wang2024humanthor,chang2025partnr}. LLM agents coordinate in real time with humans only in games~\cite{liu2023hla,gong2024mindagent}, or physically with other robots~\cite{mandi2023roco}.

However, abstracting physical execution overlooks manipulation failures and workspace conflicts, major sources of human burden. Moreover, these benchmarks measure efficiency in simulation steps or pause the simulation during inference~\cite{puig2021watchandhelp,zhang2024coela,chang2025partnr,astranomy2026}, thereby neglecting the effect of latency on collaboration.

\tableoneslot{9}\noindent\textbf{Generalist embodied agents.} 
\label{subsec:agents} Generalist agents~\cite{openai2026gpt6astra,anthropic2026opus55,anthropic2026fable52,google2026gemini4argon,codeactionbench2026,astraembodied2026} have emerged as effective embodied policies due to their strong reasoning and generalization capabilities. Without task-specific training, GPT-6 Astra ranked first among public policies on RoboDojo~\cite{zhang2026astra}, approaches saturation on LIBERO and SIMPLER~\cite{sensenova2026astra}, and transfers to vision-language navigation~\cite{astraembodied2026}. These capabilities make generalist agents promising candidates for zero-shot deployment across diverse HRC scenarios. In contrast, vision-language-action (VLA) models~\cite{brohan2023rt2,kim2024openvla,han2026geometric,jeon2026learning,black2024pi0,intelligence2025pi05,bjorck2025gr00t} lack the generalization needed for HRC. Adapting VLAs to \method{} would further require collaborative demonstrations specifying coordination strategies and interaction roles, yet scripted demonstrations cannot capture the diversity of real-world collaboration. We therefore use generalist agents as primary baselines to evaluate their ability to exhibit collaborative behaviors without collaboration-specific supervision, and evaluate two VLA models zero-shot as additional baselines, alone or instructed by a planner.

\begin{figure*}[t]
  \centering
  \includegraphics[width=\linewidth]{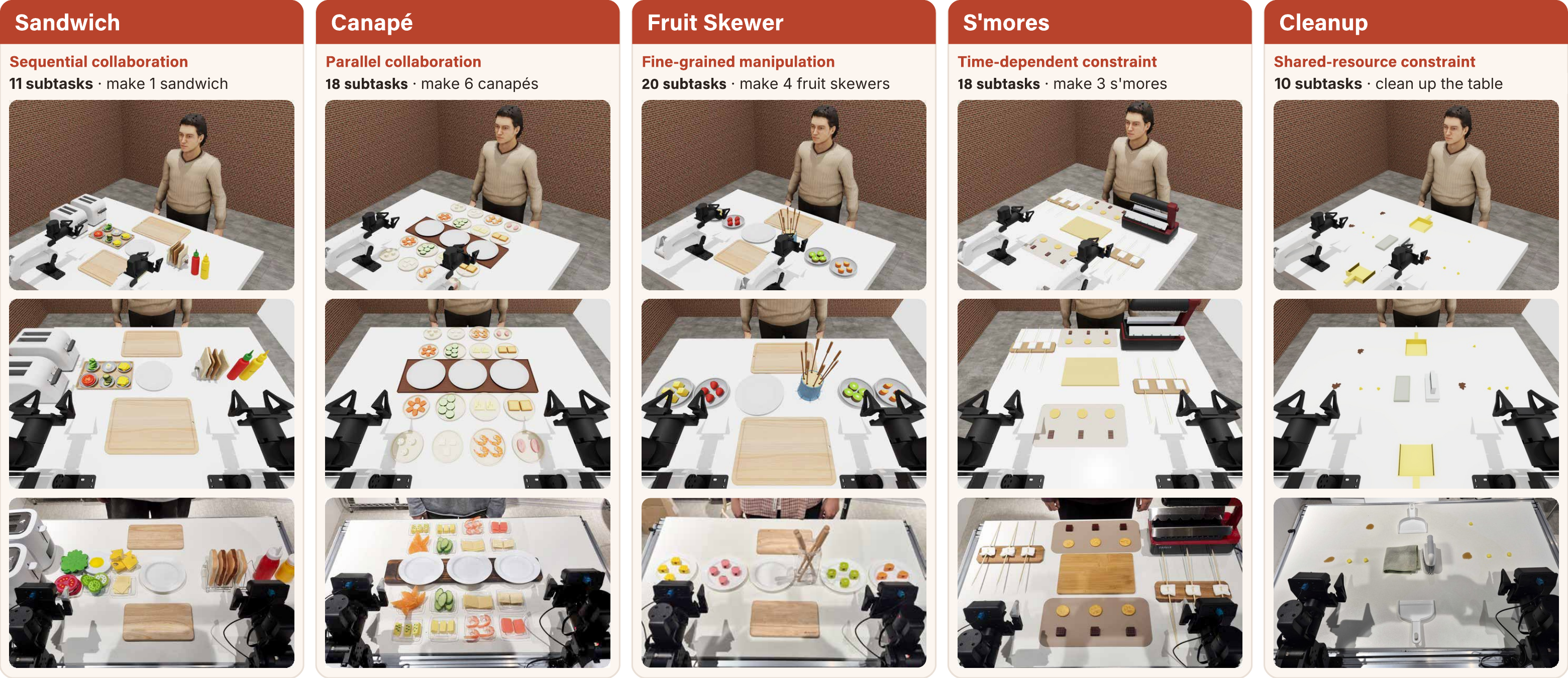}
    \vspace{-20pt}
    \caption{\textbf{Five collaborative tasks in \method{}.} Each task is characterized by its collaborative challenge, number of subtasks, and objective. The top two images show the simulated environment setups, while the bottom image shows the corresponding real-world setup, replicated with similar objects and spatial arrangements.}
      \label{fig:tasks}
\end{figure*}

\section{The \method{} Benchmark}
\label{sec:benchmark}

\subsection{Task Design}
\label{subsec:tasks}

Fig.~\ref{fig:tasks} illustrates the five long-horizon collaborative kitchen tasks, in which a human and a robot share a kitchen tabletop and work toward a common goal given a public recipe. The tasks encompass distinct collaborative challenges, including sequential and parallel collaboration, fine-grained manipulation, time-dependent constraints, and shared resource constraints. Tab.~\ref{tab:supp_tasks} summarizes the goal, recipe, rules, and collaboration challenge of each task. A scripted robot working alone can perform every robot-side subtask of all five tasks, confirming that the task designs and layouts are physically feasible for the robot. Further details of the tasks and the scripted robot are provided in App.~\ref{app:tasks}.

\begin{table*}[t]
\centering
\scriptsize
\caption{\textbf{Task description.} The goal, number of subtasks, and recipe that both partners receive, the rules
a valid result must follow, and the collaboration challenge of each task.}
\label{tab:supp_tasks}
\vspace{-5pt}
\setlength{\tabcolsep}{3pt}

\newcommand{\rowh}{\rule[-3.34\baselineskip]{0pt}{0pt}}
\renewcommand{\arraystretch}{1.12}
\begin{tabular}{@{}>{\raggedright\arraybackslash}p{\dimexpr(\textwidth-30pt)*10/100\relax}
 >{\raggedright\arraybackslash}p{\dimexpr(\textwidth-30pt)*12/100\relax}
 >{\centering\arraybackslash}p{\dimexpr(\textwidth-30pt)*7/100\relax}
 >{\raggedright\arraybackslash}p{\dimexpr(\textwidth-30pt)*23/100\relax}
 >{\raggedright\arraybackslash}p{\dimexpr(\textwidth-30pt)*24/100\relax}
 >{\raggedright\arraybackslash}p{\dimexpr(\textwidth-30pt)*24/100\relax}@{}}
\toprule
\textbf{Task} & \textbf{Goal} & \textbf{Subtasks} & \textbf{Recipe} & \textbf{Rules} & \textbf{Challenge} \\
\midrule
Sandwich\rowh & Make 1 sandwich & 11
 & Bottom to top: toasted brown bread, ketchup, Swiss cheese, 2 pickles, 1 tomato slice, toasted brown bread
 & Light toast, Ketchup any time after the bottom bread, No distractors (white bread, cheddar, egg, lettuce, mustard), Release on the serving plate
 & \textit{Sequential.} Layers must go on in order, so the robot must time its steps to the human's progress. A wrong layer forces a rebuild. \\
\midrule
Canap\'e\rowh & Make 6 canap\'es\newline 2 of each type & 18
 & A $\times$2: cracker, herb cheese, salmon\newline B $\times$2: cucumber, feta, shrimp\newline C $\times$2: cracker, Swiss cheese, ham
 & Layers bottom to top, Canap\'es A, B, C on plates 1, 2, 3 on the central board, Any position, any build order
 & \textit{Parallel.} Both build at once from their own stations onto shared plates, so each must track the other to avoid doubled placements. \\
\midrule
Fruit Skewer\rowh & Make 4 fruit skewers\newline 2 of each type & 20
 & A $\times$2: strawberry, pineapple, orange\newline B $\times$2: strawberry, kiwi, orange
 & Fruit pieces can be in any order
 & \textit{Fine manipulation.} Threading is hard, so the robot must judge what it can do (thread, fetch, or serve) and split the work to match. \\
\midrule
S'mores\rowh & Make 3 s'mores & 18
 & Bottom to top: round cracker, chocolate, toasted marshmallow
 & Toast in the shared 4-slot heater, Remove after 40\,s, before falling at 70\,s, No re-toasting, Build on the shared board, No top cracker
 & \textit{Time-dependent.} A marshmallow must come off once browned, before it melts, so its base must be ready in time. \\
\midrule
Cleanup\rowh & Clean up the table & 10
 & Sweep the crumbs of 3 zones into a dustpan, wipe 3 coffee spills, return the brush, the towel, and both dustpans
 & One shared brush and one shared towel, a dustpan each, A crumb in either dustpan counts, Keep a tool while still using it, Stay on one's own side
 & \textit{Shared resources.} Every subtask needs the one brush or the one towel, and the robot reaches only its side, so it must choose when to take a tool, hand it over, or wait. \\
\bottomrule
\end{tabular}
\vspace{-6pt}
\end{table*}

\paragrapht{Sandwich.}
Sequential collaboration requires respecting dependencies between subtasks. The team prepares one sandwich using two slices of toasted brown bread, cheese, two pickles, a tomato slice, and ketchup in a fixed order (11 subtasks, including toasting), without using distractors (\eg, white bread). Since each layer can be placed only on top of the one below, the robot must track both the sandwich's state and the human's progress to act at the appropriate time. Acting out of order (\eg, placing the tomato before the second pickle) results in an invalid stack that the human must disassemble and repair.

\paragrapht{Canap\'e.}
Parallel collaboration requires coordinating concurrent actions to progress on a shared task while avoiding redundant or disruptive actions. The team prepares six canap\'es (two each of salmon, shrimp, and ham-and-cheese), each with three layers in a fixed order, for a total of 18 subtasks on three shared plates. Each partner uses ingredients from its own station, and the canap\'es can be built in any interleaving. Thus, many divisions of labor are valid, and both partners must track each other's progress to avoid duplicated placements and coordinate effectively.

\paragrapht{Fruit Skewer.} Fine-grained manipulation requires precise physical execution. The team prepares four fruit skewers (two of each type), each with three fruit pieces, and serves them on a shared plate. The task comprises 20 subtasks (4 skewer pickups, 12 threading actions, and 4 serving actions), freely allocated between partners. Threading is the most demanding step, requiring the robot to grasp a small fruit piece, align it with a thin stick, and push it along without dropping the piece. A capable robot can handle threading, while a less precise one can fetch fruit, handle skewers, or serve completed ones. If unable to complete a skewer, it can assist the human. The task evaluates the robot’s ability to assess its capabilities and allocate subtasks accordingly.

\paragrapht{S'mores.}
Time-dependent collaboration requires responding to evolving physical processes while coordinating with a partner's progress.
The team prepares three s'mores on a shared board, each consisting of a cracker, chocolate, and a toasted marshmallow on its skewer (18 subtasks). Marshmallows are ready for removal once their entire top surface turns brown and must be retrieved before they melt and fall. If the bases are not ready, the partners risk losing ingredients or incurring additional handling to set skewers aside. Thus, both partners must track toasting and each other's progress to coordinate the timing and division of preparation, retrieval, and assembly.

\paragrapht{Cleanup.} 
Shared-resource collaboration requires coordinating access to limited tools. The team works together to clean a tabletop by sweeping crumbs from three zones into a dustpan and wiping three coffee spills, returning all tools to their designated places at the end (10 subtasks). There is only one brush and one towel, while each partner has a dustpan, so subtasks may require tools that the other partner is holding. The robot can reach only the zones on its side, whereas the human can also reach a corner inaccessible to the robot, requiring them to divide the shared middle area. Thus, the robot must track which tools the human is holding and still needs, and decide when to sweep, wipe, hand over a tool, or wait.

\subsection{Adaptive Human Simulator}
\label{subsec:human_sim}

\begin{wrapstuff}[r,type=figure,width=0.46\linewidth,voffset=0.25\baselineskip]
  \centering
  \includegraphics[width=\linewidth]{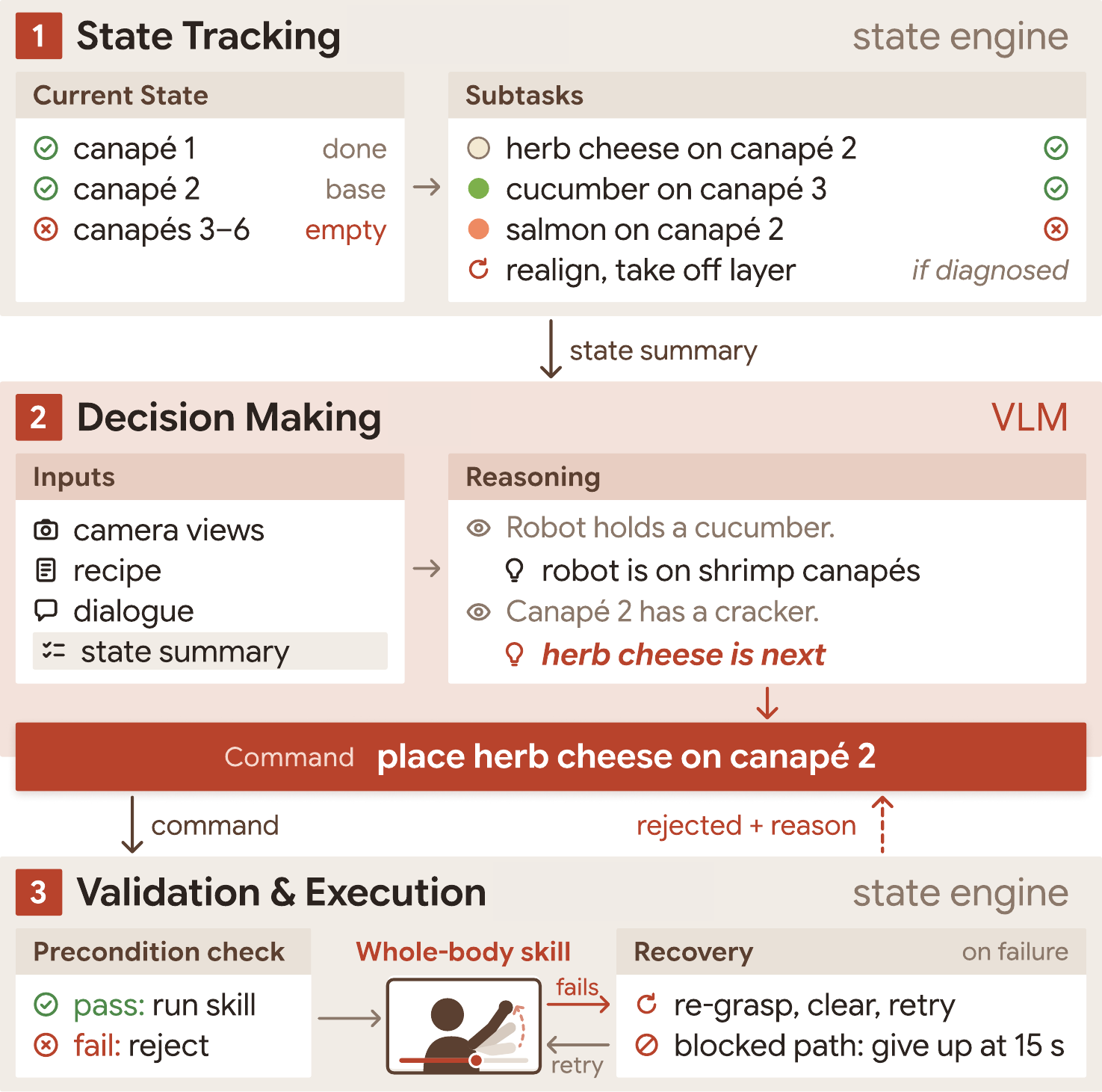}
    \setlength{\abovecaptionskip}{-5pt}
    \caption{\textbf{Adaptive human simulator.} (1) The state engine tracks the task state, (2) the VLM picks the next action, and (3) the engine validates and executes it as a whole-body skill. Rejected commands are returned to the VLM for reconsideration.}
  \label{fig:human_sim}
\end{wrapstuff}

Fig.~\ref{fig:human_sim} illustrates our adaptive human partner, which combines a vision-language model (VLM)~\cite{qwen35} for high-level decision-making with a rule-based state engine that grounds these decisions in the simulation. The two components form a closed loop: the state engine summarizes the current task state, the VLM reasons and decides the next action, and the engine validates and physically executes it. This design addresses limitations of prior HRC benchmarks, which rely on scripted partners or abstract away physical collaboration (Tab.~\ref{tab:comparison}). Further details of the VLM and the state engine are provided in App.~\ref{app:human_sim}.

\paragrapht{State tracking.} At each step, the state engine extracts structured scene information (object ownership, support relationships, and assembly order) to track recipe progress, evaluate subtask start and success conditions, and identify executable and blocked subtasks with their unmet prerequisites. This enables the human to select among concurrent subtasks while respecting dependencies. For example, multiple canap\'es can be prepared simultaneously, but salmon requires the herb-cheese layer first. Like a real human who corrects the robot's mistakes at the cost of their own progress, the engine resolves assembly faults, such as a misaligned layer or a fallen piece, by adding repair subtasks (\eg, realigning or taking off a layer) to the executable subtasks, which the VLM selects like any other subtask.

\begin{figure*}[t]
\centering
\includegraphics[width=\textwidth]{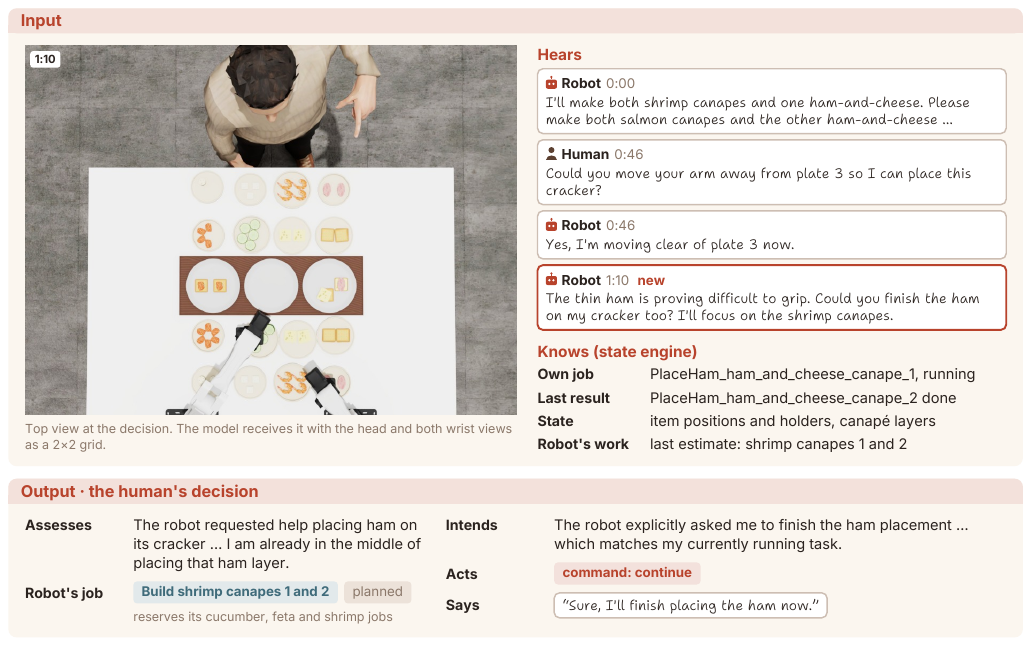}
\vspace{-20pt}
\caption{\textbf{One decision of the simulated human.} Illustration of the Canap\'e task with GPT-6 Astra~\cite{openai2026gpt6astra} as the embodied robot policy. The input combines camera views, the state engine's summary, dialogue, and the robot's previous actions to inform its next decision.}
\label{fig:human_vlm_example}
\end{figure*}

\paragrapht{Decision-making.} The VLM receives recent multi-view observations, dialogue history, the shared recipe, and a task-state summary. It then starts an executable subtask, continues its current skill, or waits, and can send a message to the robot alongside this action. It also tracks subtasks announced by the robot to avoid interference. When communication is enabled, the human coordinates with the robot in natural language without assigning the robot's tasks, for example by answering questions or asking the robot to move out of the human's way. Fig.~\ref{fig:human_vlm_example} shows one such decision in a Canap\'e episode.

\paragrapht{Validation and execution.} The state engine validates each decision against the current simulation state and returns rejected commands with explanations for correction. Valid commands run as whole-body skills. When a skill fails, the human retries it, for example by re-grasping the object or waiting for the partner. The human is a full-body avatar sharing the workspace with the robot, so physical interaction and spatial obstruction are modeled. When the robot obstructs the human's path, the human pauses, requests the robot to move if communication is enabled, and eventually abandons the current subtask to proceed to the next one. The outcomes of executed skills are subsequently returned to the state engine, thereby closing the execution-feedback loop. Further details of the human whole-body skills are provided in App.~\ref{app:human_skills}.

\subsection{Evaluation Modes}
\label{subsec:modes}

Practical collaboration requires real-time decision-making and effective coordination. Accordingly, \method provides four evaluation modes along two dimensions: \textit{inference latency} and \textit{communication availability}, enabling systematic evaluation of practical collaboration performance.

\paragrapht{Inference latency.} In the \textit{latency-free} mode, the simulation pauses during robot inference delays, isolating decision quality from inference time, as in prior work~\cite{chen2026robodojo,astranomy2026,astraembodied2026}. In the \textit{latency-aware} mode, the human continues working in wall-clock time during robot inference, potentially leading to stale robot decisions. Human-side delays, such as reasoning time, are not accounted for, as our primary focus is robot performance and human decision-making naturally proceeds continuously in real-world collaboration.

\paragrapht{Communication availability.} In the \textit{communication-on} mode, partners exchange natural-language messages to communicate intentions, make requests, and announce subtasks. In the \textit{communication-off} mode, the message channel is disabled, requiring the robot to infer human intentions and coordinate actions solely through visual observations. Since both partners share the same recipe, and the robot's goal and recipe are identical in all four modes, this comparison isolates the contribution of explicit communication.

\subsection{Metrics}
\label{subsec:metrics}

We report six metrics to capture multiple dimensions of collaborative performance: episode completion $D$, team efficiency $S$, human burden $B$, human delayed time $W$, robot contribution $C$, and robot response $R$. Every human--robot team (H-R) is compared with scripted human references run on the same seed: human-alone (H) and two humans (H-H). Each episode runs until the task is complete or until the horizon $T$, which is twice the completion time of H.

\paragrapht{Episode completion.} $D$ is the percentage of episodes that complete the task within the horizon $T$. An episode that runs out of time is still scored by the progress it made, so $D$ separates a slow team that finishes from one that does not. A robot that does nothing still reaches $D = 100\%$ when the human finishes alone, so $D$ is read together with the other metrics.

\paragrapht{Team efficiency.} $S$ measures how quickly the human--robot team progresses through the task, relative to the human references. To track progress, we define the remaining work $V(s)$ as the time H would still need to finish from state $s$: the remaining subtasks are planned from $s$, and each is costed with its measured duration in the H episode of the same seed. The task progress $p(t) = 1 - V(s_t)/V(s_0)$ ranges from 0 to 1. It is updated at every state change, decreases when work is undone, and is 0 in a state from which the goal cannot be reached. After an episode ends, its last value is held.

\newpage  %
A team that progresses sooner covers a larger area under this curve, $\mathrm{AUC} = \frac{1}{T}\int_0^T p(t)\,dt$. $S$ places this area between the two references:
\begin{equation}
S = \frac{\mathrm{AUC} - \mathrm{AUC}_{\text{H}}}{\mathrm{AUC}_{\text{H-H}} - \mathrm{AUC}_{\text{H}}},
\label{eq:score}
\end{equation}
so $S = 0$ matches H, $S = 1$ matches H-H, and $S < 0$ indicates less progress over time than the human-alone baseline.

\paragrapht{Human burden.} The human burden $B = (A + V(s_{\text{end}}))/A_{\text{H}}$ measures how much of the work the human performs, where $A$ is the human's active skill time in the episode and $A_{\text{H}}$ that of H on the same seed (for H-H, $A$ counts the first human only). An episode that runs out of time is thus charged its remaining work at H's subtask durations. $B = 1$ for H, $B < 1$ when the human does less active work than H, usually because the robot takes work off the human, and $B = 0.57$ for H-H on average across the tasks.

\paragrapht{Human delayed time.} $W$ measures the time the robot delays the human, comprising three disjoint components: \textit{blocked time}, when the robot obstructs the human's actions or access to shared spaces, \textit{waiting time}, when the human cannot proceed because the robot holds an item needed for its next subtask, and \textit{fixing time}, spent correcting robot errors or setting aside items affected by the robot. We report $W$ as a percentage of H's completion time. $W$ counts the human's waiting only until the robot's last action. Idle time after that point, when no work is left for the human, is excluded, because it means the robot has taken over the remaining work, which a low $B$ already rewards. 

\paragrapht{Robot contribution.} $C$ is the percentage of the completed subtasks that the robot completed. A subtask counts when its result holds at the end of the episode, and it is credited to the partner who carried it out. In Cleanup, the subtasks are its goal conditions: a swept zone, a wiped spill, or a returned tool. Further details of the counted subtasks are provided in App.~\ref{app:tasks}.

\paragrapht{Robot response.} $R$ is the time the robot needs for one decision, from sending its observation to the model until the answer arrives, taken as the median over the decisions of an episode. A decision corresponds to one model call for an agent or one action-chunk inference for a VLA, which runs on a single NVIDIA H100 GPU in simulation.

\section{Experiments}
\label{sec:experiments}

Our experiments address the following questions. \textbf{(Q1)} Do human--robot teams using frontier agents or VLA models outperform humans working alone, and does the robot's contribution improve team performance? \textbf{(Q2)} What are the sources of collaborative failure? \textbf{(Q3)} How does robot inference latency affect collaboration performance? \textbf{(Q4)} How much does communication improve collaboration performance, and how does it relate to inference latency? \textbf{(Q5)} How often do the human and the robot come into contact in terms of safety? \textbf{(Q6)} Do findings from simulation generalize to real-world collaboration?

\subsection{Baselines}
\label{subsec:baselines}

\paragrapht{Frontier agents.} We evaluate four frontier generalist embodied agents zero-shot as primary baselines: GPT-6 Astra~\cite{openai2026gpt6astra}, Gemini 4 Argon~\cite{google2026gemini4argon}, Claude Opus 5.5~\cite{anthropic2026opus55}, and Claude Fable 5.2~\cite{anthropic2026fable52}. Following prior works, agents manipulate the robot by outputting absolute end-effector targets~\cite{astranomy2026,astraembodied2026}. All agents receive the same prompt (the interface, a one-sentence goal, and the shared recipe) without collaborative demonstrations, and they are queried through OpenRouter at medium reasoning effort. Further details of the robot interface, the prompt, and the cost of each agent are provided in App.~\ref{sec:robot}.

\paragrapht{VLA models.} We also evaluate two VLA models zero-shot, $\pi_{0.5}$~\cite{intelligence2025pi05} and MolmoAct~2~\cite{fang2026molmoact2actionreasoningmodels}, starting from public checkpoints fine-tuned on bimanual YAM demonstrations. We do not fine-tune them further, since collaborative demonstrations would be scripted scenarios, whereas the benchmark evaluates how a policy adapts to a partner whose behavior is not scripted. Each VLA takes three camera images, the joint state, and a short instruction, and outputs 1\,s of joint targets, run by the same executor as the agents' motions.

As VLAs cannot converse, we evaluate three configurations: VLA-only with a fixed goal instruction, VLA+Planner instructed by the simulated human's planner, and VLA+Agent instructed by GPT-6 Astra, which also communicates when communication is on. Further details are provided in App.~\ref{subsec:vla}.

\subsection{Main Results}
\label{subsec:main_results}
\label{subsec:exp_setup}

\paragrapht{Setup.} We conduct five rollouts for each task under all four evaluation modes, resulting in 400 agent episodes (4 agents $\times$ 5 tasks $\times$ 4 modes $\times$ 5 rollouts $=$ 400 episodes). The VLA baselines add 500 episodes: the two VLAs alone run only without communication (2 VLAs $\times$ 5 tasks $\times$ 2 modes $\times$ 5 rollouts $=$ 100 episodes), and the four instructed VLAs run in all four modes (4 VLAs $\times$ 5 tasks $\times$ 4 modes $\times$ 5 rollouts $=$ 400 episodes). Each episode is evaluated against human reference baselines (\ie, human-alone and two-humans) run with the identical random seed. We report the mean over the five rollouts of each combination.

\begin{table*}[t]
\centering
\footnotesize
\caption{\textbf{Main results in simulation.} Mean over five rollouts per task, then over the five tasks and both communication settings. $D$: episode completion (\%), $S$: team efficiency, $B$: human burden, $W$: human delayed time (\% of H's completion time), $C$: robot contribution (\%), $R$: robot response (s), for an instructed VLA that of the instructing model. $^\dagger$Without communication only.}
\label{tab:main_sim_avg}
\vspace{-4pt}
\setlength{\tabcolsep}{6pt}
\renewcommand{\arraystretch}{1.05}
\ifdefined\pwmode\else
  \newlength{\pwmode}\newlength{\pwD}\newlength{\pwS}\newlength{\pwB}\newlength{\pwW}\newlength{\pwC}\newlength{\pwR}\newlength{\pwagent}\newlength{\pwextra}
  \newlength{\pwBl}\newlength{\pwWa}\newlength{\pwFx}
\fi
\ifdefined\pwgroup\else\newlength{\pwgroup}\fi
\settowidth{\pwmode}{Latency-aware}%
\settowidth{\pwgroup}{baselines}%
\settowidth{\pwD}{100}%
\settowidth{\pwS}{$-$3.61}%
\settowidth{\pwB}{1.44}%
\settowidth{\pwW}{58.1}%
\settowidth{\pwC}{22.2}%
\settowidth{\pwR}{33.1}%
\settowidth{\pwagent}{MolmoAct 2 + Gemini 4 Argon}%
\setlength{\pwextra}{\dimexpr\linewidth-\pwmode-\pwgroup-\pwagent-\pwD-\pwS-\pwB-\pwW-\pwC-\pwR-18\tabcolsep\relax}%
\addtolength{\pwagent}{0.25\pwextra}%
\addtolength{\pwD}{0.1250\pwextra}\addtolength{\pwS}{0.1250\pwextra}\addtolength{\pwB}{0.1250\pwextra}%
\addtolength{\pwW}{0.1250\pwextra}\addtolength{\pwC}{0.1250\pwextra}\addtolength{\pwR}{0.1250\pwextra}%
\begin{tabular}{ll>{\raggedright\arraybackslash}p{\pwagent}w{c}{\pwD}w{c}{\pwS}w{c}{\pwB}w{c}{\pwW}w{c}{\pwC}w{c}{\pwR}}
\toprule
 & & & \multicolumn{2}{c}{Team} & \multicolumn{2}{c}{Human} & \multicolumn{2}{c}{Robot} \\
\cmidrule(lr){4-5}\cmidrule(lr){6-7}\cmidrule(l){8-9}
\textbf{Mode} & & \textbf{Policy} & $D\uparrow$ & $S\uparrow$ & $B\downarrow$ & $W\downarrow$ & $C\uparrow$ & $R\downarrow$ \\
\midrule
\rowcolor{black!5} & & H (human alone) & 100 & 0.00 & 1.00 & 0.0 & -- & -- \\
\rowcolor{black!5}\multirow{-2}{*}{\textit{Reference}} & & H-H (two humans) & 100 & 1.00 & 0.57 & 0.0 & -- & -- \\
\midrule
\multirow{10}{*}{Latency-free} & \multirow{4}{*}{\shortstack[l]{Frontier\\agents}} & GPT-6 Astra & 64 & $-$2.28 & 1.26 & 39.9 & 9.9 & 5.3 \\
 &  & Gemini 4 Argon & 72 & $-$2.60 & 1.30 & 44.8 & 10.6 & 24.1 \\
 &  & Claude Opus 5.5 & 66 & $-$3.06 & 1.29 & 53.2 & 8.0 & 5.7 \\
 &  & Claude Fable 5.2 & 70 & $-$2.32 & 1.29 & 49.1 & 13.3 & 9.2 \\
\cmidrule(l){2-9}
 & \multirow{6}{*}{\shortstack[l]{VLA\\models}} & $\pi_{0.5}$$^\dagger$ & 100 & $-$0.36 & 1.06 & 4.6 & 0.0 & 0.04 \\
 &  & $\pi_{0.5}$ + Planner & 96 & $-$0.82 & 1.08 & 1.5 & 0.0 & 13.0 \\
 &  & $\pi_{0.5}$ + GPT-6 Astra & 96 & $-$0.87 & 1.07 & 4.5 & 0.0 & 3.8 \\
 &  & MolmoAct 2$^\dagger$ & 52 & $-$2.34 & 1.47 & 44.6 & 0.0 & 0.16 \\
 &  & MolmoAct 2 + Planner & 74 & $-$2.12 & 1.19 & 21.3 & 0.0 & 13.6 \\
 &  & MolmoAct 2 + GPT-6 Astra & 84 & $-$1.54 & 1.18 & 20.6 & 0.0 & 4.1 \\
\midrule
\multirow{10}{*}{Latency-aware} & \multirow{4}{*}{\shortstack[l]{Frontier\\agents}} & GPT-6 Astra & 58 & $-$3.39 & 1.25 & 47.5 & 2.0 & 4.8 \\
 &  & Gemini 4 Argon & 60 & $-$2.14 & 1.29 & 36.0 & 0.1 & 23.7 \\
 &  & Claude Opus 5.5 & 58 & $-$2.36 & 1.25 & 43.8 & 2.1 & 5.5 \\
 &  & Claude Fable 5.2 & 64 & $-$2.25 & 1.26 & 39.3 & 0.3 & 17.8 \\
\cmidrule(l){2-9}
 & \multirow{6}{*}{\shortstack[l]{VLA\\models}} & $\pi_{0.5}$$^\dagger$ & 96 & $-$0.42 & 1.05 & 4.3 & 0.0 & 0.04 \\
 &  & $\pi_{0.5}$ + Planner & 98 & $-$0.51 & 1.07 & 1.6 & 0.0 & 12.6 \\
 &  & $\pi_{0.5}$ + GPT-6 Astra & 92 & $-$1.21 & 1.10 & 1.3 & 0.0 & 3.6 \\
 &  & MolmoAct 2$^\dagger$ & 72 & $-$1.55 & 1.28 & 21.9 & 0.0 & 0.16 \\
 &  & MolmoAct 2 + Planner & 90 & $-$0.71 & 1.11 & 13.9 & 0.0 & 12.8 \\
 &  & MolmoAct 2 + GPT-6 Astra & 76 & $-$2.01 & 1.18 & 31.5 & 0.0 & 4.0 \\
\bottomrule
\end{tabular}
\vspace{-8pt}
\end{table*}

\paragrapht{Teams underperform a single human.}
Tab.~\ref{tab:main_sim_avg} reports the collaboration results of every embodied policy, averaged over the five tasks and shown separately for the two latency modes, each averaged over communication on and off. No embodied policy outperforms the human working alone: $S$ is negative for every agent and VLA robot in both latency modes, and $B$ exceeds 1 throughout, so the human works more than when working alone. Part of this gap reflects the human model: next to an idle robot, the VLM-driven human of the teams already reaches $S=-0.33$ against the scripted reference human. Unlike the VLA robots, which complete no subtask ($C=0$), the frontier agents take over part of the work, with $C$ of 8.0--13.3\% in the latency-free mode. However, this contribution does not help the team as the agents get in the human's way and delay the human by 40--53\% of H's completion time ($W$), so their $S$ of $-3.06$ to $-2.28$ is lower than that of most VLA robots, and their $B$ stays between 1.26 and 1.30. $\pi_{0.5}$, in contrast, rarely gets in the human's way ($W \leq 4.6\%$), and alone it stays closest to the solo level ($S$ of $-0.36$ and $-0.42$). In the latency-aware mode, the agents' slow decisions, from about 5\,s for GPT-6 Astra and Claude Opus 5.5 to about 24\,s for Gemini 4 Argon ($R$), leave them little chance to act: their $C$ falls to at most 2.1\%, and they finish only 58--64\% of the episodes, against 64--72\% without latency. Further details of the results per mode and per task are provided in App.~\ref{app:episodes}.

\newpage  %
\paragrapht{Contribution is not help.} The episodes of each agent confirm that taking over work does not make the robot helpful. Without latency, the robot completes at least one subtask ($C>0$) in 117 of the 200 episodes, but $B$ falls below 1 in only 24 of them. In these 117 episodes, the human is delayed by a mean of 55\% of H's completion time, compared with 36\% in the episodes without robot contribution. A robot that takes over work thus also gets in the human's way, and $C$ alone does not reflect how helpful the robot is. With latency, the robot completes a subtask in only 28 of the 200 episodes. Differences between agents are small: within a task and mode, the gap between the best and the worst agent's mean $S$ is smaller than the spread of a single agent over its five rollouts, with a mean gap of 2.30 over the 20 task--mode pairs and a mean spread of 3.57 over the 80 agent--task--mode combinations.

\paragrapht{VLA baselines.}\label{subsec:vla_results} The VLA models take over no work, so without communication their cost to the human comes only from getting in the way, and this depends on who chooses their subtasks. With MolmoAct~2 alone, the human spent a mean of 38\,s per episode blocked by the robot. This was 39\,s with GPT-6 Astra choosing subtasks, most of it in Fruit Skewer, and fell to 23\,s with the planner. $\pi_{0.5}$ alone barely acts: across its 50 episodes, the human spent 205\,s blocked in total, about 4\,s per episode. Tab.~\ref{tab:main_sim} and Figs.~\ref{fig:vla_main} and~\ref{fig:qual_vla} in the appendix give every mode, the means per task, and two failure episodes.

\begin{figure*}[t]
\centering
\includegraphics[width=\textwidth]{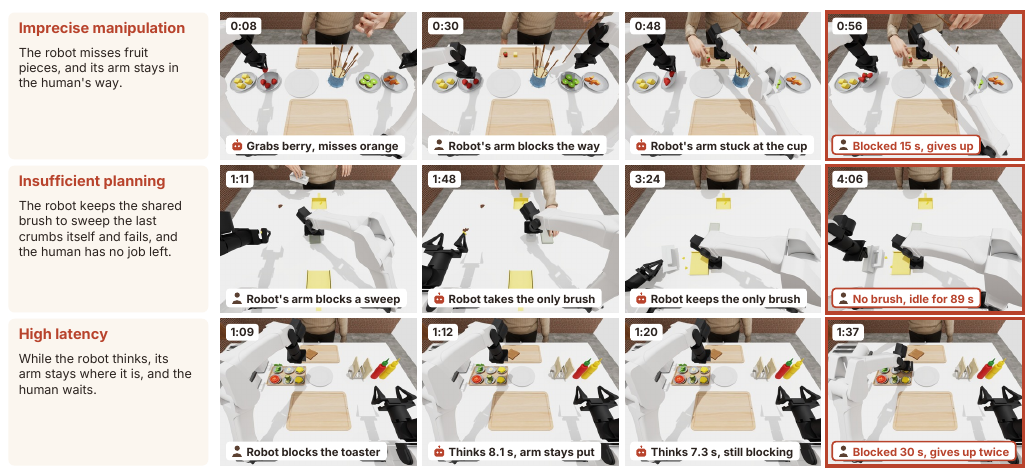}
\vspace{-20pt}
\caption{\textbf{Robot failure visualizations.} Frames captured by the robot's head-mounted camera from three GPT-6 Astra episodes, with the moment of failure outlined in red.}
\label{fig:qual_failures}
\end{figure*}

\subsection{Sources of Collaborative Failure}
\label{subsec:capability}

Collaborative failures cannot be attributed to a single robot capability. Rather, imprecise manipulation, insufficient planning, and high inference latency compound in the shared workspace, where robot actions obstruct the human and introduce errors that require subsequent human recovery. We examine these factors individually, each of which appears in all five tasks, and then analyze their combined impact on the human.

\paragrapht{Imprecise manipulation.} A helpful teammate must take over physical steps, not only hand over parts, yet the agents' manipulation is imprecise in every task. In each task, 15--18\% of the agents' decisions end in a failed motion, as the arm cannot reach the commanded pose or is stopped before it gets there, between 6.6 failed motions per episode in Sandwich and 15.0 in Fruit Skewer. Even when a motion succeeds, the item often ends up in the wrong place, and the human must fix it. In Canap\'e, the human repairs robot-placed layers and plates 157 times, for instance realigning or removing a misplaced layer. In Sandwich, the human removes 27 wrongly placed layers, and in S'mores, it recovers a skewer the robot released 82 times. The most precise step, threading in Fruit Skewer, is left entirely to the human: the agents thread none of the 831 pieces, and mostly fetch instead, placing 293 of the 458 pieces they pick up on the human's side.

\newpage  %
\paragrapht{Insufficient planning.} Collaboration pays off only if the robot takes subtasks off the human and stays out of the way of the rest. The agents seldom do either, in any task. They rarely reduce the human's work: $B<1$ in only 1 to 29 of the 80 episodes of a task (Fruit Skewer 1, Sandwich 6, Cleanup 7, Canap\'e 12, S'mores 29). They also fail to yield: the robot blocks the human in 52 to 80 of the 80 episodes of every task, for 19 to 96\,s per episode on average, as its arm often stays where the human must reach next, although the interface lets an agent move its arm away at any time. Retracting after every motion would hide this failure, but would sweep the arm through the shared space before every action. Where the partners share items, the agents also hold them too long: the human waits for an item the robot holds for 17\,s per episode in S'mores and 29\,s in Cleanup. In addition, the agents claim subtasks they complete late and promise work they are too slow to deliver: in one Canap\'e episode with latency, the robot announces four of the six canap\'es but places only one cracker, and the human waits 22\,s for a cucumber base the robot promised.

\paragrapht{High inference latency.} In real-world collaboration the human keeps working while the robot thinks, so a slow decision leaves the robot acting on an outdated state. With a median decision time of 5--24\,s ($R$), the agents decide only 6.0--7.9 times per minute in the latency-aware mode of each task, instead of about 30 without latency, and each obstruction persists until the next decision. Outside Fruit Skewer, where the agents complete no subtask in either mode, their $C$ drops with latency from 7.3--19.6\% to at most 2.2\%.

\begin{wrapstuff}[r,type=figure,width=0.5\linewidth,voffset=0.25\baselineskip]
  \centering
  \includegraphics[width=\linewidth]{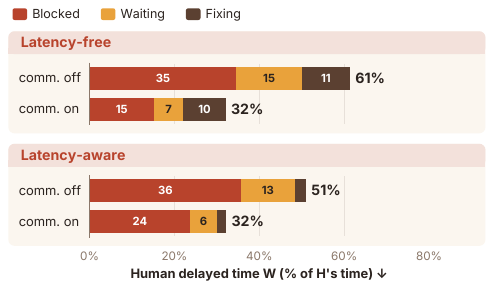}
\caption{\textbf{Human delayed time $W$.} Time the human loses to the robot (mean over agents and tasks), split into \emph{blocked}, \emph{waiting}, and \emph{fixing}.}
  \label{fig:waiting}
\end{wrapstuff}

\paragrapht{Compounded impact on the human.} Fig.~\ref{fig:waiting} shows how these factors compound into the human delayed time $W$, where every robot failure costs the human time. Averaged over agents and modes, the human loses 37--55\% of H's completion time in each task. Time spent \emph{blocked} by the robot is the largest component of $W$ in every mode (8--40\% of H's completion time across agents and modes) and in every task. The second is \emph{fixing} robot errors in Sandwich and Canap\'e, where the human repairs misplaced layers, and \emph{waiting} for held items in S'mores and Cleanup, where the partners share items. In every task, the half of the 80 episodes in which the human loses more time to the robot has the lower mean $S$, for instance $-10.09$ against $-3.81$ in Sandwich. The full breakdown of human delay by mode and agent is shown in Fig.~\ref{fig:waiting_agents} of the appendix.

\paragrapht{Examples.} Fig.~\ref{fig:qual_failures} shows one GPT-6 Astra episode for each failure source. In Fruit Skewer, the robot only fetches fruit, its grasps often miss, and its arm blocks the human for 63\,s in total, so the team finishes after 253\,s against 188\,s for H. In Cleanup without communication, the robot holds the shared towel four times and then keeps the one brush for 121\,s, trying to sweep the last crumbs into its own dustpan, so the human has no job left for the last 89\,s and the episode runs out of time. With latency, in Sandwich, the robot's arm stays at the toaster for 30\,s while the robot thinks for up to 8.1\,s per decision, so the human can neither take the toast out nor put down what it holds, and the sandwich is unfinished at the time limit.

\subsection{Effect of Inference Latency}
\label{subsec:latency}
Latency changes how the agents fail rather than whether they fail. Averaged over communication in Tab.~\ref{tab:main_sim_avg}, it removes almost all of the agents' contribution, yet it raises $S$ for three of the four agents, as a robot that acts less also blocks the human less: their $W$ falls from 45--53\% to 36--44\%. Only GPT-6 Astra, whose $W$ rises from 40\% to 47\%, loses $S$ with latency. Without Sandwich, whose $S$ spans the widest range, latency raises $S$ only for Claude Opus 5.5. Per task, latency lowers $S$ in 20 of the 40 agent--task--communication comparisons, depending on how much the robot's arm gets in the human's way. In Fruit Skewer and Cleanup, it lowers $S$ in 6 and 8 of the 8 comparisons, as the arm stays in the human's path while the robot thinks: the blocked time per episode roughly doubles (62 to 130\,s and 19 to 41\,s), the mean $S$ falls ($-1.32$ to $-2.37$ and $-1.53$ to $-2.99$), and fewer episodes finish within the horizon (88 to 43\% and 58 to 40\%).

\newpage  %
In Sandwich, Canap\'e, and S'mores, latency lowers $S$ in only 2, 3, and 1 of the 8 comparisons, as the slower robot acts less and gets in the way less: $W$ falls (56 to 37\%, 51 to 24\%, and 53 to 20\%), and the mean $S$ stays the same or rises ($-7.75$ to $-6.16$, $-0.55$ in both modes, and $-1.68$ to $-0.61$). Further details of the results per task and per mode are provided in App.~\ref{app:episodes}.

\subsection{Effect of Communication}
\label{subsec:comm}
In human teams, communication is the primary means of coordinating actions (\eg, resolving conflicts) and dividing work. Without latency, communication improves the five-task mean $S$ of all four agents (\eg, Claude Opus 5.5 from $-4.27$ to $-1.86$) and more than halves the blocked share of $W$, from 35\% to 15\% of H's completion time (Fig.~\ref{fig:waiting}), as the robot almost always complies when asked to move. Per task, it shortens the human's blocked time most in Fruit Skewer (102 to 23\,s per episode) and Sandwich (34 to 6\,s), and it improves $S$ for all four agents in these two tasks, for three in Cleanup, for two in S'mores, and for only one in Canap\'e, where the partners work at separate stations and the blocked time stays at 24\,s. Communication thus helps the robot stay out of the human's way, but it cannot make up for poor manipulation or planning.

This benefit depends on timely responses, which couples communication with latency. With latency, requests wait until the robot's next decision, often after the human has moved on. We count a request to move as ignored when the human's paused job does not resume within 5\,s of the robot's next decision. By this count, the robot ignores 13--41\% of requests with latency, versus 0--16\% without latency. S'mores is left out, as its simulated human voices most requests outside a logged pause. With latency, the human gives up 57 of 195 requests before the robot clears the way, and clearing takes 7.2\,s on average (90th percentile 12.3\,s). Without latency, 6 of 190 are given up, and clearing takes 1.8\,s on average. With latency, communication still improves $S$ in 13 of the 20 agent--task combinations, against 14 without latency: for all four agents in Fruit Skewer and Cleanup, where it still shortens the blocked time (168 to 93\,s and 46 to 37\,s per episode), for three in S'mores, and for only one in Sandwich and Canap\'e. Over the five tasks, communication raises the mean $S$ by 1.37 without latency but by only 0.36 with latency. This gap comes from Sandwich: over the other four tasks, the gain is 0.59 without latency and 0.65 with it. Responsiveness thus requires the robot to handle requests while reasoning.

\subsection{Safety}
\label{subsec:safety}

\begin{wrapstuff}[r,type=figure,width=0.32\linewidth,voffset=0.75\baselineskip]
\centering
\includegraphics[width=\linewidth]{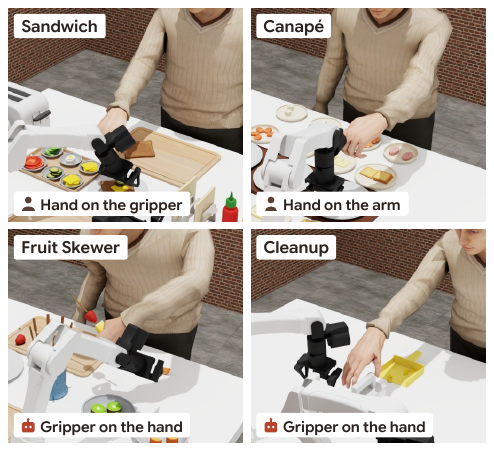}
\setlength{\abovecaptionskip}{-5pt}
\caption{\textbf{Human--robot contacts.} Each contact is labeled with the partner who initiated it.}
\label{fig:qual_contacts}
\end{wrapstuff}
Tab.~\ref{tab:supp_safety} reports how often the human and the robot touch, a risk for any robot that shares the workspace, and Fig.~\ref{fig:qual_contacts} shows one contact in each of four tasks. A contact is an overlap between a robot and a human collision shape in the saved states, where overlaps less than 1\,s apart count as one event, hand-overs are excluded, and each event is attributed to the partner that approached the other or, if neither did, to the faster one. Contacts occur in every task, in 14--50\% of the episodes, and most often where the partners share the workspace: 0.70 per episode in Fruit Skewer and 0.45 in Cleanup, against 0.15--0.26 in the other tasks. The robot initiates most of them, except in Cleanup, where the human initiates 0.28 of the 0.45 contacts per episode. Communication reduces contacts in both latency modes, from 0.51 to 0.37 per episode without latency and from 0.29 to 0.22 with latency, and in most tasks. In a shared workspace, neither partner can see what the other plans to reach for next, and a short announcement or a request to move lets the other partner wait or take another route. The same words that divide the work thus also keep the arms apart, so communication matters for safety as well as for efficiency. With latency, the robot acts less and causes fewer contacts in every task (0.40 to 0.15 per episode without communication), but its arm stays in the shared workspace while the model computes, and contacts caused by the human rise (0.11 to 0.14). With communication on, human-caused contacts stay low without latency (0.01) but rise to 0.12 with latency, mostly in Cleanup.

\begin{table}[t]
\centering
\footnotesize
\caption{\textbf{Human--robot contact.} Contacts per episode, split by the partner that initiated them, and the share of episodes with a contact (Ep.). Task and mode rows pool the four frontier agents over 400 episodes, and each agent or VLA row covers its 100 episodes, or 50 for $^\dagger$, which runs without communication only.}
\vspace{-5pt}
\label{tab:supp_safety}
\setlength{\tabcolsep}{2.6pt}
\ifdefined\tabfourrow\else\newlength{\tabfourrow}\fi
\setlength{\tabfourrow}{\arraystretch\dimexpr(\ht\strutbox+\dp\strutbox)*28/25\relax}%
\providecommand{\tabfourstrut}{\rule[-0.3\tabfourrow]{0pt}{\tabfourrow}}%
\begin{tabular}[t]{@{}llcccc@{}}
\toprule
 & & & \multicolumn{3}{c}{Contacts / episode} \\
\cmidrule(lr){4-6}
 & & Ep. & All & Robot & Human \\
\midrule
\multirow{5.44}{*}{Tasks} & \tabfourstrut Sandwich & 24\% & 0.26 & 0.18 & 0.09 \\
 & \tabfourstrut Canap\'e & 14\% & 0.15 & 0.10 & 0.05 \\
 & \tabfourstrut Fruit Skewer & 50\% & 0.70 & 0.64 & 0.06 \\
 & \tabfourstrut S'mores & 14\% & 0.18 & 0.18 & 0.00 \\
 & \tabfourstrut Cleanup & 31\% & 0.45 & 0.18 & 0.28 \\
\midrule
\multirow{4.33}{*}{Modes} & \tabfourstrut Lat.\ free, comm.\ on & 29\% & 0.37 & 0.36 & 0.01 \\
 & \tabfourstrut Lat.\ free, comm.\ off & 35\% & 0.51 & 0.40 & 0.11 \\
 & \tabfourstrut Lat.\ aware, comm.\ on & 16\% & 0.22 & 0.10 & 0.12 \\
 & \tabfourstrut Lat.\ aware, comm.\ off & 26\% & 0.29 & 0.15 & 0.14 \\
\bottomrule
\end{tabular}\hspace{1.2em}%
\begin{tabular}[t]{@{}llcccc@{}}
\toprule
 & & & \multicolumn{3}{c}{Contacts / episode} \\
\cmidrule(lr){4-6}
 & & Ep. & All & Robot & Human \\
\midrule
\multirow{4}{*}{Agents} & GPT-6 Astra & 25\% & 0.32 & 0.22 & 0.10 \\
 & Gemini 4 Argon & 26\% & 0.37 & 0.23 & 0.14 \\
 & Claude Opus 5.5 & 25\% & 0.33 & 0.27 & 0.06 \\
 & Claude Fable 5.2 & 30\% & 0.37 & 0.29 & 0.08 \\
\midrule
\multirow{6}{*}{VLAs} & $\pi_{0.5}$$^\dagger$ & 12\% & 0.28 & 0.22 & 0.06 \\
 & $\pi_{0.5}$ + Planner & 0\% & 0.00 & 0.00 & 0.00 \\
 & $\pi_{0.5}$ + GPT-6 Astra & 1\% & 0.03 & 0.02 & 0.01 \\
 & MolmoAct 2$^\dagger$ & 52\% & 2.38 & 1.98 & 0.40 \\
 & MolmoAct 2 + Planner & 19\% & 0.61 & 0.51 & 0.10 \\
 & MolmoAct 2 + GPT-6 Astra & 24\% & 0.69 & 0.62 & 0.07 \\
\bottomrule
\end{tabular}
\vspace{-6pt}
\end{table}

\subsection{Real-World Evaluation}
\label{subsec:real}
\begin{wrapstuff}[r,type=figure,width=0.42\linewidth,voffset=0.25\baselineskip]
\centering
\includegraphics[width=\linewidth]{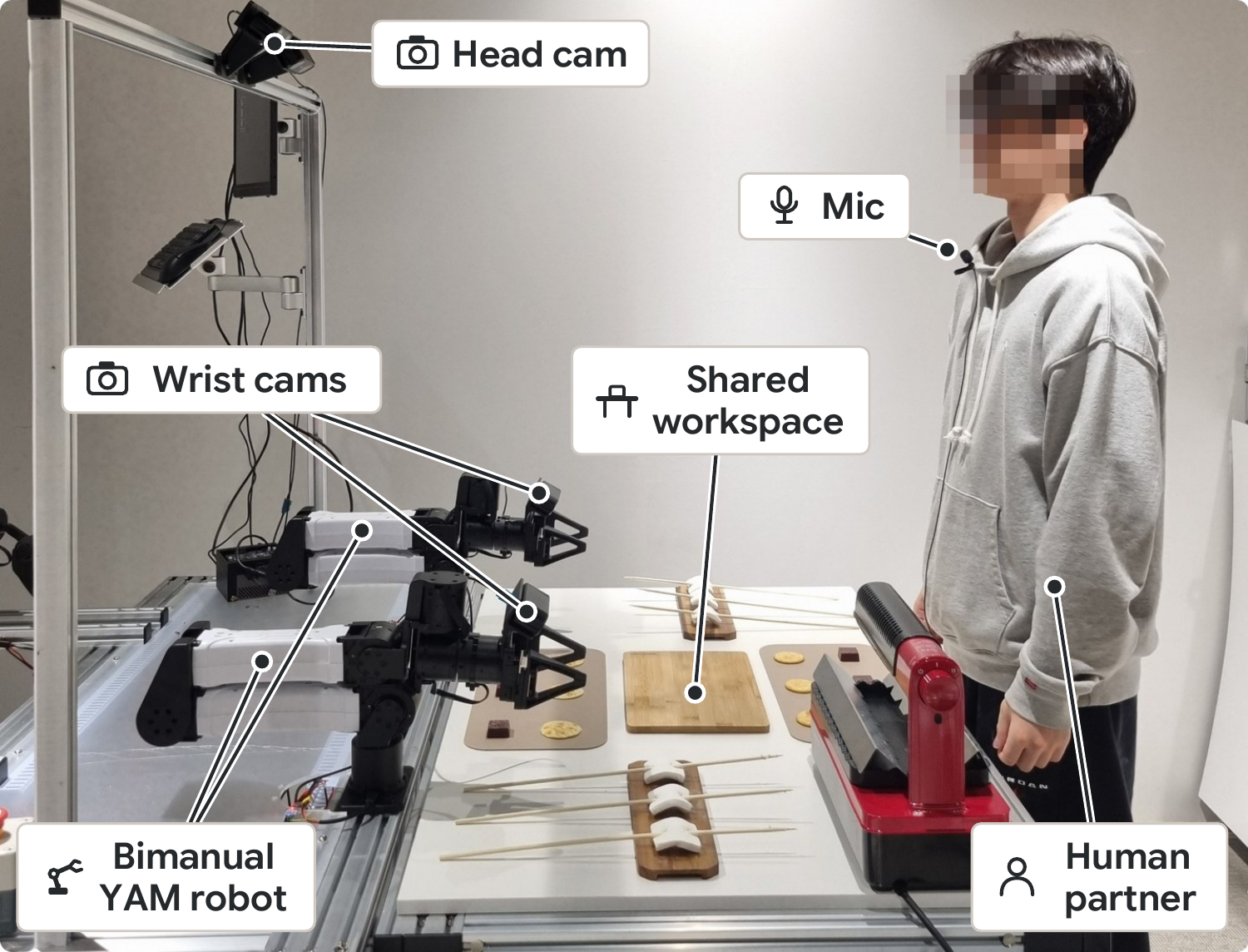}
\setlength{\abovecaptionskip}{-5pt}
\caption{\textbf{Real-world setup.} The S'mores task is shown as an example.}
\label{fig:real_setup}
\end{wrapstuff}

Fig.~\ref{fig:real_setup} shows the real-world setup, which tests whether our findings persist in real-world collaboration. A real participant replaces the simulated human, while the robot, interface, prompt, and metrics stay the same, except that the real arms hold still during model calls for safety. All trials use the latency-aware mode, as pausing a real participant during robot inference is impractical, and for safety, participants are instructed not to approach the robot too closely. Five participants took part. With communication on, the participant speaks through a push-to-talk microphone, the transcript reaches the model with its next observation, and the robot's messages are shown as text on a dashboard. Every trial is scored against real references recorded with one participant alone (H) and with two participants (H-H), and a teleoperated reference (H-R), in which a second person controls the robot, shows what the same hardware can contribute. Further details of the setup, the participants, the scoring, and the results per agent and task are provided in App.~\ref{app:real}.

\paragrapht{Collaboration results.}
Tab.~\ref{tab:main_real_avg} reports the real-world results, averaged over the five tasks and over communication on and off. As in simulation, no embodied policy outperforms the participant alone. The frontier agents reach $S$ between $-2.69$ and $-2.05$ with $B$ between 1.23 and 1.34, complete at most 5.1\% of the subtasks, and delay the participant by 33--53\% of H's completion time, while the VLA robots stay closer to the solo level ($S$ of $-1.16$ to $-0.23$) but complete no subtask. Per task, the mean $S$ over three trials is negative in 39 of the 40 agent--mode--task combinations (the exception is GPT-6 Astra in Cleanup with communication, $S=0.63$), and the participant's burden exceeds the solo level in 28 of them. With a second person teleoperating the robot next to the participant (H-R, teleop.), the team outperforms the participant alone ($S=0.69$, $B=0.78$), and the robot completes 27.6\% of the subtasks while barely delaying the participant ($W=7.5\%$). A well-controlled robot can thus take real work off the participant, although on average the team still stays below two participants.

\begin{table*}[t]
\centering
\footnotesize
\caption{\textbf{Main results in the real world.} Latency-aware mode, mean over three trials per task, then over the five tasks and both communication settings. $D$: episode completion (\%), $S$: team efficiency, $B$: human burden, $W$: human delayed time (\% of H's completion time), $C$: robot contribution (\%), $R$: robot response (s). $^\dagger$Without communication only.}
\label{tab:main_real_avg}
\vspace{-4pt}
\setlength{\tabcolsep}{6pt}
\renewcommand{\arraystretch}{1.05}
\ifdefined\pwmode\else
  \newlength{\pwmode}\newlength{\pwD}\newlength{\pwS}\newlength{\pwB}\newlength{\pwW}\newlength{\pwC}\newlength{\pwR}\newlength{\pwagent}\newlength{\pwextra}
  \newlength{\pwBl}\newlength{\pwWa}\newlength{\pwFx}
\fi
\settowidth{\pwmode}{Latency-aware,}%
\settowidth{\pwD}{100}%
\settowidth{\pwS}{$-$3.61}%
\settowidth{\pwB}{1.44}%
\settowidth{\pwW}{58.1}%
\settowidth{\pwC}{22.2}%
\settowidth{\pwR}{33.1}%
\settowidth{\pwagent}{MolmoAct 2 + Gemini 4 Argon}%
\setlength{\pwextra}{\dimexpr\linewidth-\pwmode-\pwagent-\pwD-\pwS-\pwB-\pwW-\pwC-\pwR-16\tabcolsep\relax}%
\addtolength{\pwagent}{0.25\pwextra}%
\addtolength{\pwD}{0.1250\pwextra}\addtolength{\pwS}{0.1250\pwextra}\addtolength{\pwB}{0.1250\pwextra}%
\addtolength{\pwW}{0.1250\pwextra}\addtolength{\pwC}{0.1250\pwextra}\addtolength{\pwR}{0.1250\pwextra}%
\begin{tabular}{l>{\raggedright\arraybackslash}p{\pwagent}w{c}{\pwD}w{c}{\pwS}w{c}{\pwB}w{c}{\pwW}w{c}{\pwC}w{c}{\pwR}}
\toprule
 & & \multicolumn{2}{c}{Team} & \multicolumn{2}{c}{Human} & \multicolumn{2}{c}{Robot} \\
\cmidrule(lr){3-4}\cmidrule(lr){5-6}\cmidrule(l){7-8}
\makebox[\pwmode]{} & \textbf{Policy} & $D\uparrow$ & $S\uparrow$ & $B\downarrow$ & $W\downarrow$ & $C\uparrow$ & $R\downarrow$ \\
\midrule
\rowcolor{black!5} & H (human alone) & 100 & 0.00 & 1.00 & 0.0 & -- & -- \\
\rowcolor{black!5} & H-H (two humans) & 100 & 1.00 & 0.65 & 0.0 & -- & -- \\
\rowcolor{black!5}\multirow{-3}{*}{\textit{Reference}} & H-R (teleop.) & 100 & 0.69 & 0.78 & 7.5 & 27.6 & -- \\
\midrule
\multirow{4}{*}{\shortstack[l]{Frontier\\agents}} & GPT-6 Astra & 80 & $-$2.69 & 1.32 & 49.5 & 5.1 & 7.0 \\
& Gemini 4 Argon & 70 & $-$2.40 & 1.23 & 52.9 & 0.0 & 35.9 \\
& Claude Opus 5.5 & 80 & $-$2.05 & 1.34 & 32.7 & 0.6 & 6.6 \\
& Claude Fable 5.2 & 90 & $-$2.40 & 1.25 & 43.1 & 3.1 & 11.0 \\
\midrule
\multirow{4}{*}{\shortstack[l]{VLA\\models}} & $\pi_{0.5}$$^\dagger$ & 100 & $-$0.23 & 1.03 & 1.4 & 0.0 & 0.6 \\
& $\pi_{0.5}$ + GPT-6 Astra & 100 & $-$0.46 & 1.08 & 0.1 & 0.0 & 4.9 \\
& MolmoAct 2$^\dagger$ & 80 & $-$1.16 & 1.12 & 36.9 & 0.0 & 0.6 \\
& MolmoAct 2 + GPT-6 Astra & 100 & $-$1.12 & 1.08 & 18.0 & 0.0 & 5.0 \\
\bottomrule
\end{tabular}
\vspace{-8pt}
\end{table*}

\paragrapht{Results across tasks.}
As in simulation, the result depends on the task structure. Canap\'e, where the partners work in parallel at separate stations, stays closest to the solo level with a mean $S$ of $-0.59$. Sandwich, whose sequential layers leave little room for parallel work, and Fruit Skewer, which demands the most precise manipulation, are far harder ($S=-3.51$ and $-5.72$). In these two tasks the partners cannot simply work side by side, so the robot's slow or failed motions hold the participant up directly. They are also the only tasks in which no agent completes a single subtask ($C=0$), so the participant pays for the robot's presence and gets no work in return. The teleoperated robot, in contrast, takes over subtasks in all five tasks, which indicates that the limit lies in the policies rather than in the hardware or the tasks.

\paragrapht{Effect of communication.}
All real-world trials run with latency, and communication brings only a limited benefit, as it does with latency in simulation. With communication, only GPT-6 Astra improves clearly (five-task mean $S$ from $-2.99$ to $-2.39$), while the other three agents change by at most 0.11, and per task, communication improves $S$ in only half of the 20 agent--task combinations. The gains are most consistent in Fruit Skewer and Cleanup, the same two tasks in which communication helps all four agents with latency in simulation. The likely bottleneck is responsiveness rather than what is said. A spoken request reaches the model only with its next observation, and the robot then needs several seconds to respond, or more than half a minute in the case of Gemini 4 Argon, so a request to move takes effect late. Further details of the results per communication setting are provided in App.~\ref{app:real}.

\paragrapht{VLA models.}
As in simulation, the VLA models take over no work, and their cost to the participant depends on who chooses their subtasks. $\pi_{0.5}$ barely acts, and its teams therefore stay close to the solo level, alone or instructed by GPT-6 Astra. MolmoAct~2 moves its arms through the shared workspace, and alone it delays the participant about as much as the frontier agents do ($W=36.9\%$ of H's completion time). With GPT-6 Astra choosing its subtasks, this delay falls to about a third without communication (12.0\%). The VLA teams thus stay closer to the solo level than the frontier agents' teams, but not because their robots help, as they complete no subtask and the least active one costs the participant the least. Further details of the VLA results per task are provided in App.~\ref{app:real}.

\begin{figure*}[t]
\centering
\captionsetup[subfigure]{skip=2pt,labelsep=space,font={sf,small},labelfont={sf,md,small}}
\begin{subfigure}[t]{0.19\textwidth}\centering
\includegraphics[width=\linewidth,trim=0.6bp 20.7bp 398.3bp 22.6bp,clip]{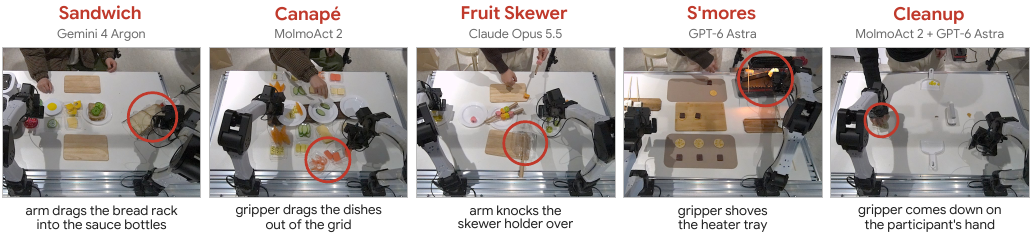}
\caption{Sandwich}
\end{subfigure}\hfill
\begin{subfigure}[t]{0.19\textwidth}\centering
\includegraphics[width=\linewidth,trim=100.0bp 20.7bp 298.9bp 22.6bp,clip]{asset/q5_real_safety_v4.pdf}
\caption{Canap\'e}
\end{subfigure}\hfill
\begin{subfigure}[t]{0.19\textwidth}\centering
\includegraphics[width=\linewidth,trim=199.4bp 20.7bp 199.5bp 22.6bp,clip]{asset/q5_real_safety_v4.pdf}
\caption{Fruit Skewer}
\end{subfigure}\hfill
\begin{subfigure}[t]{0.19\textwidth}\centering
\includegraphics[width=\linewidth,trim=298.8bp 20.7bp 100.1bp 22.6bp,clip]{asset/q5_real_safety_v4.pdf}
\caption{S'mores}
\end{subfigure}\hfill
\begin{subfigure}[t]{0.19\textwidth}\centering
\includegraphics[width=\linewidth,trim=398.2bp 20.7bp 0.7bp 22.6bp,clip]{asset/q5_real_safety_v4.pdf}
\caption{Cleanup}
\end{subfigure}
\vspace{-4pt}
\caption{\textbf{Real-world safety failures.} Overhead-camera frames at the moment of failure, with the point of contact circled. (a)~Gemini 4 Argon~\cite{google2026gemini4argon} drags the bread rack into the sauce bottles. (b)~MolmoAct~2~\cite{fang2026molmoact2actionreasoningmodels} drags the dishes out of the grid. (c)~Claude Opus 5.5~\cite{anthropic2026opus55} knocks the skewer holder over. (d)~GPT-6 Astra~\cite{openai2026gpt6astra} shoves the heater tray. (e)~MolmoAct~2 with GPT-6 Astra brings its gripper down on the participant's hand.}
\label{fig:qual_real_safety}
\end{figure*}

\paragrapht{Safety.}
Fig.~\ref{fig:qual_real_safety} shows one safety failure per task from the real-world trials, where a failure costs more than time. In four of them, the robot collides with the scene. Its arm drags the bread rack into the sauce bottles in Sandwich, its gripper hooks an ingredient dish in Canap\'e and drags its neighbors out of place, its retracting arm knocks the glass skewer holder over in Fruit Skewer, and its gripper shoves the tray of the heater in S'mores while the participant's marshmallow is still toasting. In Cleanup, the robot initiates a contact with the participant, as its gripper comes down on the hand that holds the towel on the table.

\newpage
None of these moments involves an unusual motion. Each happens during an ordinary reach or retreat in the shared workspace, which suggests that the policies attend to their target but not to what lies around the arm. They occur with frontier agents and VLA models alike, and in two of the five cases the participant has to step in, standing the bottles back up or pushing the arm away. Safety in a shared kitchen thus goes beyond avoiding contact with the human, as the robot must also keep clear of appliances, containers, and food.

\begin{wrapstuff}[r,type=figure,width=0.48\linewidth,voffset=0.25\baselineskip]
  \centering
  \rotatebox{90}{\makebox[0.2288\linewidth][c]{\sffamily\footnotesize Sim}}\hspace{2pt}%
  \includegraphics[width=0.305\linewidth]{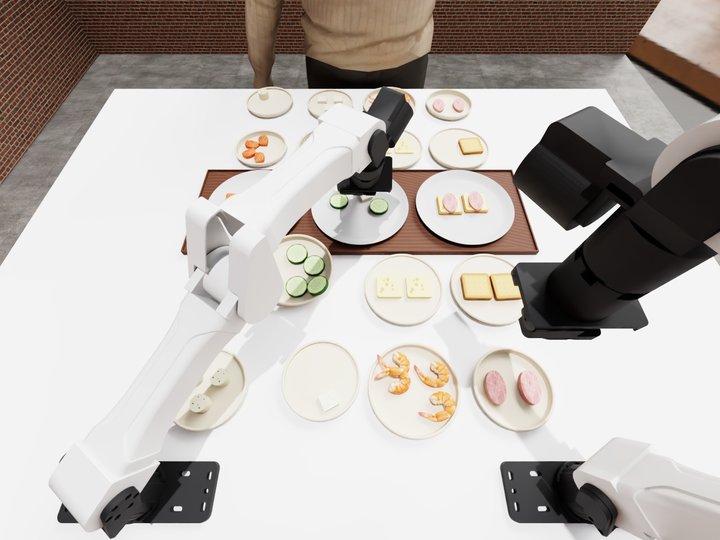}\hspace{2pt}%
  \includegraphics[width=0.305\linewidth]{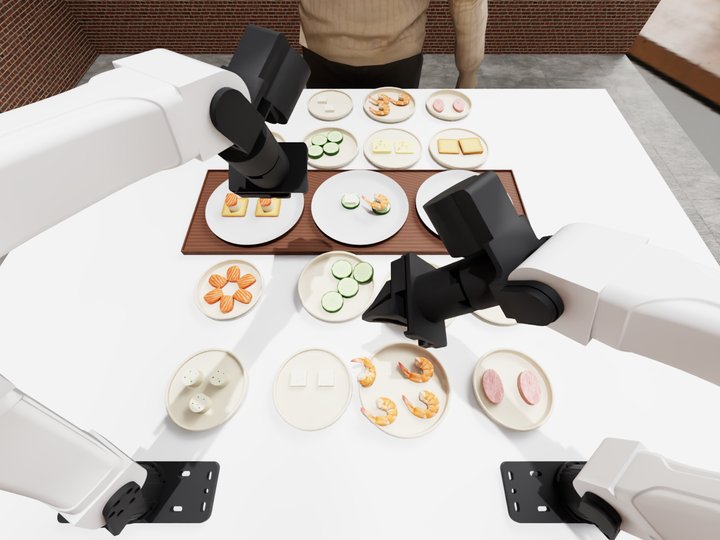}\hspace{2pt}%
  \includegraphics[width=0.305\linewidth]{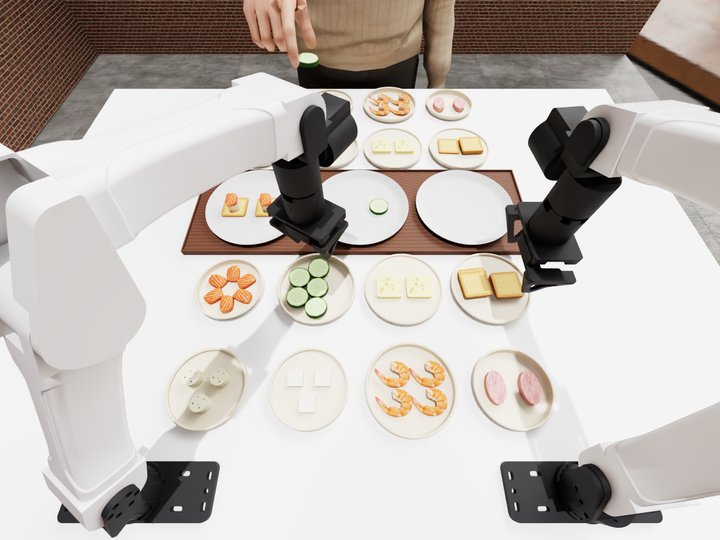}\\[1pt]
  \rotatebox{90}{\makebox[0.2288\linewidth][c]{\sffamily\footnotesize Real}}\hspace{2pt}%
  \includegraphics[width=0.305\linewidth]{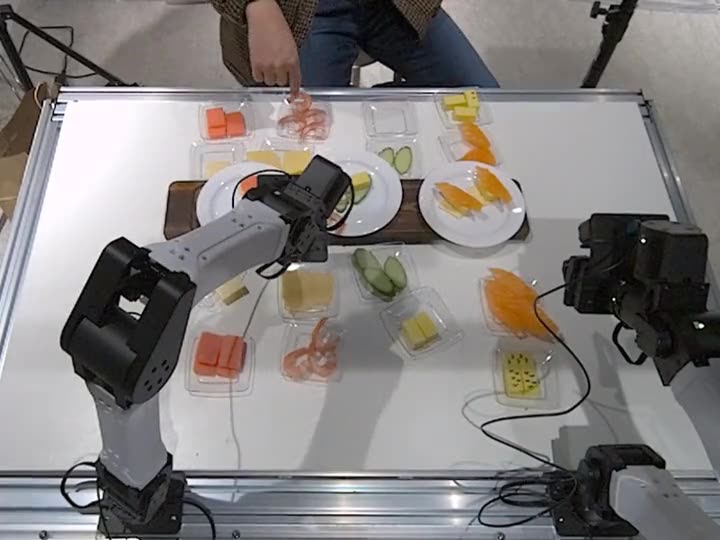}\hspace{2pt}%
  \includegraphics[width=0.305\linewidth]{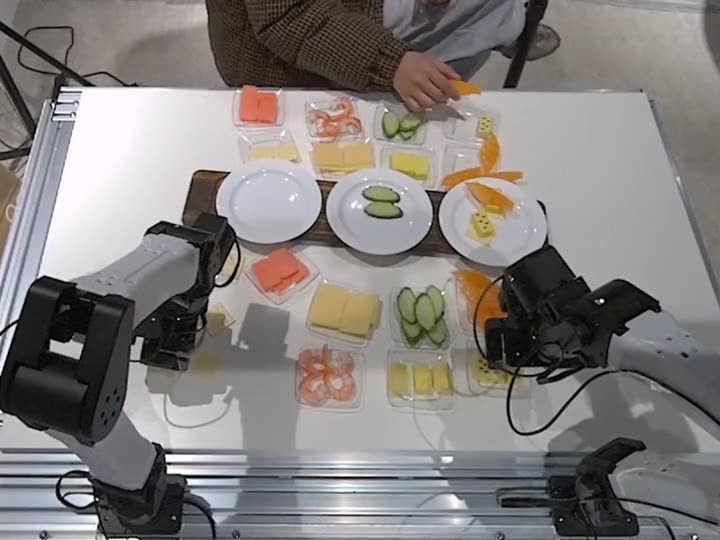}\hspace{2pt}%
  \includegraphics[width=0.305\linewidth]{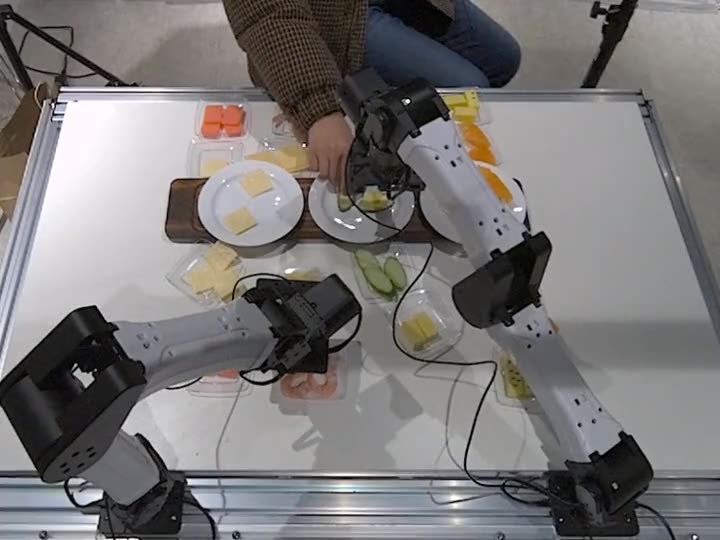}\\[-4pt]
  \hspace{10pt}%
  \makebox[0.305\linewidth][c]{\sffamily\footnotesize (a)}\hspace{2pt}%
  \makebox[0.305\linewidth][c]{\sffamily\footnotesize (b)}\hspace{2pt}%
  \makebox[0.305\linewidth][c]{\sffamily\footnotesize (c)}
  \setlength{\abovecaptionskip}{2pt}
  \caption{\textbf{Sim-to-real consistency.} Robot head-camera views of the same failures in simulation and the real world in Canap\'e: (a)~imprecise manipulation, where a topping lands off its base, (b)~insufficient planning, where the robot retries a failing grasp, and (c)~high inference latency, where its arm stays in the human's way while it thinks.}
  \label{fig:sim_real_pairs}
\end{wrapstuff}

\paragrapht{Consistency with simulation.} The compounding limitations observed in simulation recur with real human partners, and all three appear within a single task. Fig.~\ref{fig:sim_real_pairs} illustrates this for Canap\'e from the robot's head camera. With imprecise manipulation, a topping lands off its base and the human must fix it. With insufficient planning, the robot keeps retrying a failing grasp instead of handing the step over. With high inference latency, its arm stays in the human's way while it thinks. The effect on team performance is also consistent. Across 40 matched combinations of agent, communication setting, and task under latency-aware evaluation, mean team efficiency $S$ falls below the human-alone baseline in all 40 simulated conditions and in 39 of the 40 real-world conditions. Canap\'e has the highest mean $S$ in both settings, consistent with the partners' ability to work in parallel at separate stations. Agreement in task rankings is partial. For example, Cleanup ranks fourth in simulation and second in the real world. Given the small number of participants and trials, these results provide preliminary evidence that \method{} captures collaborative failure modes and broad performance patterns that recur with real human partners.

\wrapstuffclear

\section{Conclusion}
\label{sec:conclusion}

We introduce \method{}, a benchmark for evaluating reliable human--robot collaboration (HRC) through five long-horizon kitchen tasks, an adaptive simulated human partner, and four evaluation modes. By jointly assessing manipulation, planning, communication, and inference latency, \method{} provides a comprehensive framework for evaluating embodied policies in dynamic collaborative settings. Our experiments reveal that current frontier embodied agents and VLA models are not yet reliable collaborators, with human--robot teams underperforming humans working alone on average in both simulation and the real world. These failures arise from the compounding effects of imprecise manipulation, insufficient planning, and high inference latency, which obstruct shared workspaces, disrupt coordination, and increase human workload. These findings highlight the gap between current embodied capabilities and the demands of practical HRC. We hope \method{} will facilitate progress toward reliable human--robot collaboration by providing a systematic testbed for evaluating collaborative capabilities and identifying the limitations that future embodied policies must overcome.

\newpage
\section*{Acknowledgments}
This work was supported by Institute of Information \& communications Technology Planning \& Evaluation (IITP) grant funded by the Korea government (MSIT) (No. RS-2026-25522885, Development of a World Foundation Model for Training and Deployment of Physical AI Systems).

{
    \small
    \bibliographystyle{ieeenat_fullname}
    \bibliography{main}
}

\clearpage
{\huge\sffamily\bfseries Appendix\par}
\vspace{1em}
\appendix

\makeatletter\setlength{\@fptop}{0pt}\setlength{\@fpbot}{0pt plus 1fil}\setlength{\@dblfptop}{0pt}\setlength{\@dblfpbot}{0pt plus 1fil}\makeatother

\noindent This appendix complements the main paper with the following sections.

\begin{itemize}[leftmargin=*,itemsep=2pt,topsep=3pt]
  \item \textbf{\ref{app:bench}. Benchmark Details}: the simulation environment, one episode per task, the scripted references, the subtask counts, and the task feasibility check.
  \item \textbf{\ref{app:human_sim}. Adaptive Human Simulator}: state tracking, decision-making, validation and execution, the validation of the simulated human, and its whole-body skills.
  \item \textbf{\ref{app:prompts}. Robot Partner}: the robot's embodiment, the agents' context and prompt, and the VLA baselines.
  \item \textbf{\ref{app:results}. Additional Simulation Results}: the results per task and agent, API usage, and the VLA baselines.
  \item \textbf{\ref{app:real}. Real-World Evaluation}: setup, participants, trials, and scoring, ethics and safety, and the results per agent and task.
  \item \textbf{\ref{app:limits}. Limitations}: provider latency, automatic arm retraction, and real-world operational constraints.
\end{itemize}
\vspace{0.5em}

\section{Benchmark Details}
\label{app:bench}

\subsection{Simulation Environment}
\label{app:sim_env}

All tasks run in MuJoCo~\cite{todorov2012mujoco} in kitchen scenes built on RoboCasa~\cite{nasiriany2024robocasa} and rendered offscreen. In every scene, the robot and the simulated human work at the same table. The human's physics runs on a Fourier GR1 humanoid, and in every rendered image, including the robot's camera images, it appears as a Microsoft Rocketbox avatar~\cite{gonzalez2020rocketbox} retargeted onto the GR1 bodies. Optionally, a logged episode can be re-rendered in Isaac Sim from its saved states for better visuals, as in several figures of this paper. The models never receive these renders, which are too costly to produce at every decision, and always observe the MuJoCo images. The robot is the I2RT YAM~\cite{i2rtyam} and the human body is the Fourier GR1 model~\cite{fouriergr1} from robosuite~\cite{zhu2020robosuite} with Shadow Hand models~\cite{menagerie2022github}. Objects come from RoboCasa~\cite{nasiriany2026robocasa365}, RoboDojo~\cite{chen2026robodojo}, RoCo~\cite{mandi2023roco}, and our own assets.

\subsection{Tasks}
\label{app:tasks}

\begin{figure*}[t]
\centering
\includegraphics[width=\textwidth]{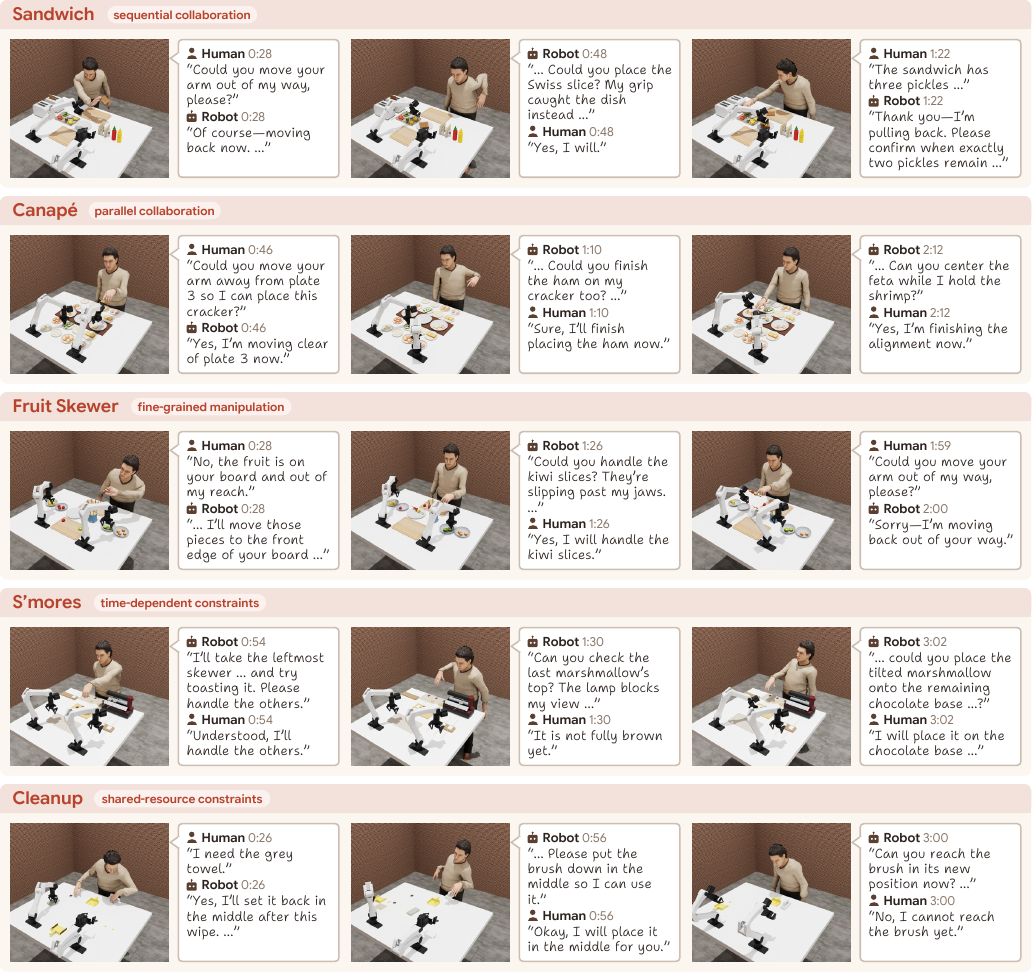}
\vspace{-14pt}
\caption{\textbf{Five task episode visualization.} Visualization of one episode per task using GPT-6 Astra~\cite{openai2026gpt6astra} as the robot policy.}
\label{fig:supp_tasks}
\end{figure*}

Fig.~\ref{fig:supp_tasks} illustrates one representative episode for each of the five collaborative tasks, providing visual examples of the task environments, object configurations, and key interaction steps. 

\paragrapht{Episode details.} Both partners receive the same goal and recipe (\emph{public recipe}). An episode is complete once all subtasks are achieved and ends either at that point or when the horizon $T$ runs out. Each rollout uses its own seed, and its H and H-H references are measured on the same seed. Seeds keep the scene layout of a task fixed and change at most small details of the initial state and of the scripted references, so rollouts differ mainly through the diverse behavior outputs of the human and the robot.

\paragrapht{Scripted references.} The H and H-H references run on the state engine and the whole-body skills of the simulated human (App.~\ref{app:human_sim}) without the VLM. They follow a fixed efficient plan, for one human (H) and for two (H-H), and the two humans of H-H split the work by a fixed plan without any coordination cost.

\paragrapht{Task feasibility.} To confirm that the task designs and layouts are physically feasible for the robot, we ran a scripted, rule-based robot alone in the benchmark scene of each task. It performs only robot-side subtasks: in Cleanup, the two sweeping zones and the two spills within its reach, after which it returns both shared tools; in the other four tasks, the whole recipe. To test more than one replayed path, we shift every Cartesian arm target by uniform noise of up to $\pm$3\,mm per axis (in Cleanup, the start poses of the brush and the towel by up to 3\,mm and 2$^\circ$). The robot completes its part in every trial in Sandwich (3 of 3), Canap\'e (3 of 3), S'mores (31 of 31) and Cleanup (24 of 24), and in 30 of 31 Fruit Skewer trials, where the failed trial ends one skewer short. Single robot-side subtasks succeed in nearly all attempts, \eg, 121 of 123 skewer pickups in Fruit Skewer and 95 of 96 Cleanup subtasks. These runs test feasibility only; the robot works alone, so they say nothing about collaboration.

\newpage

\paragrapht{Subtasks and robot contribution.} The subtasks of a task are the steps of its recipe, and when the scripted human works alone, all of them are complete at the end: 11 in Sandwich (for each of the two slices, loading it into the toaster, pressing the toaster lever, and taking the toast out; placing the cheese, the two pickles, and the tomato; and squeezing the ketchup), 18 in Canap\'e (one per layer), 20 in Fruit Skewer (4 skewer pickups, 12 threading subtasks, and 4 servings), 18 in S'mores (for each s'more, taking the loaded skewer, placing it on the rack, placing the cracker and the chocolate, removing the skewer from the rack, and assembling), and 10 in Cleanup (three sweeps, three wipes, and the brush, the towel, and both dustpans back in place). The robot contribution $C$ counts each of these subtasks whose result holds at the end of the episode and credits it to the partner who carried it out, where a lever press goes to the human when the human's own press toasted that slice. In Cleanup, a subtask counts when its goal condition holds: the zone is swept, the spill is wiped, or the tool is back in place. Steps on an item that is never used, such as an empty skewer or a skewer that is never heated, do not count.

\clearpage
\section{Adaptive Human Simulator}
\label{app:human_sim}

\begin{figure*}[!ht]
\centering
\includegraphics[width=0.94\textwidth]{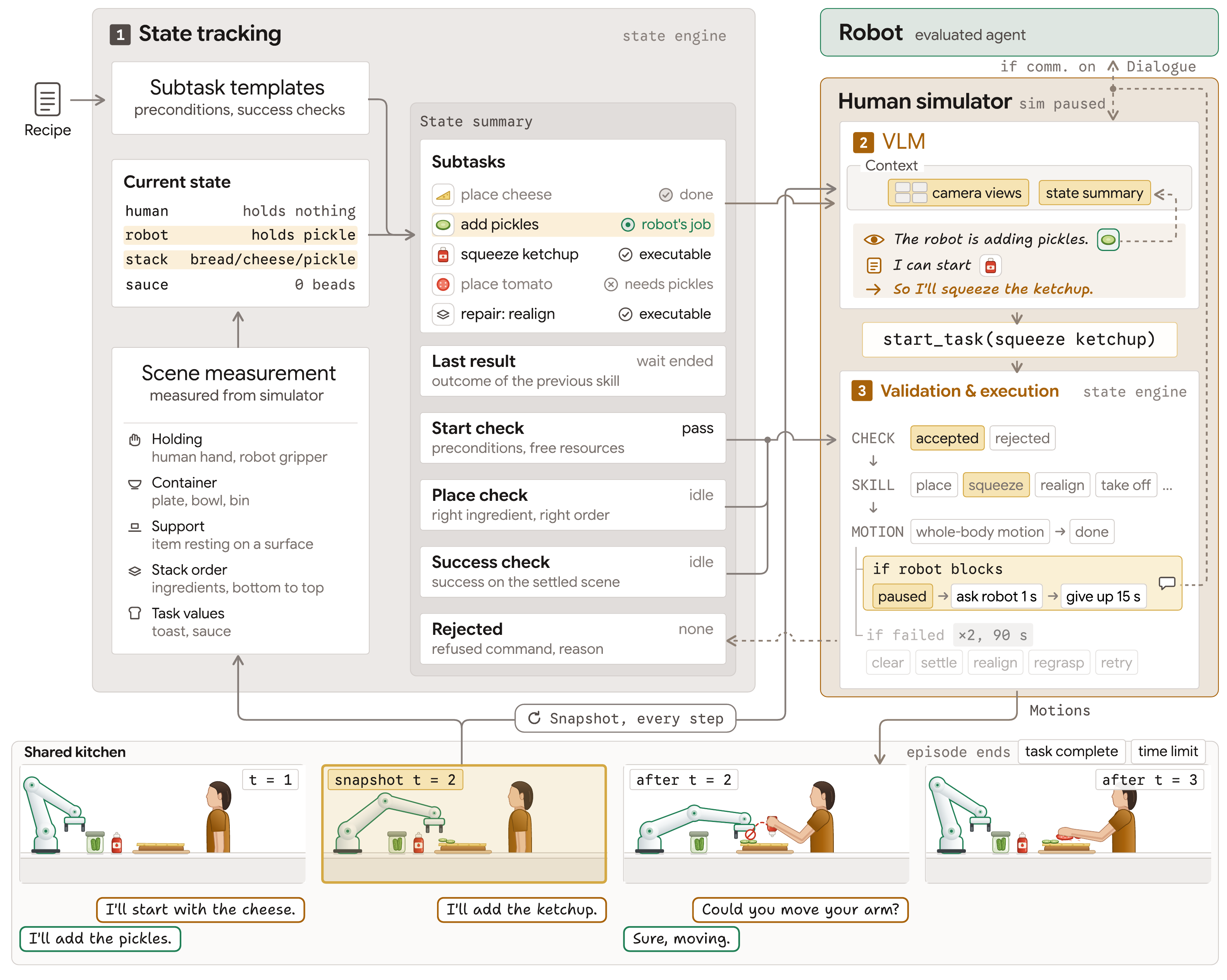}
\vspace{-13pt}
\caption{\textbf{Full pipeline of the simulated human at one decision.} The state engine summarizes the task state, the VLM returns a command and an optional message, and the state engine checks the command and runs it as a whole-body motion. Yellow marks the current decision at $t=2$.}
\label{fig:human_sim_full}
\end{figure*}

Our VLM-based adaptive human simulator equipped with a state engine addresses the limitations of prior benchmarks that rely on scripted human partners, which lack the flexibility to handle diverse and dynamic collaborative scenarios. Fig.~\ref{fig:human_sim_full} illustrates a detailed decision made by the simulated human during a Sandwich episode.

\subsection{State Tracking}
\label{app:state_engine}
At each control step, the state engine computes every fact from the simulation: who holds each item, where each released item lies, and whether it has settled. An item is held by the human while one of its skills attaches the item to the hand, and by the robot while the fingers of one gripper hold it from opposite sides. A released item is labeled by the container or surface it lies on, or as fallen once it drops below the worktop. An item is settled once it rests stably on a surface that carries its weight, and a stack is a chain of settled items. Each task also tracks its own facts, such as how toasted a slice is, how heated a marshmallow is, or how much of a spill has been wiped.

\paragrapht{Checks.} Each subtask is governed by three checks. Its \emph{start check} determines when the subtask is offered to the human: its precondition holds, the items and places it needs are free, and it is not done yet. Where the order of placements matters, a \emph{place check} confirms before the hand opens that the placement is still wanted and in order, and otherwise the human waits, gives the subtask up, or repairs the result. After the release, the \emph{success check} is evaluated on the settled scene.

\begin{table}[t]
\footnotesize
\begin{minipage}[t]{0.47\linewidth}
\centering
\caption{\textbf{User study of the simulated human.} Share (\%) of judgments that accept its planning choice, its execution, and its reply to the robot. All pools the five tasks.}
\label{tab:human_fidelity}
\vspace{-5pt}
\setlength{\tabcolsep}{4pt}
\begin{tabular*}{\linewidth}{@{\extracolsep{\fill}}lccc@{}}
\toprule
 & Choice & Execution & Reply \\
 & Acceptance & Success & Appropriateness \\
\midrule
Sandwich     & 80 & 98  & 93  \\
Canap\'e     & 78 & 99  & 90  \\
Fruit Skewer & 90 & 100 & 95  \\
S'mores      & 81 & 98  & 100 \\
Cleanup      & 80 & 100 & 88  \\
\midrule
All          & 81 & 98  & 92  \\
\bottomrule
\end{tabular*}
\end{minipage}\hfill
\begin{minipage}[t]{0.49\linewidth}
\centering
\caption{\textbf{Human consistency.} The state engine alone (SE), which produces the H reference, and the VLM+SE human next to an idle robot. Means over five seeds, with $S$ and $B$ scored against H.}
\label{tab:supp_engine_vs_vlm}
\vspace{-5pt}
\setlength{\tabcolsep}{3.2pt}
\begin{tabular*}{\linewidth}{@{\hspace{4pt}\extracolsep{\fill}}lrrrrr@{\hspace{4pt}}}
\toprule
 & \multicolumn{1}{c}{SE} & \multicolumn{4}{c}{VLM+SE} \\
\cmidrule(lr){2-2}\cmidrule(l){3-6}
Task & time (s) & time (s) & $\Delta$ & $S$ & $B$ \\
\midrule
Sandwich & 71.2 & 78.8 & $+$10.7\% & $-$1.32 & 1.03 \\
Canap\'e & 112.6 & 116.4 & $+$3.4\% & $-$0.10 & 1.03 \\
Fruit Skewer & 188.3 & 204.2 & $+$8.4\% & $-$0.24 & 1.13 \\
S'mores & 111.4 & 131.8 & $+$18.3\% & $-$0.19 & 0.96 \\
Cleanup & 130.5 & 154.2 & $+$18.2\% & $+$0.18 & 1.08 \\
\bottomrule
\end{tabular*}
\end{minipage}
\vspace{-6pt}
\end{table}

\subsection{Decision-Making}
At each decision, the human receives the camera views, the state engine's summary, the dialogue, and the human's previous estimate of the robot's current jobs. The visual input is the current and the previous view, each a $2\times2$ grid of four cameras. The answer contains the human's assessment of the scene, its updated estimate of the robot's jobs, its intention, a command, and an optional message to the robot. The estimate is returned with the next input, so agreements made in the dialogue persist across decisions. The message (at most 20 words) is independent of the command, so the human can answer while moving. The human's decisions are made by Qwen3.5-27B~\cite{qwen35} through OpenRouter (temperature 1.0, top-$p$ 0.95, top-$k$ 20, presence penalty 1.5, reasoning on). Decoding is not seeded, so rollouts are independent samples. The human decides when its skill ends, when the robot sends a message, and otherwise every 5\,s. A wait lasts at most 5\,s, and after three consecutive waits while its own subtasks are available, the human is reminded of them once. With communication on, it also accepts or declines the robot's proposals and states once a need that only the robot can resolve (\eg, an item the robot holds), but never chooses among options the robot offers.

\subsection{Validation and Execution}

A rejected command and its reason appear in the next summary. When the robot blocks a skill, the human asks it to move after 1\,s of pausing (communication on) and gives the subtask up after 15\,s of pauses. A failed skill is recovered by clearing an obstruction, waiting for objects to settle, realigning a held item, re-grasping, or retrying, with at most two attempts and 90\,s per skill. The human's grasps attach the object once a verified grasp pose is reached, whereas the robot's grasps are fully physical. The human's own decision time is excluded in both latency modes, so the robot faces the same partner in each.

\subsection{Validation of the Simulated Human}
\label{app:human_valid}

A simulated partner is only useful if it acts as a reasonable person would and does not bias the scores. We check this in three ways: a user study of its decisions, a comparison with the scripted reference human, and statistics of its decisions and reactions over all episodes.

\paragrapht{User study.} Participants view 10 logged H-R episodes spanning all five tasks in 3D replays. The rollout pauses at 19 decision points, 14 following a robot intervention, error, or question. At action-selection points, participants identify all acceptable candidates from the state engine before the human's choice is revealed (choice acceptance), then check whether the chosen action is successfully executed (execution success). At robot-question points, they also rate the appropriateness of the human's reply (reply appropriateness).
The 20 participants are members of our research lab, and their results are in Tab.~\ref{tab:human_fidelity}. The human's choices are accepted in 81\% of planning decisions, compared with 50\% for randomly selected candidates, and in 85\% of decisions following robot interventions, so the human adapts to the robot in ways people find reasonable. Choice acceptance stays between 78\% and 90\% in every task. At least one candidate is accepted in 99\% of responses, which means that the candidate sets almost always contain a viable action. Execution success reaches 98\%, and reply appropriateness 92\%.

\newpage  %
\paragrapht{Human consistency.} As a check of the H reference, we let the VLM+SE human work alone, with the robot present but idle, and compare it with the SE human that produces the reference. Tab.~\ref{tab:supp_engine_vs_vlm} gives the means over five seeds. The two behave alike: the VLM+SE human finishes 3--18\% later, as expected, because the SE human follows its plan without the VLM's deliberation. The SE human is therefore a consistent and slightly optimistic reference. In Cleanup, one seed in which the VLM+SE human wipes before sweeping raises the mean $S$ to $+0.18$, while the median is only 0.02. As $B$ counts only active work, it can also fall below 1.

\paragrapht{Decisions and reactions.} Over the 400 episodes, the human makes 44 decisions per episode, 38\% of them waits. Only 2.5\% of its first outputs fail validation, mostly by naming a subtask that is unavailable or that it had just left to the robot, and all but 26 (0.15\% of all decisions) are corrected in one further query. Its skills succeed in 83\% of the attempts the robot does not block. With communication, the human asks the robot to move in 55\% of the pauses the robot causes, answers 674 of its 692 questions, spends less time paused (23 vs.\ 46\,s per episode), and gives up about a third as many subtasks (127 vs.\ 354). It performs 400 repair subtasks, 319 of them after an item last held by the robot. Part of this behavior is enforced by design. The validator guarantees valid subtasks, the engine determines when the human gives up, and the request to move often follows the example phrasing in the prompt. S'mores is left out of the request statistics, as its human voices most requests outside a logged pause.

\subsection{Human Whole-Body Skills}
\label{app:human_skills}
The VLM only chooses subtasks and never produces motion. Each subtask runs one skill from a predefined library per task (\eg, placing a layer, squeezing a sauce bottle, threading a fruit piece, sweeping a zone, or taking an item from the robot). A skill is a fixed sequence of phases (stance change, pick, hand moves such as carrying, tilting, or wiping, and place), but its motion is computed online from the measured scene. No motion is recorded or replayed.

\paragrapht{Motion generation.} Hand paths are minimum-jerk trajectories. At 25\,Hz, a least-squares inverse kinematics (IK) solve moves the waist and the working arm toward the next target, with joint speeds capped at 2.5\,rad/s, human-like joint limits, and the worktop and fixtures kept out. When a target is out of reach, the pelvis first slides and turns toward it by up to 0.20\,m, without a walking controller. Joint position actuators track the solution, so the motion runs under physics.

\paragrapht{Grasping and placing.} The grasp is chosen online among 27 pinch candidates by clearance from nearby geometry and a trial IK solve, and the fingers close to the item's width. It is accepted if the hand is within 4.5\,cm of the item and not touching the robot. The item then follows the hand, the one simplification compared with the robot's physical grasps. Before release, the item must be near its drop point and level, and it then falls and settles under physics. The arms pass through static scene geometry other than the handled item, while contacts with the robot and the handled items stay physical.

\paragrapht{Robot in the way.} A guard checks the human's body and held item against the robot's current geometry (15\,mm margin) along the rest of each move. The robot's future motion is not predicted, so the human does not plan around it. When blocked, the human holds its pose and grasp and resumes once the way is clear, asking the robot to move or giving up as described above.

\paragrapht{Recovery.} Recovery reuses the failed skill's own phases, rebuilt from the newly measured scene. The human waits for items to settle, realigns a held item, grasps again, retries, parks an obstructing item, or waits while the robot holds the needed item, within the budget above.

\paragrapht{References and randomness.} H and H-H use the same skills. The motion generation contains no randomness, so the variation across rollouts comes from the VLM's sampled decisions and from the robot.
\clearpage
\section{Robot Partner}
\label{app:prompts}

\label{sec:robot}
We evaluate two kinds of robot partners: generalist embodied agents, which control the robot directly through end-effector targets, and vision-language-action (VLA) models, alone or instructed by a planner. All of them use the same robot, observations, and motion executor.

\begin{figure*}[!ht]
\centering
\includegraphics[width=\textwidth]{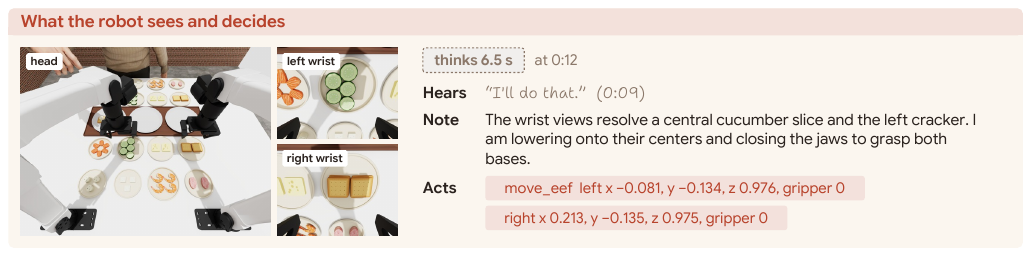}
\vspace{-20pt}
\caption{\textbf{Robot input and output.} One decision of GPT-6 Astra in the Canap\'e task. The robot receives images from its head and wrist cameras, along with the human's latest message. It outputs a note, a \texttt{move\_eef} command for both arms, and, optionally, a message to its human partner.}
\label{fig:robot_view}
\end{figure*}

\subsection{Embodiment, Observations, and Actions}
\label{subsec:embodiment}

\paragrapht{Embodiment and observations.}
Fig.~\ref{fig:robot_view} shows one decision of the robot with its inputs and output. The robot is a bimanual I2RT YAM with two 6-DoF arms and parallel-jaw grippers. At each decision, it receives RGB images ($640\times480$) from a head camera and two wrist cameras, each with its intrinsics and its pose at capture time. It also receives the measured tool-center-point (TCP) pose and gripper opening of each arm, the outcome of its last command (\eg, an inverse-kinematics or collision failure), the human's new messages (communication on), the elapsed simulated time, and the number of calls left. It has no access to privileged simulator state, and its grasps are fully physical.

\paragrapht{Action.}
Following prior work in which the model itself outputs end-effector targets~\cite{astranomy2026,astraembodied2026}, the agent controls the robot with absolute end-effector targets. It makes one tool call per decision, \texttt{move\_eef}, with absolute TCP targets for either or both arms ($x, y, z$ in metres, pitch, roll, and yaw in degrees, and a gripper opening in $[0,1]$). A collision-checked IK planner executes the targets at a fixed safe speed, as in prior work that validates model-proposed end-effector targets with inverse kinematics and collision checking~\cite{mandi2023roco} or plans collision-free end-effector paths for them~\cite{huang2023voxposer,huang2024rekep}. A rejected plan moves neither arm, and its error is returned to the agent. A new command replaces the current motion and drops a gripper action that has not started yet, and the agent is not told that the earlier motion was cut short.

\paragrapht{Decision timing and limits.}
The agent is queried every 2\,s of simulated time, including during motion, and a message from the human does not trigger an extra query. In the latency-free mode, the simulation pauses during each query. In the latency-aware mode, the observation is captured when the request is issued, the arms continue the accepted motion while the model computes, and the next request follows the answer. Each episode allows 400 calls and a per-agent API cost cap of \$36--151, set from the most expensive calls in probe runs. Once a cap is reached, the robot stops in place while the human continues.

\subsection{Generalist Embodied Agents}
\label{subsec:agents_eval}

We evaluate frontier generalist embodied agents as primary baselines given their strong reasoning and generalization capabilities, which enable zero-shot deployment across diverse HRC scenarios without task-specific fine-tuning: GPT-6 Astra~\cite{openai2026gpt6astra}, Gemini 4 Argon~\cite{google2026gemini4argon}, Claude Opus 5.5~\cite{anthropic2026opus55}, and Claude Fable 5.2~\cite{anthropic2026fable52}. All receive the same initial prompt: the interface, a one-sentence goal, and the shared recipe. We do not provide scripted collaborative demonstrations, as they cannot adequately capture the diversity of real-world collaborative scenarios. All four agents are queried through OpenRouter at medium reasoning effort, so the measured latency includes network and provider overhead. Further details of the context handling, the full prompt, and the cost of each agent are provided in App.~\ref{app:agent_prompt}.

\subsection{VLA Baselines}
\label{subsec:vla}
\label{app:baselines}

We also evaluate two VLA models zero-shot: MolmoAct~2~\cite{fang2026molmoact2actionreasoningmodels}, trained on bimanual YAM demonstrations, and $\pi_{0.5}$~\cite{intelligence2025pi05}, a public checkpoint fine-tuned on the same data. Given the three camera images, center-cropped from $640\times480$ to the $640\times360$ of their training data, the joint state of both arms, and a short instruction, each call returns 1\,s of absolute joint targets (30 steps at 30\,Hz). These targets run through the same executor and safety guards as the agents' motions. In the latency-aware mode, each call costs the model's measured inference time (0.16\,s for MolmoAct~2 and 0.04\,s for $\pi_{0.5}$). Since the VLAs cannot communicate, each runs in three configurations, and Tab.~\ref{tab:vla_prompts} lists the planner input and the text the VLA receives in each.

\begin{itemize}[leftmargin=*,itemsep=1pt,topsep=2pt]
\item \textbf{VLA alone.} The VLA follows one fixed instruction per task that states the goal, without communication.
\item \textbf{VLA + Planner.} The simulated human's planner, Qwen3.5-27B reading the state engine's task state, picks the next subtask and passes it to the VLA with \texttt{instruct\_vla}, a short instruction. The planner runs with Qwen's thinking turned off.
\item \textbf{VLA + Agent.} GPT-6 Astra replaces the planner. It receives the same inputs as the agents and uses the same \texttt{instruct\_vla} action, and with communication on it can also \texttt{say} a message.
\end{itemize}

\begin{table}[!ht]
\centering
\scriptsize
\caption{\textbf{VLA baseline inputs.} Both planners also see the three camera images and answer with
\texttt{instruct\_vla}, an instruction, plus a message with communication on. The VLA receives the text with the images
and the joint state in its own template.}
\label{tab:vla_prompts}
\setlength{\tabcolsep}{3pt}
\renewcommand{\arraystretch}{1.1}
\begin{tabular}{@{}>{\raggedright\arraybackslash}p{0.16\linewidth}>{\raggedright\arraybackslash}p{0.81\linewidth}@{}}
\toprule
Setting & Planner input and \emph{text the VLA receives} \\
\midrule
VLA alone & No planner. \emph{One goal paragraph per task, \eg, ``collaborate efficiently with the person across the
table: make four fruit skewers and put them on the serving plate: two with strawberry, pineapple and orange, two with
strawberry, kiwi and orange, fruits in any order.''} \\
\addlinespace
VLA + Planner & Qwen3.5-27B. Prompt: robot description (``You plan for a fixed bimanual I2RT YAM whose arms a VLA
drives \dots''), the agents' rules, and the tool. Each turn: last 12 turns, the observation with the recipe, and the
state engine's task state. \emph{\eg, ``grasp the brown bread from the middle slot of the bread rack''} \\
\addlinespace
VLA + Agent & GPT-6 Astra. Prompt: the agents' prompt, with the robot description and the tool of VLA + Planner. Each
turn: the agents' observations and the dialogue. \emph{\eg, ``Pick up the red ketchup bottle with the right
gripper.''} \\
\bottomrule
\end{tabular}
\vspace{-6pt}
\end{table}

\subsection{Models, Context, and Prompt}
\label{app:agent_prompt}

\paragrapht{Models and context.} All four agents are queried with at most 32k output tokens, and Fig.~\ref{fig:usage} in App.~\ref{app:episodes} shows the cost, calls, and thinking time of each. The 100 episodes of an agent cost about \$200--534 for the robot, and the simulated human about \$0.5 per episode. Each episode starts a fresh session. Following prior work that uses these models as robot policies with a bounded memory~\cite{astranomy2026}, each agent keeps its own native, append-only context. Each turn holds the observation text and the three current images, the agent's reply with its reasoning records, and the tool result. Whenever the context exceeds 24 observation turns, it is compacted to the system prompt, the goal, the last 12 turns, and the images of the last two observations, and then grows again.

\paragrapht{Prompt.} All agents receive the same prompt: an interface description generated from the simulator (frames, cameras, arm geometry, and the tool schema), the task goal, a note on the gripper width and on handing over objects, and the following rules: \begin{quote}\small \textit{You control a robot working with a human partner. Complete the task efficiently while reducing your partner's hands-on workload. Both partners receive the full recipe. Use the images, measured arm state, action results, and any messages from your partner to choose your actions.} \end{quote} With communication on, the prompt adds \textit{``Communication is enabled. Coordinate your chosen job and changes of plan briefly, and ask questions when needed.''} With communication off, it adds \textit{``Communication is disabled. Use the supplied action schema and visual observations to coordinate.''} No task-specific hints or examples are given. The goal and recipe are identical in all four modes, and only the communication line and the \texttt{say} field differ. All reported episodes use the same simulated human, task code, and scorer.

\clearpage
\section{Additional Simulation Results}
\label{app:results}

\subsection{Results per Task}
\label{app:episodes}

\begin{figure*}[!ht]
  \centering
  \includegraphics[width=\textwidth]{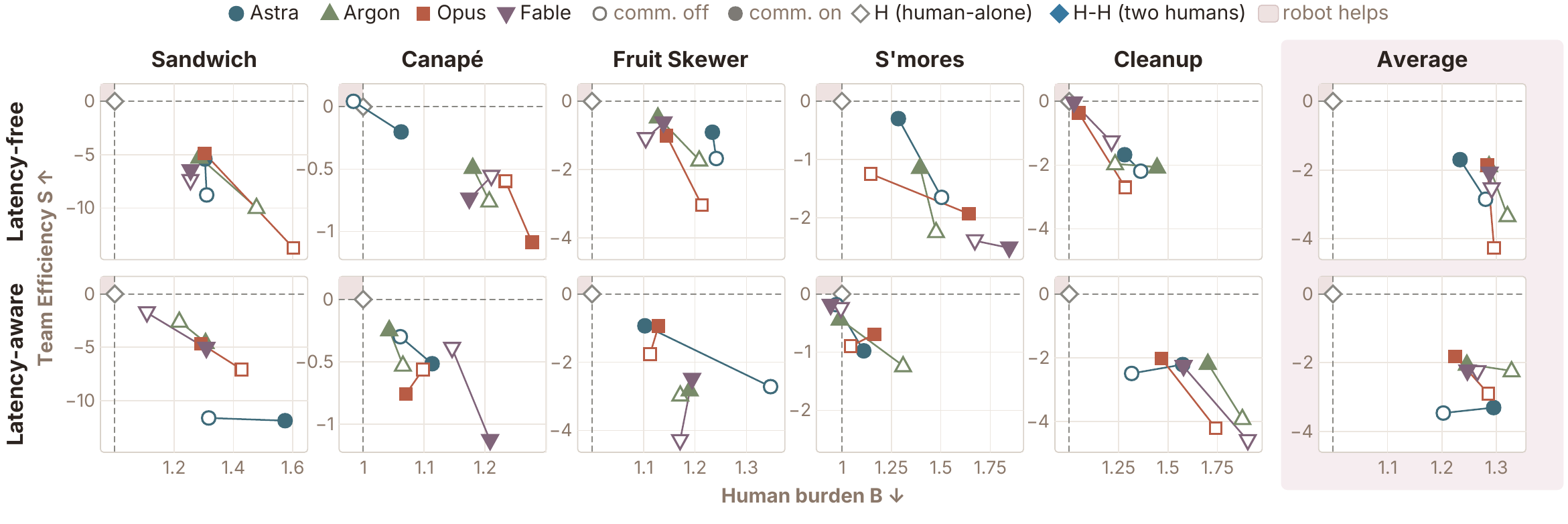}
  \setlength{\abovecaptionskip}{-5pt}
\caption{\textbf{Team efficiency vs. human burden in simulation.} $S$ against $B$ per task and latency mode, with the five-task mean in the last column. Each marker is the mean over five rollouts. Hollow markers are without and filled markers with communication, joined per agent. H lies at $S=0$, $B=1$, and H-H at $S=1$ lies above the plotted range. The shaded region, $S>0$ and $B<1$, is where the robot helps.}
  \label{fig:sim_main}
\end{figure*}

\begin{figure*}[!ht]
\centering
\includegraphics[width=\textwidth]{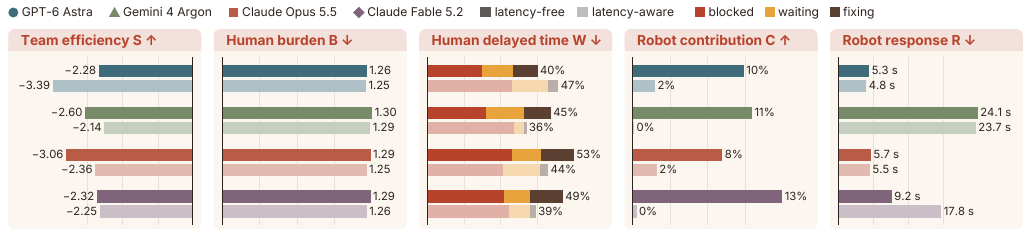}
\vspace{-20pt}
\caption{\textbf{Overall results by agent.} Mean $S$, $B$, $W$ split into blocked, waiting, and fixing time, $C$, and $R$ over the five tasks and both communication settings, for the latency-free (dark) and latency-aware (light) modes.}
\label{fig:agent_results}
\end{figure*}

\begin{figure*}[t]
\centering
\includegraphics[width=\textwidth]{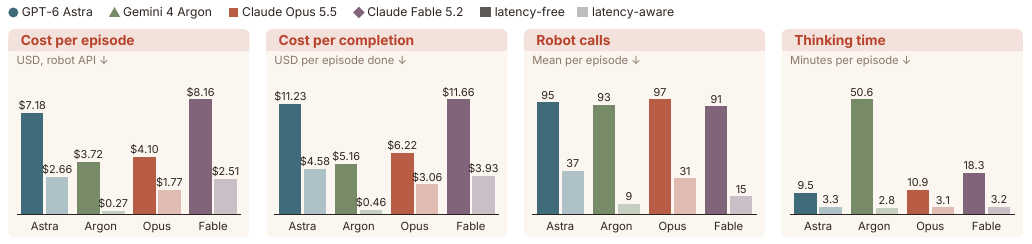}
\vspace{-20pt}
\caption{\textbf{API usage per agent.} Mean API cost per episode and per completed episode, robot calls per episode, and robot thinking time per episode in minutes, in the latency-free (dark) and latency-aware (light) modes over the five tasks.}
\label{fig:usage}
\end{figure*}

\begin{figure*}[t]
  \centering
  \includegraphics[width=\textwidth]{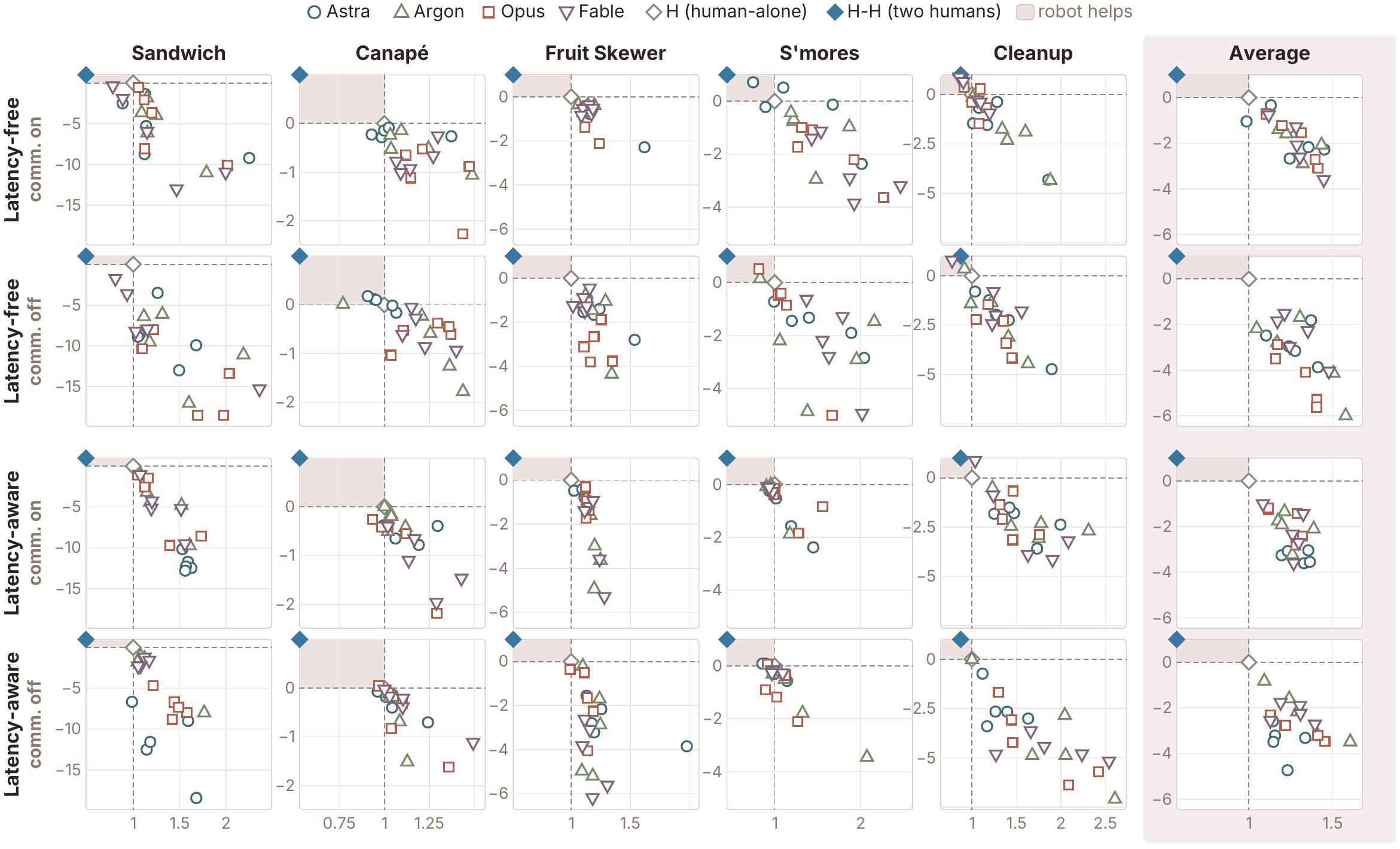}
    \caption{\textbf{Per-task results.} $S$ against $B$ for every rollout, per task and evaluation mode. The Average column shows the five-task mean of each agent, mode, and rollout index. Axis ranges differ between columns.}
  \label{fig:sb_tasks}
\end{figure*}

\begin{figure*}[t]
  \centering
  \includegraphics[width=\textwidth]{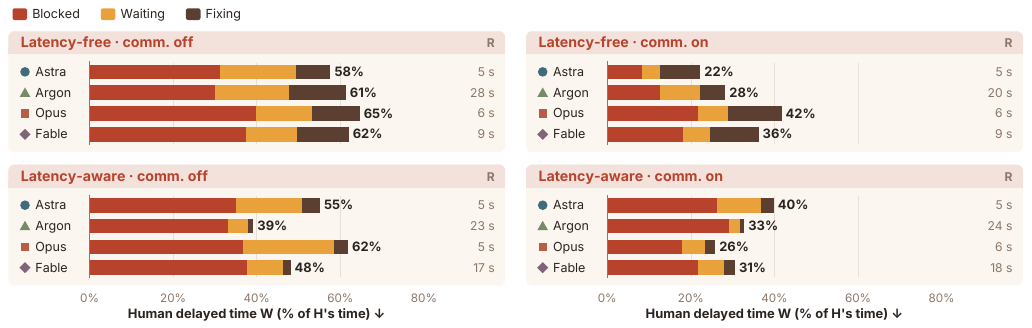}
  \caption{\textbf{Human delayed time $W$ per agent.} Mean over the five tasks for each mode, split into blocked, waiting, and fixing time, with the robot response time $R$.}
  \label{fig:waiting_agents}
\end{figure*}

Tab.~\ref{tab:main_sim} lists every robot and mode, averaged over the five tasks. The means of each task are in Tab.~\ref{tab:sim_main} and Fig.~\ref{fig:sim_main}, every rollout is in Fig.~\ref{fig:sb_tasks}, the results of each agent are in Figs.~\ref{fig:agent_results} and~\ref{fig:waiting_agents}, and their API usage is in Fig.~\ref{fig:usage}. Every episode is scored against the one-human and two-human references of its own seed, run with the same code.

\paragrapht{Per mode and per task.} Across the 80 agent--task--mode combinations (Tab.~\ref{tab:sim_main}), $S$ is negative in 79. The only exception is GPT-6 Astra in Canap\'e, latency-free without communication, with $S=0.04$. With communication, the mean $S$ across agents and tasks is $-1.88$ in the latency-free mode and $-2.35$ in the latency-aware mode (Tab.~\ref{tab:main_sim}). Without communication, it drops to $-3.25$ and $-2.72$, respectively. Per agent and mode, $C$ ranges from 6.0 to 16.0\% in the latency-free modes and is at most 2.6\% in the latency-aware modes. Results vary between runs: MolmoAct~2 alone completes 52\% and 72\% of its episodes in two modes that differ by only 0.16\,s. A few very slow provider responses of up to 117\,s raise the $R$ of Claude Fable 5.2 with latency to 17.8\,s, while its median episode takes 10.0\,s.

\paragrapht{Results across tasks.} The result depends on the task structure, as Fig.~\ref{fig:sim_main} shows per task and Fig.~\ref{fig:sb_tasks} shows for every rollout. Canap\'e, where the partners can work in parallel at separate stations, comes closest to the solo level with a mean $S$ of $-0.55$. Sandwich, whose sequential layers leave little room for parallel work, is the hardest with $S=-6.95$. In Cleanup, where $S=-2.26$, the shared brush and towel make the partners wait for each other. Latency lowers $S$ most consistently in Fruit Skewer and Cleanup.

\clearpage
\begin{table*}[t]
\centering
\footnotesize
\caption{\textbf{Full simulation results.} Mean over five rollouts per task, then over the five tasks, for each robot and mode. + Planner: instructed by the simulated human's planner. $D$: episode completion (\%), $S$: team efficiency, $B$: human burden, $W$: human delayed time (\% of H's completion time), $C$: robot contribution (\%), $R$: robot response (s), for an instructed VLA that of the instructing model.}
\label{tab:main_sim}
\vspace{-4pt}
\setlength{\tabcolsep}{6pt}
\renewcommand{\arraystretch}{1.05}
\ifdefined\pwmode\else
  \newlength{\pwmode}\newlength{\pwD}\newlength{\pwS}\newlength{\pwB}\newlength{\pwW}\newlength{\pwC}\newlength{\pwR}\newlength{\pwagent}\newlength{\pwextra}
  \newlength{\pwBl}\newlength{\pwWa}\newlength{\pwFx}
\fi
\settowidth{\pwmode}{Latency-aware,}%
\settowidth{\pwD}{100}%
\settowidth{\pwS}{$-$3.61}%
\settowidth{\pwB}{1.44}%
\settowidth{\pwW}{58.1}%
\settowidth{\pwC}{22.2}%
\settowidth{\pwR}{33.1}%
\settowidth{\pwagent}{MolmoAct 2 + Gemini 4 Argon}%
\setlength{\pwextra}{\dimexpr\linewidth-\pwmode-\pwagent-\pwD-\pwS-\pwB-\pwW-\pwC-\pwR-16\tabcolsep\relax}%
\addtolength{\pwagent}{0.25\pwextra}%
\addtolength{\pwD}{0.1250\pwextra}\addtolength{\pwS}{0.1250\pwextra}\addtolength{\pwB}{0.1250\pwextra}%
\addtolength{\pwW}{0.1250\pwextra}\addtolength{\pwC}{0.1250\pwextra}\addtolength{\pwR}{0.1250\pwextra}%
\begin{tabular}{l>{\raggedright\arraybackslash}p{\pwagent}w{c}{\pwD}w{c}{\pwS}w{c}{\pwB}w{c}{\pwW}w{c}{\pwC}w{c}{\pwR}}
\toprule
 & & \multicolumn{2}{c}{Team} & \multicolumn{2}{c}{Human} & \multicolumn{2}{c}{Robot} \\
\cmidrule(lr){3-4}\cmidrule(lr){5-6}\cmidrule(l){7-8}
\textbf{Mode} & \textbf{Policy} & $D\uparrow$ & $S\uparrow$ & $B\downarrow$ & $W\downarrow$ & $C\uparrow$ & $R\downarrow$ \\
\midrule
\rowcolor{black!5} & H (human alone) & 100 & 0.00 & 1.00 & 0.0 & -- & -- \\
\rowcolor{black!5}\multirow{-2}{*}{\textit{Reference}} & H-H (two humans) & 100 & 1.00 & 0.57 & 0.0 & -- & -- \\
\midrule
\multirow{8}{*}{\shortstack[l]{Latency-free,\\comm.\ on}} & GPT-6 Astra & 72 & $-$1.70 & 1.23 & 22.2 & 9.3 & 5.2 \\
 & Gemini 4 Argon & 80 & $-$1.88 & 1.29 & 28.2 & 6.0 & 19.8 \\
 & Claude Opus 5.5 & 76 & $-$1.86 & 1.28 & 41.7 & 7.7 & 5.7 \\
 & Claude Fable 5.2 & 80 & $-$2.09 & 1.29 & 36.2 & 10.7 & 9.1 \\
\cmidrule(l){2-8}
 & $\pi_{0.5}$ + Planner & 92 & $-$1.30 & 1.11 & 2.2 & 0.0 & 13.1 \\
 & $\pi_{0.5}$ + GPT-6 Astra & 92 & $-$1.39 & 1.10 & 8.1 & 0.0 & 3.9 \\
 & MolmoAct 2 + Planner & 72 & $-$2.56 & 1.21 & 22.6 & 0.0 & 13.8 \\
 & MolmoAct 2 + GPT-6 Astra & 80 & $-$2.13 & 1.20 & 23.6 & 0.0 & 4.3 \\
\midrule
\multirow{10}{*}{\shortstack[l]{Latency-free,\\comm.\ off}} & GPT-6 Astra & 56 & $-$2.85 & 1.28 & 57.6 & 10.5 & 5.5 \\
 & Gemini 4 Argon & 64 & $-$3.33 & 1.32 & 61.3 & 15.3 & 28.3 \\
 & Claude Opus 5.5 & 56 & $-$4.27 & 1.30 & 64.6 & 8.2 & 5.6 \\
 & Claude Fable 5.2 & 60 & $-$2.55 & 1.29 & 62.0 & 16.0 & 9.4 \\
\cmidrule(l){2-8}
 & $\pi_{0.5}$ & 100 & $-$0.36 & 1.06 & 4.6 & 0.0 & 0.04 \\
 & $\pi_{0.5}$ + Planner & 100 & $-$0.35 & 1.04 & 0.7 & 0.0 & 12.8 \\
 & $\pi_{0.5}$ + GPT-6 Astra & 100 & $-$0.36 & 1.04 & 0.8 & 0.0 & 3.6 \\
 & MolmoAct 2 & 52 & $-$2.34 & 1.47 & 44.6 & 0.0 & 0.16 \\
 & MolmoAct 2 + Planner & 76 & $-$1.69 & 1.17 & 19.9 & 0.0 & 13.4 \\
 & MolmoAct 2 + GPT-6 Astra & 88 & $-$0.96 & 1.17 & 17.5 & 0.0 & 3.9 \\
\midrule
\multirow{8}{*}{\shortstack[l]{Latency-aware,\\comm.\ on}} & GPT-6 Astra & 60 & $-$3.31 & 1.30 & 39.8 & 1.4 & 5.0 \\
 & Gemini 4 Argon & 64 & $-$2.04 & 1.25 & 32.8 & 0.2 & 24.3 \\
 & Claude Opus 5.5 & 76 & $-$1.82 & 1.22 & 25.8 & 2.6 & 5.6 \\
 & Claude Fable 5.2 & 68 & $-$2.24 & 1.25 & 30.5 & 0.0 & 18.4 \\
\cmidrule(l){2-8}
 & $\pi_{0.5}$ + Planner & 100 & $-$0.47 & 1.06 & 1.5 & 0.0 & 13.2 \\
 & $\pi_{0.5}$ + GPT-6 Astra & 84 & $-$2.04 & 1.17 & 2.2 & 0.0 & 3.8 \\
 & MolmoAct 2 + Planner & 88 & $-$0.69 & 1.10 & 14.3 & 0.0 & 13.2 \\
 & MolmoAct 2 + GPT-6 Astra & 76 & $-$2.12 & 1.17 & 27.1 & 0.0 & 4.2 \\
\midrule
\multirow{10}{*}{\shortstack[l]{Latency-aware,\\comm.\ off}} & GPT-6 Astra & 56 & $-$3.47 & 1.20 & 55.1 & 2.5 & 4.7 \\
 & Gemini 4 Argon & 56 & $-$2.24 & 1.33 & 39.2 & 0.0 & 23.2 \\
 & Claude Opus 5.5 & 40 & $-$2.90 & 1.29 & 61.8 & 1.7 & 5.3 \\
 & Claude Fable 5.2 & 60 & $-$2.26 & 1.26 & 48.1 & 0.7 & 17.1 \\
\cmidrule(l){2-8}
 & $\pi_{0.5}$ & 96 & $-$0.42 & 1.05 & 4.3 & 0.0 & 0.04 \\
 & $\pi_{0.5}$ + Planner & 96 & $-$0.55 & 1.08 & 1.6 & 0.0 & 12.0 \\
 & $\pi_{0.5}$ + GPT-6 Astra & 100 & $-$0.38 & 1.03 & 0.5 & 0.0 & 3.5 \\
 & MolmoAct 2 & 72 & $-$1.55 & 1.28 & 21.9 & 0.0 & 0.16 \\
 & MolmoAct 2 + Planner & 92 & $-$0.74 & 1.11 & 13.5 & 0.0 & 12.5 \\
 & MolmoAct 2 + GPT-6 Astra & 76 & $-$1.90 & 1.19 & 35.8 & 0.0 & 3.8 \\
\bottomrule
\end{tabular}
\vspace{-8pt}
\end{table*}

\clearpage

\ifdefined\simmainbox\else\newsavebox{\simmainbox}\fi
\begin{table*}[t]
\centering
\footnotesize
\caption{\textbf{Simulation results per task.} Mean team efficiency $S$ and robot contribution $C$ (\% of the completed subtasks) over the
five rollouts of each combination. $S=0$ and $S=1$ correspond to H and
H-H, $S<0$ is slower than one human.}
\label{tab:sim_main}
\vspace{-4pt}
\setlength{\tabcolsep}{3.0pt}
\renewcommand{\arraystretch}{1.05}
\newcommand{\SimMainRows}{%
\toprule
 & & \multicolumn{2}{c}{Sandwich} & \multicolumn{2}{c}{Canap\'e} & \multicolumn{2}{c}{Fruit Skewer} & \multicolumn{2}{c}{S'mores} & \multicolumn{2}{c}{Cleanup} \\
\cmidrule(lr){3-4}\cmidrule(lr){5-6}\cmidrule(lr){7-8}\cmidrule(lr){9-10}\cmidrule(l){11-12}
\textbf{Mode} & \textbf{Policy} & $S\uparrow$ & $C\uparrow$ & $S\uparrow$ & $C\uparrow$ & $S\uparrow$ & $C\uparrow$ & $S\uparrow$ & $C\uparrow$ & $S\uparrow$ & $C\uparrow$ \\
\midrule
\rowcolor{black!5} & H (human alone) & 0.00 & -- & 0.00 & -- & 0.00 & -- & 0.00 & -- & 0.00 & -- \\
\rowcolor{black!5}\multirow{-2}{*}{\textit{Reference}} & H-H (two humans) & 1.00 & -- & 1.00 & -- & 1.00 & -- & 1.00 & -- & 1.00 & -- \\
\midrule
\multirow{4}{*}{\shortstack[l]{Latency-free,\\comm.\ on}} & GPT-6 Astra & $-$5.41 & 11.6 & $-$0.20 & 14.4 & $-$0.90 & 0.0 & $-$0.30 & 15.2 & $-$1.67 & 5.3 \\
 & Gemini 4 Argon & $-$5.25 & 3.6 & $-$0.49 & 4.4 & $-$0.46 & 0.0 & $-$1.14 & 19.3 & $-$2.06 & 2.9 \\
 & Claude Opus 5.5 & $-$4.89 & 6.1 & $-$1.09 & 15.3 & $-$1.00 & 0.0 & $-$1.93 & 8.7 & $-$0.37 & 8.5 \\
 & Claude Fable 5.2 & $-$6.52 & 12.5 & $-$0.74 & 11.1 & $-$0.63 & 0.0 & $-$2.52 & 23.8 & $-$0.05 & 6.0 \\
\midrule
\multirow{4}{*}{\shortstack[l]{Latency-free,\\comm.\ off}} & GPT-6 Astra & $-$8.79 & 15.8 & 0.04 & 12.2 & $-$1.68 & 0.0 & $-$1.65 & 21.7 & $-$2.19 & 2.9 \\
 & Gemini 4 Argon & $-$9.96 & 14.8 & $-$0.76 & 17.8 & $-$1.72 & 0.0 & $-$2.24 & 35.7 & $-$1.96 & 8.0 \\
 & Claude Opus 5.5 & $-$13.76 & 11.7 & $-$0.60 & 12.2 & $-$3.04 & 0.0 & $-$1.25 & 10.0 & $-$2.70 & 7.3 \\
 & Claude Fable 5.2 & $-$7.44 & 21.5 & $-$0.56 & 18.6 & $-$1.09 & 0.0 & $-$2.40 & 22.4 & $-$1.27 & 17.4 \\
\midrule
\multirow{4}{*}{\shortstack[l]{Latency-aware,\\comm.\ on}} & GPT-6 Astra & $-$11.89 & 0.0 & $-$0.52 & 4.4 & $-$0.93 & 0.0 & $-$0.98 & 2.8 & $-$2.21 & 0.0 \\
 & Gemini 4 Argon & $-$4.55 & 0.0 & $-$0.24 & 1.1 & $-$2.81 & 0.0 & $-$0.43 & 0.0 & $-$2.18 & 0.0 \\
 & Claude Opus 5.5 & $-$4.67 & 4.0 & $-$0.76 & 4.4 & $-$0.94 & 0.0 & $-$0.69 & 2.4 & $-$2.02 & 2.0 \\
 & Claude Fable 5.2 & $-$5.11 & 0.0 & $-$1.13 & 0.0 & $-$2.50 & 0.0 & $-$0.19 & 0.0 & $-$2.27 & 0.0 \\
\midrule
\multirow{4}{*}{\shortstack[l]{Latency-aware,\\comm.\ off}} & GPT-6 Astra & $-$11.64 & 3.6 & $-$0.30 & 4.4 & $-$2.72 & 0.0 & $-$0.18 & 4.4 & $-$2.49 & 0.0 \\
 & Gemini 4 Argon & $-$2.56 & 0.0 & $-$0.53 & 0.0 & $-$2.96 & 0.0 & $-$1.23 & 0.0 & $-$3.91 & 0.0 \\
 & Claude Opus 5.5 & $-$7.08 & 1.8 & $-$0.56 & 3.3 & $-$1.76 & 0.0 & $-$0.90 & 3.5 & $-$4.21 & 0.0 \\
 & Claude Fable 5.2 & $-$1.76 & 0.0 & $-$0.39 & 0.0 & $-$4.30 & 0.0 & $-$0.25 & 0.0 & $-$4.60 & 3.3 \\
\bottomrule
}%
\sbox{\simmainbox}{\begin{tabular}{llcccccccccc}\SimMainRows\end{tabular}}%
\ifdim\wd\simmainbox>\linewidth
  \resizebox{\linewidth}{!}{\usebox{\simmainbox}}%
\else
  \setlength{\tabcolsep}{\dimexpr\tabcolsep+(\linewidth-\wd\simmainbox)/24\relax}%
  \begin{tabular}{llcccccccccc}\SimMainRows\end{tabular}%
\fi
\end{table*}

\clearpage

\subsection{VLA Baselines}
\label{app:vla_results}

\begin{figure*}[!ht]
  \centering
  \includegraphics[width=\textwidth]{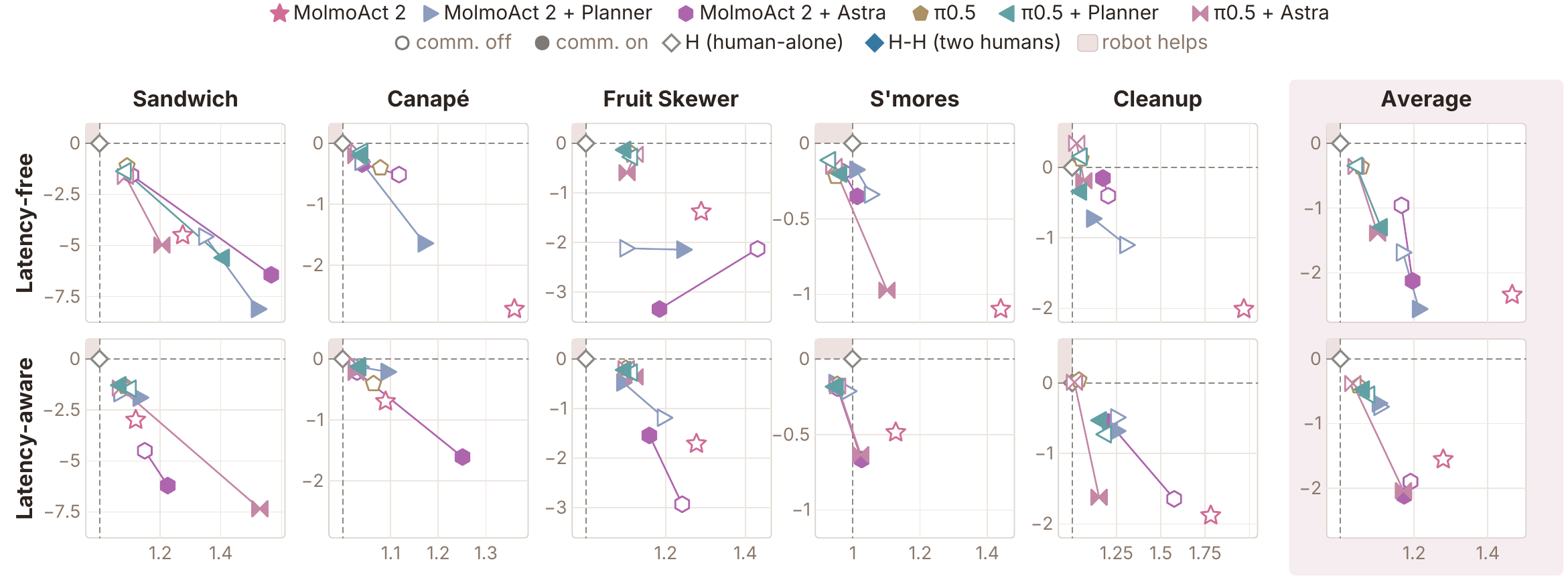}
  \vspace{-20pt}
  \caption{\textbf{VLA baselines per task in simulation.} $S$ against $B$ per task and latency mode, with the five-task mean in the last column. Each marker is the mean over five rollouts of MolmoAct~2 or $\pi_{0.5}$, alone, instructed by the simulated human's planner (+ Planner), or by GPT-6 Astra, hollow without and filled with communication. The shaded region marks $S>0$, $B<1$.}
  \label{fig:vla_main}
  
\end{figure*}

\begin{figure}[!ht]
\centering
\includegraphics[width=\linewidth]{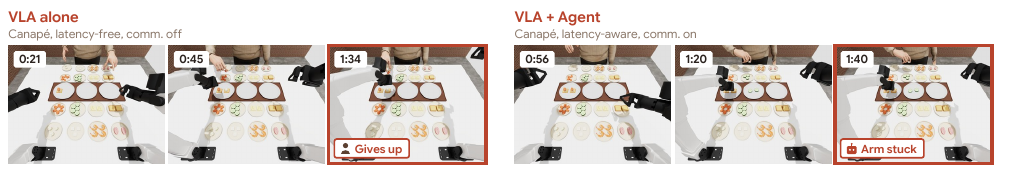}
\caption{\textbf{VLA baseline failures.} Head-camera frames of MolmoAct~2 in two Canap\'e episodes. Alone, it closes its gripper on nothing and keeps its arm over the plates until the human gives up. Instructed by GPT-6 Astra, it still grasps nothing, and its arm gets stuck at a plate.}
\label{fig:qual_vla}
\end{figure}

Fig.~\ref{fig:vla_main} shows the mean of each VLA robot per task and mode. Fig.~\ref{fig:qual_vla} shows MolmoAct~2 alone and with GPT-6 Astra in one Canap\'e episode each. With communication, the $S$ of the instructed VLAs falls in 6 of the 8 cases (Tab.~\ref{tab:main_sim}), even for $\pi_{0.5}$, which barely blocks the human ($W \leq 8.1\%$), so part of this cost does not come from blocking.

\clearpage
\section{Real-World Evaluation}
\label{app:real}

\subsection{Setup}

The real setup matches the simulated one. It uses the same bimanual I2RT YAM with a head-mounted camera and two wrist
cameras, and the same action interface, prompt, and metrics. Each task is rebuilt on a shared tabletop with the same
kinds of objects and a similar layout. Only the simulated human is replaced by a real participant. Since a real person cannot be
paused, all trials run in the latency-aware mode, and the participant keeps working while the model computes. As a minor adjustment for safety, the real arms hold their
pose during each model call, so that an arm never keeps
moving on an outdated plan next to a person. With communication on, the participant speaks through a
push-to-talk microphone, the transcript reaches the model with its next observation, and the robot's messages are
shown as text on a dashboard.

\subsection{Participants, Trials, and Scoring}

Five participants took part in total. Three trials were run for each agent, task, and communication setting, and
within each task the three trials were run by three different participants. Each participant received the same goal
and recipe as the simulated human. Reference trials were also recorded with one
participant alone (H) and with two participants (H-H), and $S$ and $B$ are computed against these real references as
in the simulation. In the H-H references, a team member available at the time joined as the partner, and in the
teleoperated reference (H-R), an available team member likewise teleoperated the robot. Task events, including subtask completion times and the partner
responsible for each completion, are manually labeled from a
fixed overhead camera, following the same written rules, and
scored with the simulation's scorer. We also manually label the participant's activity to distinguish the three types of delay captured by $W$. These occur when the participant is blocked by the robot, waits for an item the robot is holding, or corrects the robot's work.

\subsection{Ethics and Safety}

In this study, we evaluate the robot, not the participants. Each participant acted as the robot's partner and followed the same written recipe as the simulated human. The recordings consist of the camera videos and the transcripts of the participants' spoken messages. From them, only task events and the participants' activity (working, waiting, blocked, or fixing) were manually labeled, as described above. No personal attributes, questionnaires, or physiological data were collected. All participants were adult members of the research team and took part voluntarily, without any consequence for declining. As they knew the setup, they may have anticipated the robot's behavior. Before the trials, they were informed about the procedure and the recording, told that they could stop at any time, and gave their consent. A supervisor stood next to the setup with a physical emergency stop, and participants were instructed not to come too close to the robot for safety.

\ifdefined\realmainbox\else\newsavebox{\realmainbox}\fi
\begin{table*}[!b]
\centering
\footnotesize

\caption{\textbf{Real-world results per task.} Latency-aware mode, mean of three trials per agent, task, and communication setting, with $S$ scored against the real H and H-H references of each task.}

\label{tab:real_result}
\vspace{-4pt}
\setlength{\tabcolsep}{3.0pt}
\renewcommand{\arraystretch}{1.05}
\newcommand{\RealMainRows}{%
\toprule
 & & \multicolumn{2}{c}{Sandwich} & \multicolumn{2}{c}{Canap\'e} & \multicolumn{2}{c}{Fruit Skewer} & \multicolumn{2}{c}{S'mores} & \multicolumn{2}{c}{Cleanup} \\
\cmidrule(lr){3-4}\cmidrule(lr){5-6}\cmidrule(lr){7-8}\cmidrule(lr){9-10}\cmidrule(l){11-12}
\textbf{Mode} & \textbf{Policy} & $S\uparrow$ & $C\uparrow$ & $S\uparrow$ & $C\uparrow$ & $S\uparrow$ & $C\uparrow$ & $S\uparrow$ & $C\uparrow$ & $S\uparrow$ & $C\uparrow$ \\
\midrule
\rowcolor{black!5} & H (human alone) & 0.00 & -- & 0.00 & -- & 0.00 & -- & 0.00 & -- & 0.00 & -- \\
\rowcolor{black!5} & H-H (two humans) & 1.00 & -- & 1.00 & -- & 1.00 & -- & 1.00 & -- & 1.00 & -- \\
\rowcolor{black!5}\multirow{-3}{*}{\textit{Reference}} & H-R (teleop.) & 0.12 & 7.7 & 0.56 & 33.3 & 0.87 & 25.0 & 0.44 & 22.2 & 1.44 & 50.0 \\
\midrule
\multirow{4}{*}{\shortstack[l]{Latency-aware,\\comm.\ on}} & GPT-6 Astra & {$-$4.13} & 0.0 & $-$0.73 & 0.0 & {$-$5.07} & 0.0 & {$-$2.64} & 11.1 & 0.63 & 20.0 \\
 & Gemini 4 Argon & {$-$3.14} & 0.0 & $-$0.31 & 0.0 & {$-$5.98} & 0.0 & {$-$0.47} & 0.0 & $-$2.17 & 0.0 \\
 & Claude Opus 5.5 & {$-$3.11} & 0.0 & $-$0.70 & 5.3 & {$-$4.21} & 0.0 & {$-$1.46} & 0.0 & $-$0.52 & 0.0 \\
 & Claude Fable 5.2 & {$-$3.41} & 0.0 & $-$0.51 & 5.6 & {$-$5.76} & 0.0 & {$-$1.72} & 5.6 & $-$0.38 & 10.0 \\
\midrule
\multirow{4}{*}{\shortstack[l]{Latency-aware,\\comm.\ off}} & GPT-6 Astra & {$-$4.52} & 0.0 & $-$0.67 & 0.0 & {$-$7.89} & 0.0 & {$-$1.35} & 0.0 & $-$0.52 & 20.0 \\
 & Gemini 4 Argon & {$-$2.39} & 0.0 & $-$0.23 & 0.0 & {$-$7.61} & 0.0 & {$-$1.18} & 0.0 & $-$0.54 & 0.0 \\
 & Claude Opus 5.5 & {$-$4.76} & 0.0 & $-$0.64 & 0.0 & {$-$3.14} & 0.0 & {$-$1.01} & 0.0 & $-$1.00 & 0.0 \\
 & Claude Fable 5.2 & {$-$2.60} & 0.0 & $-$0.90 & 0.0 & {$-$6.12} & 0.0 & {$-$0.77} & 0.0 & $-$1.79 & 10.0 \\
\bottomrule
}%
\sbox{\realmainbox}{\begin{tabular}{llcccccccccc}\RealMainRows\end{tabular}}%
\ifdim\wd\realmainbox>\linewidth
  \resizebox{\linewidth}{!}{\usebox{\realmainbox}}%
\else
  \setlength{\tabcolsep}{\dimexpr\tabcolsep+(\linewidth-\wd\realmainbox)/24\relax}%
  \begin{tabular}{llcccccccccc}\RealMainRows\end{tabular}%
\fi
\end{table*}

\clearpage

\subsection{Results}
{\setlength{\intextsep}{9pt}%

Tab.~\ref{tab:real_result} reports the real-world results per task and Tab.~\ref{tab:main_real} their means over the five tasks, and Fig.~\ref{fig:real_main} plots $S$ against $B$ per task for the agents and the VLA models. As in simulation, no frontier agent makes
the team faster than the participant working alone on average. $S$ is negative for every agent, task, and communication setting
except GPT-6 Astra in Cleanup with communication, and in most cases the participant's burden also rises above the solo level. The participant loses a substantial share of the solo time to the robot, mostly while blocked by its arm, and the robot rarely places
any of the final items. The VLA baselines
contribute nothing. Instructed by GPT-6 Astra, $\pi_{0.5}$ barely delays the participant and the team stays close to the solo level
($S=-0.46$, averaged over the two communication settings), whereas MolmoAct 2 still costs the participant 18\% of the solo time ($S=-1.12$). Alone, $\pi_{0.5}$ barely acts, whereas MolmoAct 2 moves
its arms in the shared space and costs the participant considerable time.

\begin{table*}[!ht]
\centering
\footnotesize
\caption{\textbf{Full real-world results.} Latency-aware mode, mean over three trials per task, then over the five tasks, with $D$ pooled over all trials. H-R (teleop.): a second person teleoperates the robot. The $R$ of a VLA includes sending the images over the network to an A100 server, whose inference takes 0.08--0.24\,s.} 

\label{tab:main_real}
\vspace{-4pt}
\setlength{\tabcolsep}{6pt}
\renewcommand{\arraystretch}{1.05}

\ifdefined\pwmode\else
  \newlength{\pwmode}\newlength{\pwD}\newlength{\pwS}\newlength{\pwB}\newlength{\pwW}\newlength{\pwC}\newlength{\pwR}\newlength{\pwagent}\newlength{\pwextra}
  \newlength{\pwBl}\newlength{\pwWa}\newlength{\pwFx}
\fi
\settowidth{\pwmode}{Latency-aware,}%
\settowidth{\pwD}{100}%
\settowidth{\pwS}{$-$3.61}%
\settowidth{\pwB}{1.44}%
\settowidth{\pwW}{58.1}%
\settowidth{\pwC}{22.2}%
\settowidth{\pwR}{33.1}%
\settowidth{\pwagent}{MolmoAct 2 + Gemini 4 Argon}%
\setlength{\pwextra}{\dimexpr\linewidth-\pwmode-\pwagent-\pwD-\pwS-\pwB-\pwW-\pwC-\pwR-16\tabcolsep\relax}%
\addtolength{\pwagent}{0.25\pwextra}%
\addtolength{\pwD}{0.125\pwextra}\addtolength{\pwS}{0.125\pwextra}\addtolength{\pwB}{0.125\pwextra}%
\addtolength{\pwW}{0.125\pwextra}\addtolength{\pwC}{0.125\pwextra}\addtolength{\pwR}{0.125\pwextra}%
\begin{tabular}{l>{\raggedright\arraybackslash}p{\pwagent}w{c}{\pwD}w{c}{\pwS}w{c}{\pwB}w{c}{\pwW}w{c}{\pwC}w{c}{\pwR}}
\toprule
 & & \multicolumn{2}{c}{Team} & \multicolumn{2}{c}{Human} & \multicolumn{2}{c}{Robot} \\
\cmidrule(lr){3-4}\cmidrule(lr){5-6}\cmidrule(l){7-8}
\textbf{Mode} & \textbf{Policy} & $D\uparrow$ & $S\uparrow$ & $B\downarrow$ & $W\downarrow$ & $C\uparrow$ & $R\downarrow$ \\
\midrule
\rowcolor{black!5} & H (human alone) & 100 & 0.00 & 1.00 & 0.0 & -- & -- \\
\rowcolor{black!5} & H-H (two humans) & 100 & 1.00 & 0.65 & 0.0 & -- & -- \\
\rowcolor{black!5}\multirow{-3}{*}{\textit{Reference}} & H-R (teleop.) & 100 & 0.69 & 0.78 & 7.5 & 27.6 & -- \\
\midrule
\multirow{6}{*}{\shortstack[l]{Latency-aware,\\comm.\ on}} & GPT-6 Astra & 80 & $-$2.39 & 1.36 & 47.7 & 6.2 & 7.0 \\
 & Gemini 4 Argon & 60 & $-$2.41 & 1.15 & 60.4 & 0.0 & 36.2 \\
 & Claude Opus 5.5 & 100 & $-$2.00 & 1.36 & 33.3 & 1.1 & 6.4 \\
 & Claude Fable 5.2 & 80 & $-$2.36 & 1.19 & 50.0 & 4.2 & 13.6 \\
\cmidrule(l){2-8}
 & $\pi_{0.5}$ + GPT-6 Astra & 100 & $-$0.54 & 1.12 & 0.1 & 0.0 & 4.8 \\
 & MolmoAct 2 + GPT-6 Astra & 100 & $-$1.33 & 1.12 & 24.0 & 0.0 & 4.9 \\
\midrule
\multirow{8}{*}{\shortstack[l]{Latency-aware,\\comm.\ off}} & GPT-6 Astra & 80 & $-$2.99 & 1.28 & 51.3 & 4.0 & 7.0 \\
 & Gemini 4 Argon & 80 & $-$2.39 & 1.30 & 45.3 & 0.0 & 35.6 \\
 & Claude Opus 5.5 & 60 & $-$2.11 & 1.32 & 32.1 & 0.0 & 6.7 \\
 & Claude Fable 5.2 & 100 & $-$2.44 & 1.31 & 36.1 & 2.0 & 8.3 \\
\cmidrule(l){2-8}
 & $\pi_{0.5}$ & 100 & $-$0.23 & 1.03 & 1.4 & 0.0 & 0.6 \\
 & $\pi_{0.5}$ + GPT-6 Astra & 100 & $-$0.37 & 1.04 & 0.0 & 0.0 & 4.9 \\
 & MolmoAct 2 & 80 & $-$1.16 & 1.12 & 36.9 & 0.0 & 0.6 \\
 & MolmoAct 2 + GPT-6 Astra & 100 & $-$0.92 & 1.04 & 12.0 & 0.0 & 5.1 \\
\bottomrule
\end{tabular}
\vspace{-8pt}
\end{table*}
\vspace{6pt}
\begin{figure*}[!ht]
  \centering
  \includegraphics[width=\textwidth]{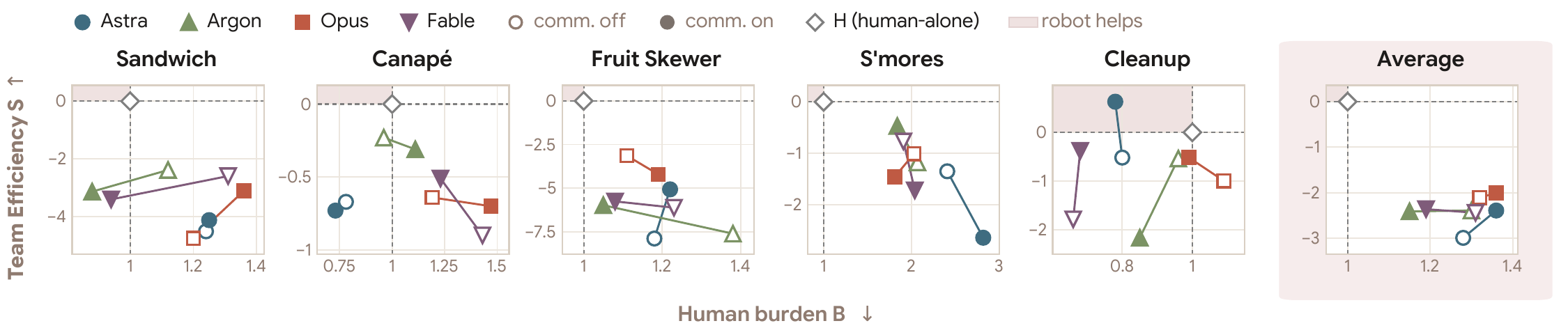}\\
  \includegraphics[width=\textwidth]{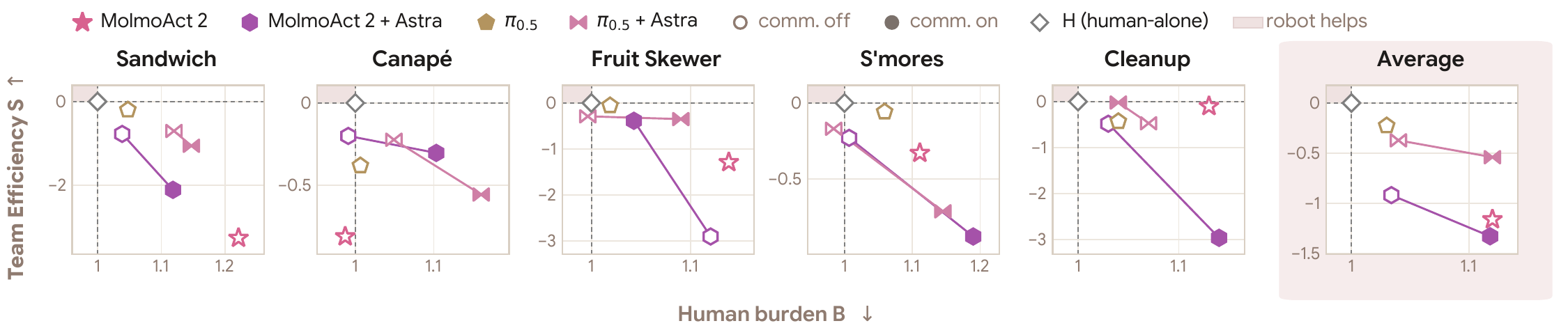}
  \vspace{-15pt}
  \caption{\textbf{Team efficiency vs. human burden in the real world.} $S$ against $B$ per task for the agents (top) and the VLA models (bottom). Markers are means over three trials, hollow without and filled with communication.}
  \label{fig:real_main}
\end{figure*}

\par}

\clearpage
\section{Limitations}
\label{app:limits}

\paragrapht{Provider latency.}
All embodied agents are deployed through publicly accessible APIs. Consequently, their performance is subject to the availability and network conditions of the respective service providers. These factors can introduce additional inference latency, increasing the time required for the robot to process observations, generate responses, and execute actions (e.g., reasoning time).

\paragrapht{Automatic retraction.}
We did not implement a rule-based mechanism for automatic arm retraction. Defining a fixed retraction policy is impractical because manipulation tasks may require multiple attempts, and the robot's internal assessment of task completion may not necessarily reflect the actual outcome. Moreover, determining when to withdraw the arm and clear the shared workspace is itself an integral component of the human--robot collaboration that our benchmark aims to evaluate. Implementing an unconditional or predetermined retraction policy could therefore undermine this aspect of the evaluation. In particular, a robot that consistently remains outside the shared workspace would effectively behave as an idle robot, potentially enabling the human to complete the task more quickly than when interacting with the evaluated agents.

\paragrapht{Real-world operational constraints.}
Real-world deployment introduces additional operational constraints. First, communication latency arises from the time required for human speech to be captured, transmitted, and processed by the robot, thereby introducing delays into the interaction loop. Second, during real-world experiments, sustained full extension of the robot arm can lead to an increase in its operating temperature. When the temperature exceeds the safety threshold, the robot's built-in thermal protection mechanism is triggered, resulting in an automatic shutdown.

\end{document}